\documentclass[acmsmall,screen]{acmart}

\acmJournal{TOMACS}
\acmVolume{xx}
\acmNumber{x}
\acmArticle{xxx}
\acmMonth{9}

\renewcommand\footnotetextcopyrightpermission[1]{}
\usepackage{xcolor}

\usepackage{rotating}
\usepackage{fancyvrb}
\usepackage{subcaption}
\usepackage{algorithm}
\usepackage{algpseudocode}
\usepackage{blkarray}
\usepackage{booktabs}

\newcommand{\para}[1]{\vskip 6pt\noindent\textbf{#1}\ }
\newcommand{\paraIT}[1]{\vskip 6pt\noindent\emph{#1}\ }
\newcommand{\ReLU}{\operatorname{ReLU}}
\newcommand{\dropout}{\operatorname{dropout}}
\newcommand{\E}{\mathrm{E}}
\newcommand{\Cov}{\mathrm{Cov}}
\newcommand{\Corr}{\mathrm{Corr}}
\newcommand{\Var}{\mathrm{Var}}

\newcommand{\ra}[1]{\renewcommand{\arraystretch}{#1}}
\newcommand{\defeq}{\stackrel{\text{def}}{=}}
\DeclareMathOperator*{\dlim}{\mathrm{dlim}}
\newcommand{\Kb}{\breve{\mathcal{K}}}
\newcommand{\Xb}{\breve{\mathcal{X}}}
\newcommand{\Yb}{\breve{\mathcal{Y}}}
\newcommand{\xb}{\breve{x}}

\newcommand{\fb}{\breve{f}}
\newcommand{\phib}{\breve{\phi}}

\newcommand{\Sigmab}{\breve{\Sigma}}

\newcommand{\commentn}[1]{}

\newcommand{\ybar}{\bar{y}}
\newcommand{\ySK}{\bar{y}^\text{S}}
\newcommand{\yHL}{\bar{y}^\text{H}}
\newcommand{\yD}{\bar{y}^\text{NN}}
\newcommand{\yHS}{\bar{y}^\text{HS}}
\newcommand{\MSESK}{\text{MSE}_{\text{S}}}
\newcommand{\MSEHL}{\text{MSE}_{\text{H}}}
\newcommand{\MSED}{\text{MSE}_{\text{NN}}}
\newcommand{\MSEHS}{\text{MSE}_{\text{HS}}}
\makeatletter
\renewcommand{\hathat}[1]{%
\begingroup%
  \let\macc@kerna\z@%
  \let\macc@kernb\z@%
  \let\macc@nucleus\@empty%
  \hat{\mathchoice%
    {\raisebox{.35ex}{\vphantom{\ensuremath{\displaystyle #1}}}}%
    {\raisebox{.35ex}{\vphantom{\ensuremath{\textstyle #1}}}}%
    {\raisebox{.28ex}{\vphantom{\ensuremath{\scriptstyle #1}}}}%
    {\raisebox{.24ex}{\vphantom{\ensuremath{\scriptscriptstyle #1}}}}%
    \smash{\hat{#1}}}%
\endgroup%
}
\makeatother

\newtheorem{condition}{Condition}
\newtheorem{remark}{Remark}

\usepackage{tikz}
\usetikzlibrary{trees, positioning, calc}

\usepackage{latexsym}
\usepackage{graphicx}

\usepackage{bm}

\newcommand{\inputx}{\mathbf{x}}
\newcommand{\inputy}{\mathbf{y}}
\newcommand{\muencoder}{\bm{\Tilde{\mu}}}
\newcommand{\sigmaencoder}{\bm{\Tilde{\sigma}}}
\newcommand{\hiddenz}{\mathbf{z}}
\newcommand{\mudecoder}{\bm{\hat{\mu}}}
\newcommand{\sigmadecoder}{\bm{\hat{\sigma}}}
\newcommand{\outputy}{\mathbf{y}}
\newcommand{\hiddenZ}{Z}

\newcommand{\xmatrix}{\begin{bmatrix}
                x_1 \\
                x_2 \\
                \vdots \\
                x_t \\
            \end{bmatrix}}
            
\newcommand{\zmatrix}{\begin{bmatrix}
                    z_1 \\
                    z_2 \\
                    \vdots \\
                    z_t \\
                \end{bmatrix}}
                
\newcommand{\ymatrix}{\begin{bmatrix}
                    y_1 \\
                    y_2 \\
                    \vdots \\
                    y_t \\
                \end{bmatrix}}
                
\newcommand{\ctrainingmatrix}{\begin{bmatrix}
                    z_1, 0 \\
                    z_2, x_1 \\
                    \vdots \\
                    z_t, x_{t-1} \\
                \end{bmatrix}}

\newcommand{\muandsigmaencodermatrix}{\begin{bmatrix}
                    \Tilde{\mu}_1 \\
                    \Tilde{\mu}_2 \\
                    \vdots \\
                    \Tilde{\mu}_t \\
                \end{bmatrix}, 
                \begin{bmatrix}
                    \Tilde{\sigma}_1 \\
                    \Tilde{\sigma}_2 \\
                    \vdots \\
                    \Tilde{\sigma}_t \\
                \end{bmatrix}}
                
\newcommand{\muandsigmadecodermatrix}{\begin{bmatrix}
                    \hat{\mu}_1 \\
                    \hat{\mu}_2 \\
                    \vdots \\
                    \hat{\mu}_t \\
                \end{bmatrix}, 
                \begin{bmatrix}
                    \hat{\sigma}_1 \\
                    \hat{\sigma}_2 \\
                    \vdots \\
                    \hat{\sigma}_t \\
                \end{bmatrix}}

\tikzset{
    iidtrainingmode/.pic={
    
        \node [rectangle, label={$\inputx$}] (input) {$\xmatrix$};
        \node [rectangle, draw=black, right of=input, node distance = 2.0cm, text width=1.25cm, align = center] (encoder) {$E$};
        \node [rectangle, right of=encoder, node distance = 2.5cm, label={$\muencoder, \sigmaencoder$}] (mu_and_sigma_encoder) {$\muandsigmaencodermatrix$};
        \node [rectangle, right of=mu_and_sigma_encoder, node distance = 2.0cm, label={$\hiddenz$}] (hidden_space) {$\zmatrix$};
        \node [rectangle, draw=black, right of=hidden_space, node distance = 2.0cm, text width=1.25cm, align = center] (decoder) {$D$};
        \node [rectangle, right of=decoder, node distance = 2.5cm, label={$\mudecoder, \sigmadecoder$}] (mu_and_sigma_decoder) {$\muandsigmadecodermatrix$};
        
        \path [draw, -latex] (input) -- (encoder);
        \path [draw, -latex] (encoder) -- (mu_and_sigma_encoder);
        \path [draw, -latex] (mu_and_sigma_encoder) -- (hidden_space);
        \path [draw, -latex] (hidden_space) -- (decoder);
        \path [draw, -latex] (decoder) -- (mu_and_sigma_decoder);

    }
}

\tikzset{
    iidgenerationmode/.pic={
        
        \node [rectangle, label={$\hiddenz$}] (hidden_space) {$\zmatrix$};
        \node [rectangle, draw=black, right of=hidden_space, node distance = 2.0cm, text width=1.25cm, align = center] (decoder) {$D$};
        \node [rectangle, right of=decoder, node distance = 2.5cm, label={$\mudecoder, \sigmadecoder$}] (mu_and_sigma_decoder) {$\muandsigmadecodermatrix$};
        \node [rectangle, right of=mu_and_sigma_decoder, node distance = 2.0cm, label={$\outputy$}] (reconstructed) {$\ymatrix$};
        
        \path [draw, -latex] (hidden_space) -- (decoder);
        \path [draw, -latex] (decoder) -- (mu_and_sigma_decoder);
        \path [draw, -latex] (mu_and_sigma_decoder) -- (reconstructed);
    }
}

\tikzset{
    iidtogether/.pic={
    
        \node [rectangle, label={$\inputx$}] (input) {$\xmatrix$};
        \node [rectangle, draw=black, right of=input, node distance = 2.0cm, text width=1.25cm, align = center] (encoder) {$E$};
        \node [rectangle, right of=encoder, node distance = 2.5cm, label={$\muencoder, \sigmaencoder$}] (mu_and_sigma_encoder) {$\muandsigmaencodermatrix$};
        \node [rectangle, right of=mu_and_sigma_encoder, node distance = 2.0cm, label={$\hiddenz$}] (hidden_space) {$\zmatrix$};
        \node [rectangle, draw=black, right of=hidden_space, node distance = 2.0cm, text width=1.25cm, align = center] (decoder) {$D$};
        \node [rectangle, right of=decoder, node distance = 2.5cm, label={$\mudecoder, \sigmadecoder$}] (mu_and_sigma_decoder) {$\muandsigmadecodermatrix$};
        \node [rectangle, right of=mu_and_sigma_decoder, node distance = 2.0cm, label={$\outputy$}] (reconstructed) {$\ymatrix$};
        
        \path [draw, -latex] (input) -- (encoder);
        \path [draw, -latex] (encoder) -- (mu_and_sigma_encoder);
        \path [draw, -latex] (mu_and_sigma_encoder) -- (hidden_space);
        \path [draw, -latex] (hidden_space) -- (decoder);
        \path [draw, -latex] (decoder) -- (mu_and_sigma_decoder);
        \path [draw, -latex] (mu_and_sigma_decoder) -- (reconstructed);

    }
}

\tikzset{
    iidencoder/.pic={
        \node [rectangle] (input) {$\inputx$};
        \node [rectangle, right of = input, node distance = 2.0 cm, draw=black] (layer1) {FC + ReLU};
        \node [rectangle, draw=black, right of = layer1, node distance = 2.0cm] (layer2mu) {FC};
        \node [rectangle, draw=black, below=of layer2mu, node distance = 1.0cm and 0.0cm] (layer2sigma) {FC};
        \node [rectangle, right of = layer2mu, node distance = 1.5cm] (muencoder) {$\muencoder$};
        \node [rectangle, right of = layer2sigma, node distance = 1.5cm] (sigmaencoder) {$\sigmaencoder$};
        
        \path [draw, -latex] (input) -- (layer1);
        \path [draw, -latex] (layer1) -- (layer2mu);
        \path [draw, -latex] (layer1) -- (layer2sigma);
        \path [draw, -latex] (layer2mu) -- (muencoder);
        \path [draw, -latex] (layer2sigma) -- (sigmaencoder);
    }
}

\tikzset{
    iiddecoder/.pic={
        \node [rectangle] (input) {$\hiddenz$};
        \node [rectangle, right of = input, node distance = 2.0 cm, draw=black] (layer1) {FC + ReLU};
        \node [rectangle, draw=black, right of = layer1, node distance = 2.0cm] (layer2mu) {FC};
        \node [rectangle, draw=black, below=of layer2mu, node distance = 1.0cm and 0.0cm] (layer2sigma) {FC};
        \node [rectangle, right of = layer2mu, node distance = 1.5cm] (mudecoder) {$\mudecoder$};
        \node [rectangle, right of = layer2sigma, node distance = 1.5cm] (sigmadecoder) {$\sigmadecoder$};
        
        \path [draw, -latex] (input) -- (layer1);
        \path [draw, -latex] (layer1) -- (layer2mu);
        \path [draw, -latex] (layer1) -- (layer2sigma);
        \path [draw, -latex] (layer2mu) -- (mudecoder);
        \path [draw, -latex] (layer2sigma) -- (sigmadecoder);
    }
}

\tikzset{
    lstmtrainingmode/.pic={
    
        \node [rectangle, label={$\inputx$}] (input) {$\xmatrix$};
        \node [rectangle, draw=black, right of=input, node distance = 2.0cm, text width=1.25cm, align = center] (encoder) {$E$};
        \node [rectangle, right of=encoder, node distance = 2.5cm, label={$\muencoder, \sigmaencoder$}] (mu_and_sigma_encoder) {$\muandsigmaencodermatrix$};
        \node [rectangle, right of=mu_and_sigma_encoder, node distance = 2.0cm, label={$\hiddenz$}] (hidden_space) {$\zmatrix$};
        \node [rectangle, right of=hidden_space, node distance = 2.0cm, label={$\hiddenZ$}] (concat) {$\ctrainingmatrix$};
        \node [rectangle, draw=black, right of=concat, node distance = 2.5cm, text width=1.25cm, align = center] (decoder) {$D$};
        \node [rectangle, right of=decoder, node distance = 2.5cm, label={$\mudecoder, \sigmadecoder$}] (mu_and_sigma_decoder) {$\muandsigmadecodermatrix$};
        
        \path [draw, -latex] (input) -- (encoder);
        \path [draw, -latex] (encoder) -- (mu_and_sigma_encoder);
        \path [draw, -latex] (mu_and_sigma_encoder) -- (hidden_space);
        \path [draw, -latex] (hidden_space) -- (concat);
        \path [draw, -latex] (concat) -- (decoder);
        \path [draw, -latex] (decoder) -- (mu_and_sigma_decoder);

    }
}

\tikzset{
    lstmgenerationmode/.pic={
        
        \node [rectangle] (hidden_space)
            {$
                z_1
            $};
        \node [rectangle, right of=hidden_space, node distance = 2.cm, label={$\hiddenZ_{1}$}] (concat)
            {$
                \begin{bmatrix}
                    z_1, y_0 \\
                \end{bmatrix}
            $};
            
        \node [rectangle, draw=black, right of=concat, node distance = 2.5cm, text width=1.25cm, align = center] (decoder) {$D$};
        
        \node [rectangle, right of=decoder, node distance = 2.0cm] (mu_and_sigma_decoder)
            {$
                \hat{\mu}_1, \hat{\sigma}_1
            $};
            
        \node [rectangle, right of=mu_and_sigma_decoder, node distance = 1.5cm] (reconstructed)
            {$
                y_1
            $};

        \node [rectangle, below = of concat, node distance = 2cm, label={$\hiddenZ_{2}$}] (concat2)
            {$
                \begin{bmatrix}
                    z_2, y_1 \\
                \end{bmatrix}
            $};
            
        \path let \p1=(hidden_space), \p2=(concat2) in node[rectangle] (hidden_space2) at (\x1,\y2) 
            {$
                z_2
            $};
            
        \node [rectangle, draw=black, right of = concat2, node distance = 2.5cm and 0.0cm, text width=1.25cm, align = center] (decoder2) {$D$};
        
        \node [rectangle, right of = decoder2, node distance = 2.0cm] (mu_and_sigma_decoder2)
            {$
                \hat{\mu}_2, \hat{\sigma}_2
            $};
        
        \node [rectangle, right of = mu_and_sigma_decoder2, node distance = 1.5cm] (reconstructed2)
            {$
                y_2
            $};

        \node [below = of decoder2, xshift=0cm, yshift=1.0cm] (continue) {$\vdots$};
        \node [rectangle, below = of concat2, label={$\hiddenZ_{t}$}] (concat3)
            {$
                \begin{bmatrix}
                    z_t, y_{t-1} \\
                \end{bmatrix}
            $};
            
        \path let \p1=(hidden_space), \p2=(concat3) in node[rectangle] (hidden_space3) at (\x1,\y2) 
            {$
                z_t
            $};
        
        \node [rectangle, draw=black, right of = concat3, node distance = 2.5cm, text width=1.25cm, align = center] (decoder3) {$D$};
        
        \node [rectangle, right of = decoder3, node distance = 2.0cm] (mu_and_sigma_decoder3)
            {$
                \hat{\mu}_t, \hat{\sigma}_t
            $};

        \node [rectangle, right of = mu_and_sigma_decoder3, node distance = 1.4cm] (reconstructed3)
            {$
                y_t
            $};
        
        \path [draw, -latex] (hidden_space) -- (concat);
        \path [draw, -latex] (concat) -- (decoder);
        \path [draw, -latex] (decoder) -- (mu_and_sigma_decoder);
        \path [draw, -latex] (mu_and_sigma_decoder) -- (reconstructed);
        
        \path [draw, -latex, dashed] (reconstructed) -- ++(1.0,0);
        
        \path [draw, -latex, dashed] (reconstructed.south) -- ++(0,-0.4) -- ++(-7.2,0) -- ++(0,-0.9) -- ++(0.5,0);
        
        \path [draw, -latex] (hidden_space2) -- (concat2);
        \path [draw, -latex] (concat2) -- (decoder2);
        \path [draw, -latex] (decoder2) -- (mu_and_sigma_decoder2);
        \path [draw, -latex] (mu_and_sigma_decoder2) -- (reconstructed2);
        
        \path [draw, -latex, dashed] (reconstructed2) -- ++(1.0,0);
        \path [draw, dashed] (reconstructed2.south) -- ++(0,-0.4);
        
        \path [draw, -latex] (hidden_space3) -- (concat3);
        \path [draw, -latex] (concat3) -- (decoder3);
        \path [draw, -latex] (decoder3) -- (mu_and_sigma_decoder3);
        \path [draw, -latex] (mu_and_sigma_decoder3) -- (reconstructed3);
        
        \path [draw, -latex, dashed] (reconstructed3) -- ++(1.0,0);
        \path [draw, -latex, dashed] (0.8,-2.8) -- (0.8,-3.2) -- (1.17,-3.2) ;
    }
}

\tikzset{
    lstmencoder/.pic={
        \node [rectangle] (input) {$\inputx$};
        \node [rectangle, right of = input, node distance = 1.5 cm, draw=black] (layer0) {LSTM};
        \node [rectangle, right of = layer0, node distance = 1.7 cm, draw=black] (layer1) {FC};
        \node [rectangle, draw=black, right of = layer1, node distance = 1.5cm] (layer2mu) {FC};
        \node [rectangle, draw=black, below=of layer2mu, node distance = 1.5cm and 0.0cm] (layer2sigma) {FC};
        \node [rectangle, right of = layer2mu, node distance = 1.5cm] (muencoder) {$\muencoder$};
        \node [rectangle, right of = layer2sigma, node distance = 1.5cm] (sigmaencoder) {$\sigmaencoder$};
        
        \path [draw, -latex] (input) -- (layer0);
        \path [draw, -latex] (layer0) -- (layer1);
        \path [draw, -latex] (layer1) -- (layer2mu);
        \path [draw, -latex] (layer1) -- (layer2sigma);
        \path [draw, -latex] (layer2mu) -- (muencoder);
        \path [draw, -latex] (layer2sigma) -- (sigmaencoder);
    }
}

\tikzset{
    lstmdecoder/.pic={
        \node [rectangle] (hiddenZ) {$\hiddenZ$};
        \node [rectangle, right of = hiddenZ, node distance = 1.5 cm, draw=black] (layer0) {LSTM};
        \node [rectangle, right of = layer0, node distance = 1.7 cm, draw=black] (layer1) {FC};
        \node [rectangle, draw=black, right of = layer1, node distance = 1.5cm] (layer2mu) {FC};
        \node [rectangle, draw=black, below=of layer2mu, node distance = 1.5cm and 0.0cm] (layer2sigma) {FC};
        \node [rectangle, right of = layer2mu, node distance = 1.5cm] (mudecoder) {$\mudecoder$};
        \node [rectangle, right of = layer2sigma, node distance = 1.5cm] (sigmadecoder) {$\sigmadecoder$};
        
        \path [draw, -latex] (hiddenZ) -- (layer0);
        \path [draw, -latex] (layer0) -- (layer1);
        \path [draw, -latex] (layer1) -- (layer2mu);
        \path [draw, -latex] (layer1) -- (layer2sigma);
        \path [draw, -latex] (layer2mu) -- (mudecoder);
        \path [draw, -latex] (layer2sigma) -- (sigmadecoder);
    }
}

\tikzset{
    generalvaestructure/.pic={
    
        \node [rectangle, label={$\inputx$}] (input) {$\xmatrix$};
        \node [rectangle, draw=black, right of=input, node distance = 2.0cm, text width=1.25cm, align = center] (encoder) {$E$};
        \node [rectangle, right of=encoder, node distance = 2.0cm, label={$\hiddenz$}] (hidden_space) {$\zmatrix$};
        \node [rectangle, draw=black, right of=hidden_space, node distance = 2.0cm] (decoder) {$D$};
        \node [rectangle, right of=decoder, node distance = 2.0cm, label={$\outputy$}] (reconstructed) {$\ymatrix$};
        
        \path [draw, -latex] (input) -- (encoder);
        \path [draw, -latex] (encoder) -- (hidden_space);
        \path [draw, -latex] (hidden_space) -- (decoder);
        \path [draw, -latex] (decoder) -- (reconstructed);

    }
}

\tikzset{
    vaewithreparameterization/.pic={
    
        \node [rectangle, label={$\inputx$}] (input) {$\xmatrix$};
        \node [rectangle, draw=black, right of=input, node distance = 2.0cm, text width=1.25cm, align = center] (encoder) {$E$};
        \node [rectangle, right of=encoder, node distance = 2.5cm, label={$\muencoder, \sigmaencoder$}] (mu_and_sigma_encoder) {$\muandsigmaencodermatrix$};
        \node [rectangle, right of=mu_and_sigma_encoder, node distance = 2.0cm, label={$\hiddenz$}] (hidden_space) {$\zmatrix$};
        \node [rectangle, draw=black, right of=hidden_space, node distance = 2.0cm, text width=1.25cm, align = center] (decoder) {$D$};
        \node [rectangle, right of=decoder, node distance = 2.0cm, label={$\outputy$}] (reconstructed) {$\ymatrix$};
        
        \path [draw, -latex] (input) -- (encoder);
        \path [draw, -latex] (encoder) -- (mu_and_sigma_encoder);
        \path [draw, -latex] (mu_and_sigma_encoder) -- (hidden_space);
        \path [draw, -latex] (hidden_space) -- (decoder);
        \path [draw, -latex] (decoder) -- (reconstructed);

    }
}

\newcommand{\nimvmtraining}
{
\begin{tikzpicture}
    \usetikzlibrary{positioning};
    
    \node [rectangle] (input) {$[\hat y,h_G]$};
    \node [rectangle, draw=black, right=.5cm of input, text width=1cm, align = center] (encoder) {$E$};
    \node [rectangle, right=.5cm of encoder] (mu_and_sigma_encoder) {$(\tilde \mu, \tilde \sigma)$};
    \node [rectangle, right=.5cm of mu_and_sigma_encoder] (hidden_space) {$z$};
    \node [rectangle, right=.5cm of hidden_space] (aug_hidden_space) {$[z,h_G]$};
    \node [rectangle, draw=black, right=.5cm of aug_hidden_space, text width=1cm, align = center] (decoder) {$D$};
    \node [rectangle, right=.5cm of decoder] (mu_and_sigma_decoder) {$(\hat \mu, \hat \sigma)$};
    
    \path [draw, -latex] (input) -- (encoder);
    \path [draw, -latex] (encoder) -- (mu_and_sigma_encoder);
    \path [draw, -latex] (mu_and_sigma_encoder) -- (hidden_space);
    \path [draw, -latex] (hidden_space) -- (aug_hidden_space);
    \path [draw, -latex] (aug_hidden_space) -- (decoder);
    \path [draw, -latex] (decoder) -- (mu_and_sigma_decoder);
\end{tikzpicture}
}

\newcommand{\nimvmgeneration}
{
\begin{tikzpicture}
    \usetikzlibrary{positioning};
    
    \node [rectangle, right=.5cm of mu_and_sigma_encoder] (hidden_space) {$[z,h_G]$};
    \node [rectangle, draw=black, right=.5cm of hidden_space, text width=1cm, align = center] (decoder) {$D$};
    \node [rectangle, right=.5cm of decoder] (mu_and_sigma_decoder) {$(\hat \mu, \hat \sigma)$};
    \node [rectangle, right=.5cm of mu_and_sigma_decoder] (output) {$\bar y$};
    
    \path [draw, -latex] (hidden_space) -- (decoder);
    \path [draw, -latex] (decoder) -- (mu_and_sigma_decoder);
    \path [draw, -latex] (mu_and_sigma_decoder) -- (output);
\end{tikzpicture}
}

\newcommand{\cxmatrix}
{\begin{bmatrix}
    \hat y_1, h_G \\
    \hat y_2, h_G \\
    \vdots \\
    \hat y_t, h_G \\
\end{bmatrix}}

\newcommand{\czmatrix}
{\begin{bmatrix}
    z_1, 0, h_G \\
    z_2, \hat y_1, h_G \\
    \vdots \\
    z_t, \hat y_{t-1}, h_G \\
\end{bmatrix}}

\tikzset{
    gcimtraining/.pic={
    
        \node [rectangle, label={$\hat\inputy$}] (input) {$\cxmatrix$};
        \node [rectangle, draw=black, right of=input, node distance = 2.0cm, text width=1.25cm, align = center] (encoder) {$E$};
        \node [rectangle, right of=encoder, node distance = 2.5cm, label={$\muencoder, \sigmaencoder$}] (mu_and_sigma_encoder) {$\muandsigmaencodermatrix$};
        \node [rectangle, right of=mu_and_sigma_encoder, node distance = 2.0cm, label={$\hiddenz$}] (hidden_space) {$\zmatrix$};
        \node [rectangle, right of=hidden_space, node distance = 2.0cm, label={$\hiddenZ$}] (concat) {$\czmatrix$};
        \node [rectangle, draw=black, right of=concat, node distance = 2.5cm, text width=1.25cm, align = center] (decoder) {$D$};
        \node [rectangle, right of=decoder, node distance = 2.5cm, label={$\mudecoder, \sigmadecoder$}] (mu_and_sigma_decoder) {$\muandsigmadecodermatrix$};
        
        \path [draw, -latex] (input) -- (encoder);
        \path [draw, -latex] (encoder) -- (mu_and_sigma_encoder);
        \path [draw, -latex] (mu_and_sigma_encoder) -- (hidden_space);
        \path [draw, -latex] (hidden_space) -- (concat);
        \path [draw, -latex] (concat) -- (decoder);
        \path [draw, -latex] (decoder) -- (mu_and_sigma_decoder);

    }
}
\newcommand{\gcimtraining}{\tikz \pic{gcimtraining};}

\newcommand{\lcxmatrix}
{\begin{bmatrix}
    x_1, l_1 \\
    x_2, l_2 \\
    \vdots \\
    x_t, l_t \\
\end{bmatrix}}

\newcommand{\lczmatrix}
{\begin{bmatrix}
    z_1, 0, l_1 \\
    z_2, x_1, l_2 \\
    \vdots \\
    z_t, x_{t-1}, l_t \\
\end{bmatrix}}

\tikzset{
    lcimtraining/.pic={
    
        \node [rectangle, label={$\inputx$}] (input) {$\lcxmatrix$};
        \node [rectangle, draw=black, right of=input, node distance = 2.0cm, text width=1.25cm, align = center] (encoder) {$E$};
        \node [rectangle, right of=encoder, node distance = 2.5cm, label={$\muencoder, \sigmaencoder$}] (mu_and_sigma_encoder) {$\muandsigmaencodermatrix$};
        \node [rectangle, right of=mu_and_sigma_encoder, node distance = 2.0cm, label={$\hiddenz$}] (hidden_space) {$\zmatrix$};
        \node [rectangle, right of=hidden_space, node distance = 2.0cm, label={$\hiddenZ$}] (concat) {$\lczmatrix$};
        \node [rectangle, draw=black, right of=concat, node distance = 2.5cm, text width=1.25cm, align = center] (decoder) {$D$};
        \node [rectangle, right of=decoder, node distance = 2.5cm, label={$\mudecoder, \sigmadecoder$}] (mu_and_sigma_decoder) {$\muandsigmadecodermatrix$};
        
        \path [draw, -latex] (input) -- (encoder);
        \path [draw, -latex] (encoder) -- (mu_and_sigma_encoder);
        \path [draw, -latex] (mu_and_sigma_encoder) -- (hidden_space);
        \path [draw, -latex] (hidden_space) -- (concat);
        \path [draw, -latex] (concat) -- (decoder);
        \path [draw, -latex] (decoder) -- (mu_and_sigma_decoder);

    }
}

\tikzset{
    gcgenerationmode/.pic={
        
        \node [rectangle] (hidden_space)
            {$
                z_1
            $};
        \node [rectangle, right of=hidden_space, node distance = 2.cm, label={$\hiddenZ_{1}$}] (concat)
            {$
                \begin{bmatrix}
                    z_1, 0, h_G \\
                \end{bmatrix}
            $};
            
        \node [rectangle, draw=black, right of=concat, node distance = 2.5cm, text width=1.25cm, align = center] (decoder) {$D$};
        
        \node [rectangle, right of=decoder, node distance = 2.0cm] (mu_and_sigma_decoder)
            {$
                \hat{\mu}_1, \hat{\sigma}_1
            $};
            
        \node [rectangle, right of=mu_and_sigma_decoder, node distance = 1.5cm] (reconstructed)
            {$
                \bar y_1
            $};

        \node [rectangle, below = of concat, node distance = 2cm, label={$\hiddenZ_{2}$}] (concat2)
            {$
                \begin{bmatrix}
                    z_2, \bar y_1, h_G\\
                \end{bmatrix}
            $};
            
        \path let \p1=(hidden_space), \p2=(concat2) in node[rectangle] (hidden_space2) at (\x1,\y2) 
            {$
                z_2
            $};
            
        \node [rectangle, draw=black, right of = concat2, node distance = 2.5cm and 0.0cm, text width=1.25cm, align = center] (decoder2) {$D$};
        
        \node [rectangle, right of = decoder2, node distance = 2.0cm] (mu_and_sigma_decoder2)
            {$
                \hat{\mu}_2, \hat{\sigma}_2
            $};
        
        \node [rectangle, right of = mu_and_sigma_decoder2, node distance = 1.5cm] (reconstructed2)
            {$
                \bar y_2
            $};

        \node [below = of decoder2, xshift=0cm, yshift=1.0cm] (continue) {$\vdots$};
        \node [rectangle, below = of concat2, label={$\hiddenZ_{t}$}] (concat3)
            {$
                \begin{bmatrix}
                    z_t, \bar y_{t-1}, h_G \\
                \end{bmatrix}
            $};
            
        \path let \p1=(hidden_space), \p2=(concat3) in node[rectangle] (hidden_space3) at (\x1,\y2) 
            {$
                z_t
            $};
        
        \node [rectangle, draw=black, right of = concat3, node distance = 2.5cm, text width=1.25cm, align = center] (decoder3) {$D$};
        
        \node [rectangle, right of = decoder3, node distance = 2.0cm] (mu_and_sigma_decoder3)
            {$
                \hat{\mu}_t, \hat{\sigma}_t
            $};

        \node [rectangle, right of = mu_and_sigma_decoder3, node distance = 1.4cm] (reconstructed3)
            {$
                \bar y_t
            $};
        
        \path [draw, -latex] (hidden_space) -- (concat);
        \path [draw, -latex] (concat) -- (decoder);
        \path [draw, -latex] (decoder) -- (mu_and_sigma_decoder);
        \path [draw, -latex] (mu_and_sigma_decoder) -- (reconstructed);
        
        \path [draw, -latex, dashed] (reconstructed) -- ++(1.0,0);
        
        \path [draw, -latex, dashed] (reconstructed.south) -- ++(0,-0.4) -- ++(-7.5,0) -- ++(0,-0.9) -- ++(0.5,0);
        
        \path [draw, -latex] (hidden_space2) -- (concat2);
        \path [draw, -latex] (concat2) -- (decoder2);
        \path [draw, -latex] (decoder2) -- (mu_and_sigma_decoder2);
        \path [draw, -latex] (mu_and_sigma_decoder2) -- (reconstructed2);
        
        \path [draw, -latex, dashed] (reconstructed2) -- ++(1.0,0);
        \path [draw, dashed] (reconstructed2.south) -- ++(0,-0.4);
        
        \path [draw, -latex] (hidden_space3) -- (concat3);
        \path [draw, -latex] (concat3) -- (decoder3);
        \path [draw, -latex] (decoder3) -- (mu_and_sigma_decoder3);
        \path [draw, -latex] (mu_and_sigma_decoder3) -- (reconstructed3);
        
        \path [draw, -latex, dashed] (reconstructed3) -- ++(1.0,0);
        \path [draw, -latex, dashed] (0.5,-2.8) -- (0.5,-3.2) -- (0.9,-3.2) ;
    }
}
\newcommand{\gcgenerationmode}{\tikz \pic{gcgenerationmode};}

\tikzset{
    lcgenerationmode/.pic={
        
        \node [rectangle] (hidden_space)
            {$
                z_1
            $};
        \node [rectangle, right of=hidden_space, node distance = 2.0cm, label={$\hiddenZ_{1}$}] (concat)
            {$
                \begin{bmatrix}
                    z_1, y_0, l_1 \\
                \end{bmatrix}
            $};
            
        \node [rectangle, draw=black, right of=concat, node distance = 2.0cm, text width=1.25cm, align = center] (decoder) {$D$};
        
        \node [rectangle, right of=decoder, node distance = 2.0cm] (mu_and_sigma_decoder)
            {$
                \hat{\mu}_1, \hat{\sigma}_1
            $};
            
        \node [rectangle, right of=mu_and_sigma_decoder, node distance = 1.5cm] (reconstructed)
            {$
                y_1
            $};
        
        \node [rectangle, below = of concat, node distance = 1.5cm and 3.0cm, label={$\hiddenZ_{2}$}] (concat2)
            {$
                \begin{bmatrix}
                    z_2, y_1, l_2 \\
                \end{bmatrix}
            $};
            
        \node [rectangle, left = of concat2] (hidden_space2)
            {$
                z_2
            $};
            
        \node [rectangle, draw=black, right of = concat2, node distance = 2.0cm and 0.0cm, text width=1.25cm, align = center] (decoder2) {$D$};
        
        \node [rectangle, right of = decoder2, node distance = 2.0cm] (mu_and_sigma_decoder2)
            {$
                \hat{\mu}_2, \hat{\sigma}_2
            $};
        
        \node [rectangle, right of = mu_and_sigma_decoder2, node distance = 1.5cm] (reconstructed2)
            {$
                y_2
            $};

        \node [below = of decoder2, xshift=0cm, yshift=1.0cm] (continue) {$\vdots$};
        \node [rectangle, below = of concat2, label={$\hiddenZ_{t}$}] (concat3)
            {$
                \begin{bmatrix}
                    z_t, y_{t-1}, l_t \\
                \end{bmatrix}
            $};
        
        \node [rectangle, left = of concat3] (hidden_space3)
            {$
                z_t
            $};
        
        \node [rectangle, draw=black, right of = concat3, node distance = 2.0cm, text width=1.25cm, align = center] (decoder3) {$D$};
        
        \node [rectangle, right of = decoder3, node distance = 2.0cm] (mu_and_sigma_decoder3)
            {$
                \hat{\mu}_t, \hat{\sigma}_t
            $};

        \node [rectangle, right of = mu_and_sigma_decoder3, node distance = 1.4cm] (reconstructed3)
            {$
                y_t
            $};
        
        \path [draw, -latex] (hidden_space) -- (concat);
        \path [draw, -latex] (concat) -- (decoder);
        \path [draw, -latex] (decoder) -- (mu_and_sigma_decoder);
        \path [draw, -latex] (mu_and_sigma_decoder) -- (reconstructed);
        
        \path [draw, -latex, dashed] (reconstructed) -- ++(1.0,0);
        
        \path [draw, -latex, dashed] (reconstructed.south) -- ++(0,-0.4) -- ++(-6.6,0) -- ++(0,-0.9) -- ++(0.4,0);
        
        \path [draw, -latex] (hidden_space2) -- (concat2);
        \path [draw, -latex] (concat2) -- (decoder2);
        \path [draw, -latex] (decoder2) -- (mu_and_sigma_decoder2);
        \path [draw, -latex] (mu_and_sigma_decoder2) -- (reconstructed2);
        
        \path [draw, -latex, dashed] (reconstructed2) -- ++(1.0,0);
        
        \path [draw, -latex] (hidden_space3) -- (concat3);
        \path [draw, -latex] (concat3) -- (decoder3);
        \path [draw, -latex] (decoder3) -- (mu_and_sigma_decoder3);
        \path [draw, -latex] (mu_and_sigma_decoder3) -- (reconstructed3);
        
        \path [draw, -latex, dashed] (reconstructed3) -- ++(1.0,0);
    }
}

\title[Graph Neural Network Metamodels]{Graph Neural Networks for Capturing System Structure in Surrogate Simulation Models}

\author{Cen Wang}
\author{Peter J. Haas}
\affiliation{%
  \institution{University of Massachusetts Amherst}
  \city{Amherst}
  \country{USA}}
\email{cenwang@umass.edu}

\begin{document}

\begin{abstract}
  For large, complex simulation models, simulation metamodeling is crucial for enabling
  both rapid simulation-based prediction in operational settings and simulation-based optimization over large numbers of alternative designs.
  Existing metamodeling methods---including stochastic kriging and standard neural network metamodels---are limited to fixed-length numerical input vectors and scalar outputs, and hence cannot handle the important setting where the \emph{structure} of a simulation model (e.g., a queueing network topology or stochastic activity network layout) varies across design alternatives.
  We introduce a new \emph{framework} for simulation metamodeling that addresses this gap in two complementary ways. First, we employ graph neural networks (GrNNs) to encode variable graph structure as a metamodel input alongside real-valued and integer-ordered parameters, yielding \emph{graph metamodels} (GMMs). Second, we combine GrNNs with generative neural networks (conditional variational autoencoders and LSTMs) so that a single fitted metamodel can produce not only a summary statistic like $E[Y]$ but also i.i.d.\ samples from the output distribution or stochastic process trajectories mimicking simulation dynamics, enabling estimation of arbitrary output statistics from a single metamodel. Our metamodels can serve as surrogate models in operational or large-scale system-design
  %digital-twin
  settings.
  Furthermore, we introduce \emph{HiLo}, a novel metamodel-training method that leverages common random numbers and difference learning to substantially reduce simulation expenditure without sacrificing prediction accuracy.
  An analysis of HiLo using infinite-width neural network theory, provides what is, to our knowledge, the first formal link between neural-network metamodels and classical Gaussian-process (stochastic kriging) metamodels, and yields closed-form expressions in a simplified asymptotic setting that illuminate when and why HiLo outperforms direct training.
  Our empirical findings demonstrate that GMMs accurately model a broad range of simulation models, and that HiLo outperforms generic active-learning methods and can reduce the number of simulation replications required for training by up to approximately 80\%.
 \end{abstract}

\keywords{Simulation metamodeling, graph neural networks, generative neural networks, digital twins, surrogate models}

\maketitle

\section{Introduction}\label{sec1}

Stochastic discrete-event simulation is a powerful tool for designing and operating complex real-world systems in the face of uncertainty. Simulation incorporates deep domain knowledge and can help both in the initial design phase
and, importantly, during real-time operations by predicting near-term impacts of equipment failures, personnel changes,
and so on.
However, the full potential of simulation for better design and operation of real-world systems in the face of uncertainty has not yet been fully realized due to the high computational expense of executing large, complex simulation models. This issue is exacerbated both in operational settings, where results are needed quickly, and in system-design settings, where the number of design alternatives is very large, with each alternative requiring multiple simulation replications.

A key technique for mitigating these concerns is to build \emph{simulation metamodels}. This paper aims to enhance the effectiveness of metamodeling methods by exploiting recent advances in deep neural networks.

\para{Simulation Metamodeling} The usual goal of simulation is to approximate one or more points on a \emph{response surface} that maps a vector $x=(x_1,\ldots,x_d)$ of system parameters to a system response $y=y(x)$. Each component of $x$, i.e., each \emph{feature}, is real or integer-ordered and might represent, e.g., order arrival rates or bin capacities. The response $y(x)$ is typically a real number; for a stochastic system, it is usually a statistic of a stochastic output $Y(x)$ of interest. For example, $Y(x)$ might be the (random) average daily order retrieval time in a warehouse when the input equals $x$ and we might be interested in $\E[Y(x)]$ or $\Var[Y(x)]$ as performance measures of the system.

A simulation model produces an estimate $\hat y(x)$ of $y(x)$, e.g., estimating $\E[Y(x)]$ by generating i.i.d.\ replicates of $Y(x)$ and then averaging them. A \emph{simulation metamodel} is a mathematical function $f$ that maps a vector $x$ of simulation inputs to an output $\ybar(x)=f(x)$ that for arbitrary $x$ approximates the target response $y(x)$; see \cite{barton2020tutorial} for an introductory treatment and further references.  The idea is to execute the simulation model multiple times at each of a set of $x$-values---also called the set of \emph{design points}---and for each $x_i=(x_{i,1},\ldots,x_{i,d})$ observe the Monte Carlo estimate $\hat y_i$. Then a response surface $\ybar(\,\cdot\,)$ is fit to the $(x_i,\hat y_i)$ pairs (also called \emph{training points}); this response surface uses noisy simulation outputs to approximate the true $y(\,\cdot\,)$. Thus, for an input $x$ that has never been simulated, we can quickly evaluate $\ybar(x)$ rather than obtain a new Monte Carlo estimate $\hat y(x)$ via expensive simulation runs.
Of course, the greater the number of design points and the greater the number of simulation replications per design point, the better the approximation of $\ybar(\,\cdot\,)$ to the true response surface $y(\,\cdot\,)$.
Usually,
the value of $\ybar(x)$ amounts to a weighted interpolation of results from nearby design points. Classical methods take $\ybar$ to be a linear or polynomial function and fit the model using regression techniques. Researchers have also considered simple neural network (NN) representations of $\ybar$; see, for example, \cite{Al-Hindi04} and \cite{Kilmer94neuralnetworks}, where the latter authors construct an auxiliary neural network for the purpose of computing confidence intervals. Metamodeling methodology has been extended in other ways to quantify the uncertainty of a metamodel output by augmenting a function value  $\ybar(x)$ with prediction intervals. For example, ``stochastic kriging'' \citep{Ankenman2010stochastic}
combines a polynomial function to model the mean response, a Gaussian random field to model the ``extrinsic'' or ``metamodel'' uncertainty due to the interpolation, and Monte Carlo methods to assess the ``intrinsic'' uncertainty arising from the stochastic nature of the simulation model. The approach has been extended to handle integer inputs~\citep{SalemiSNS19}, and \citet{lam2021neural} suggested an alternative approach to prediction intervals based on an empirical optimization framework.

Metamodels usually execute faster than the original simulations by orders of magnitude. This is true of both regression-style metamodels and NN metamodels, with the high performance of the latter due to the rapid development of powerful GPU hardware and specialized software for model training and execution.  From the very beginning, therefore, researchers have recognized the potential of metamodels for simulation-based optimization; see \citet{do2022metamodel} for an extensive literature review as well as \citet{zhang2021neural} for a recent contribution. The idea is that instead of running a complicated (stochastic) optimization algorithm together with expensive simulation runs to find high quality system designs and operating policies, we can apply an optimization method to the fitted function $\ybar$.

\para{Limitations of existing metamodeling methods} Existing metamodeling methodology has a couple of key limitations. First, an input $x$ must be a fixed-length vector of real or integer-ordered values.
Thus a metamodel cannot easily represent variations in system \emph{structure}, such as changes to the layout of aisles, bins, or items in a warehouse, or changes to the sequencing and synchronization constraints on a set of activities that comprise a task such as preparing an outgoing order. In principle, structural aspects can be encoded via discrete variables---e.g., an adjacency matrix can describe graph structure.
However, such naive representations are highly inefficient, do not easily allow for structures whose representations have varying dimensions, and are further hampered by a lack of ``permutation invariance'', with mere relabeling of nodes non-intuitively yielding differing predictions \citep{Marti19}.
The second limitation is that the output of a metamodel is a real number $\ybar$ that approximates a scalar target $y$, such as $E[Y]$.
If the user decides that they are interested in a different stochastic output $Y'$---say, the maximum daily order retrieval time---then a new metamodel must be built. Indeed, a new metamodel is required even if the user remains interested in $Y$ but wants to assess other aspects of $Y$'s distribution via statistics such as moments, quantiles, or threshold-exceedance probabilities.

\begin{figure}
  \centering
  \includegraphics[scale=0.6]{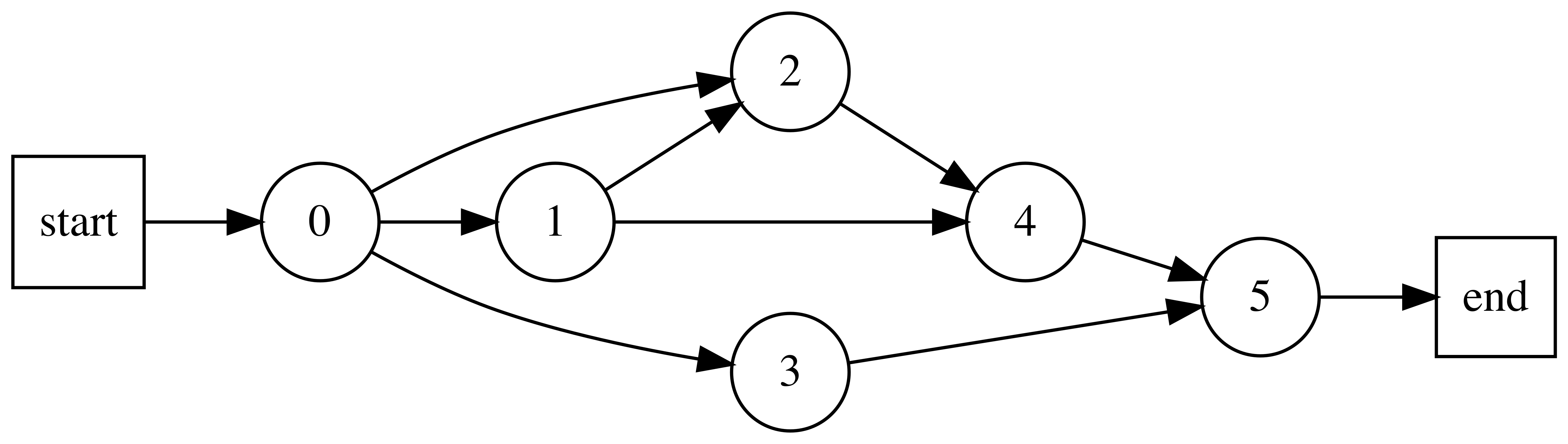}
  \caption{A stochastic activity network describing a task that comprises six activities.
  }
  \label{fig:san-example}
\end{figure}

\para{Order-assembly example}
The following simple example concretely illustrates the foregoing limitations. Consider custom order-assembly tasks performed at a warehouse; each task comprises a set of activities that can be modeled via a \emph{stochastic activity network (SAN)} of the type
described in Kim et al. (2007); see Figure~\ref{fig:san-example}. In this graph representation, each node represents an activity having a random duration. The edges represent precedence relationships between activities: an activity cannot start until its parent activities have completed. The random duration of the $i$th activity is modeled as an $\operatorname{Exp}(\lambda_i)$ random variable, where the exponential rate parameter $\lambda_i$ depends on the skill level of the worker assigned to the activity. Both the pool of available workers and the structures of the custom-assembly tasks are constantly changing.
Given an arriving assembly task and the current pool of available workers, the manager must decide immediately how to best assign workers to minimize the mean task completion time $E[Y]$. (A more complex version of this problem might also involve a pool of shared resources, such as shared tools among workers.) Simulating the task on the fly to find an optimal worker-assignment strategy for each task that comes along would be prohibitively costly, but a traditional metamodel also will not suffice. Ignoring the graph structure and just inputting the $\lambda_i$'s to a metamodel degrades the prediction accuracy. E.g., looking at the example SAN, it may be intuitively clear that an activity lying in the critical paths of many downstream activities should be assigned a skilled worker.
A traditional metamodel would not incorporate this intuition when modeling the response surface. Moreover,
the training points $(x_1,\hat y_1),\ldots,(x_q,\hat y_q)$
represent different SAN graphs with different numbers of required workers, so that the
$x_i$ vectors have different dimensions, thwarting existing methods.
Finally, if the manager starts to worry about risk and wants to estimate a probability of the form $P(Y>\tau)$, then a new metamodel would need to be built.

\begin{figure}[t!]
  \centering    \includegraphics[width=0.8\textwidth]{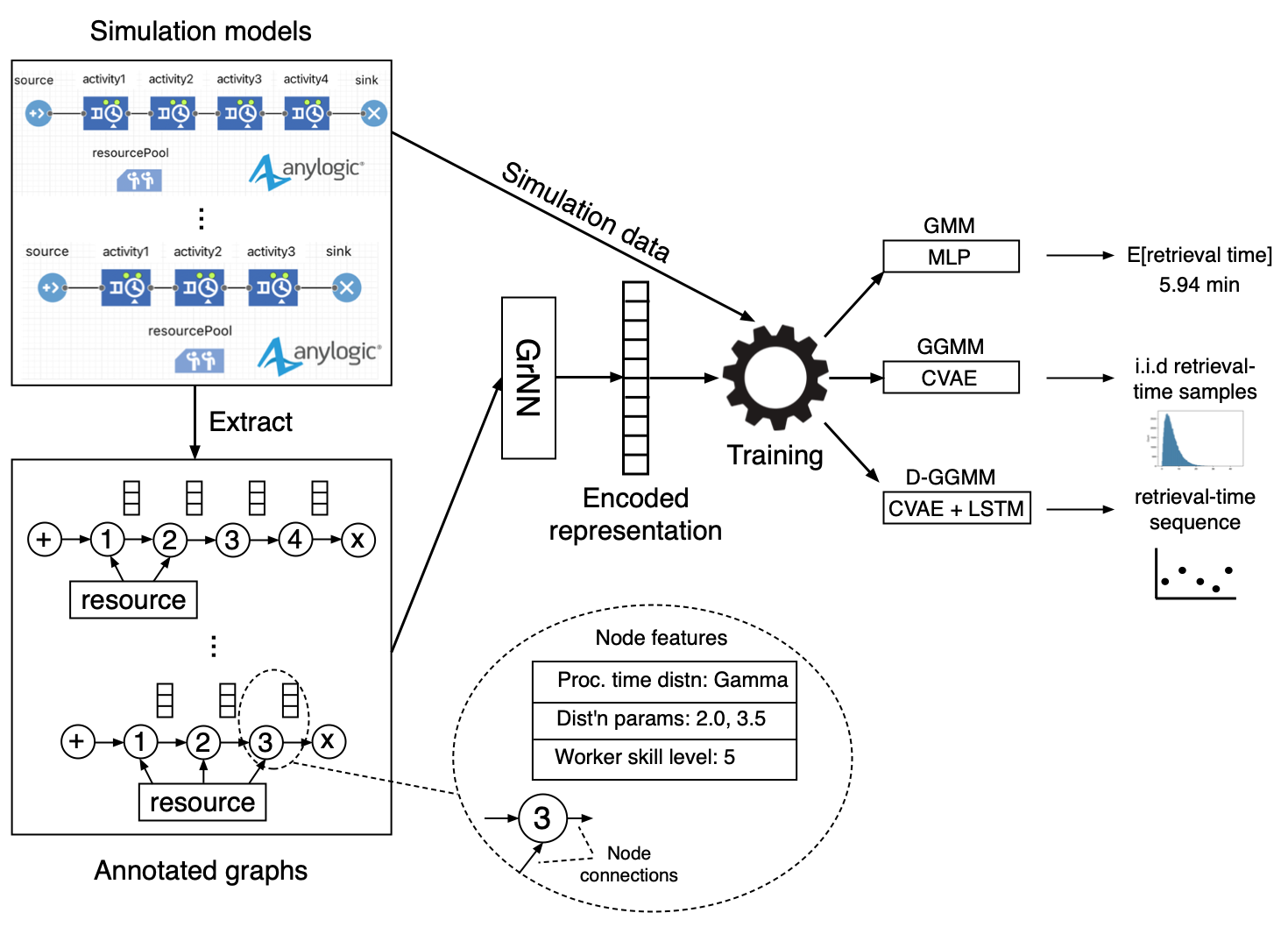}
  \caption{Graph metamodeling overview. We extract the annotated graph representation of a simulation model and encode it into a numerical vector using a GrNN. We then run the simulation model to generate output quantities of interest. The encoded vector, together with the simulation outputs, form one training point. Multiple training points---corresponding to simulations having different annotated graph structures---are used to train a neural network metamodel.
    The figure illustrates the training process; during deployment,
    we extract the annotated graph and feed it into the trained GrNN; the resulting encoded vector is then passed to a trained MLP, CVAE, or CVAE+LSTM, depending on the type of metamodel.}
  \label{fig:GMMOverview}
\end{figure}

\para{Graph and generative neural networks for metamodeling}
To enhance simulation output metamodeling, this work builds upon prior advances in simulation input modeling. Specifically, \citet{CenHH20} introduced a framework called NIM (Neural Input Modeling) that employs a type of neural network known as a \emph{variational autoencoder (VAE)} to automatically learn a complex distribution from a set of i.i.d.\ samples and then rapidly generate new samples from the learned distribution on demand. Furthermore, it was shown that incorporating \emph{Long Short-Term Memory (LSTM)} neural network components into a VAE allows learning and generation not just of i.i.d.\ sequences but also of autocorrelated stochastic processes, while allowing a very compact NN representation. More recently, the framework was extended to allow the VAE to take an additional input known as a “condition,” resulting in a \emph{Conditional VAE (CVAE)} capable of generating samples from a probability distribution conditioned on the extra information, such as interarrival times at an ice-cream shop given the average or hourly outside temperature \citep{CenH22}.

In this paper, we overcome the limitations of existing simulation metamodeling methods by using \emph{graph neural networks} (GrNNs) to represent the graph structure of a simulation model in an effective manner and then combining the GrNNs with generative neural networks. Our approach leverages the fact that many simulations of real-world systems have aspects that can be represented by a graph structure. For example, \citet{Haas91} show that a broad range of discrete-event systems can be represented via a particular class of graph-based models called stochastic Petri nets; a similar assertion holds for event graphs \citep{Schruben83}. Process interaction models, as in Arena and other simulation packages, have entities that flow through a graph of modules; see, e.g., \cite{KeltonZI24}. Incorporating this structural information can yield insights into the inner workings of a system and, as our experiments suggest, can improve simulation metamodel accuracy. Use of GrNNs and generative neural networks has been receiving increasing attention from the model-based reinforcement learning (RL) community over the past few years~\citep{MoerlandBPJ22} in applications like robotics and physics, where the typical setting is a discrete-time Markov decision process.
To our knowledge, our approach is the first to apply these ideas to metamodeling of variable-structure discrete-event simulations for operations management.

We develop a series of increasingly powerful metamodels by combining the GrNN component with different types of neural network components. Figure~\ref{fig:GMMOverview} gives an overview of our approach.

\paraIT{Graph metamodels (GMMs)} In our basic GMM approach, we take a simulation model and extract the graph structure of interest, e.g., a task graph or a warehouse layout. Each node in the graph can be \emph{annotated} with a vector of numerical input values, or ``features''. For a SAN as in our example, each node~$i$ is annotated with an activity-completion rate $\lambda_i$ corresponding to the worker who is assigned to the activity. A GrNN is then used to encode the annotated graph structure into a high-dimensional vector, or ``embedding'', which summarizes the information in the graph.  %Thus the high-dimensional embedding produced by the GrNN not only encodes how activities interconnect with each other but also the assignment of workers to activities via the $\lambda_i$'s.
The encoding efficiently and automatically captures the ``important'' aspects that differentiate one annotated graph structure from another. The encoded graph representation $h_G$ is then input into a simple \emph{multilayer perceptron (MLP)} neural network that outputs the prediction $\ybar$ of interest, such as an expected task completion time.
To our knowledge, GMMs are the first simulation metamodeling framework that leverages this type of structural information in variable-structure discrete-event simulations and hence allows a single metamodel to capture many structurally varying model instances.

\paraIT{Generative graph metamodels (GGMMs) and dynamic GGMMs (D-GGMMs)} To approximate the entire distribution of a stochastic output $Y$, GGMMs combine the GrNN embedding with a CVAE. Given a previously unseen graph structure, the trained GGMM can rapidly generate i.i.d.\ samples from an approximate conditional output distribution, allowing estimation of moments, quantiles, exceedance probabilities, and other statistics from a \emph{single} metamodel. D-GGMMs extend the same idea to stochastic output sequences by adding LSTM components to the generative network. The trained D-GGMM can generate sample paths that mimic the original simulation output process, so it can serve as a fast simulation surrogate in online operational settings.
%such as digital twins and 
%as well as for offline large-scale system design.
In this paper, we focus on GMMs and provide the technical details of GGMMs and D-GGMMs in the Supplemental Materials.

\para{Efficient metamodel training} Training a simulation metamodel can be time consuming. We therefore provide a novel training method named HiLo, which is designed to reduce the required total number of simulation runs when training a GMM. (In future work we plan to extend our techniques to handle GGMMs and D-GGMMs.)
HiLo leverages a base GMM network to train a new neural network for predicting the difference of performance measures for a pair of systems, using common random numbers (CRN) for simulation replications. This allows the use of relatively few replications per simulated system (``low resolution'') when creating the training data. The final HiLo prediction combines the output
of the difference model with ``benchmark'' data obtained by simulating a small number of systems using many replications per system (``high resolution''). In the experiments below, for a given overall replication budget, this combined procedure improves accuracy over both direct training (where all simulations use the same number of replications) and a generic active-learning method.

We also provide a theoretical analysis of HiLo using the asymptotic theory of infinite-width neural networks to derive and compare mean squared prediction errors (MSEs). This analysis establishes a connection between widely used Gaussian-process-based simulation metamodels, such as stochastic kriging \citep{Ankenman2010stochastic}, and a broad class of neural networks extending well beyond standard multilayer perceptrons. We adopt the infinite-width setting because a fully general theory for the finite-width neural networks used in practice remains out of reach.

Our theoretical analysis has a deliberately focused purpose: to provide intuition about when and why HiLo can outperform direct training and to characterize how CRNs, difference learning, high--low simulation-budget allocation, and independent benchmark estimates affect prediction error. Following \citet{Ankenman2010stochastic}, we study a simplified setting, detailed in Section~\ref{sec:ntk}, that yields tractable expressions for the MSEs and thereby enables a direct comparison between HiLo-trained and conventionally trained GMMs.\footnote{In Section~\ref{sec:multiPoint}, we provide additional support for the theoretical conclusions via a numerical experiment in the infinite-width regime using 50 training points for tractability. Note that alphabetical section identifiers, as well as equation numbers starting with an ``S'', refer to the Supplemental Materials that accompany this paper.} Our empirical statistical experiments (Section~\ref{sec:hilo-vs-al}) then test whether the resulting theoretical insights continue to hold for finite-width networks and complex training settings.

Although infinite width is an idealization, it is not entirely disconnected from practice. Prior work~\cite{arora2019exact,lee2019wide,Lee2020} has shown that a variety of infinite-width models can closely approximate the predictive performance of their corresponding finite-width neural networks, and our experiments in Section~\ref{sec:widthAblation} provide further evidence of this phenomenon in the setting of our basic GMM networks.

\para{Relationship to the conference version}
A preliminary version of this work appeared in the Winter Simulation Conference proceedings \citep{10015361}. Compared with that version, the present paper changes the GMM architecture to improve predictive performance, introduces the HiLo training algorithm, adds a theoretical analysis connecting HiLo to infinite-width neural networks and stochastic kriging, and substantially expands the experimental study.

\para{Our contributions}
The contributions of the paper can be summarized as follows.

\textit{(1) A new metamodeling framework for variable-structure simulations.} We present a unified framework---GMMs, GGMMs, and D-GGMMs---to address two limitations of standard simulation metamodels: the difficulty of treating varying system structure as a simulation input, and the restriction to scalar summary-statistic outputs. The key conceptual contribution is to show how graph neural networks, suitably adapted, can serve as the structural encoder in a simulation metamodel, and how this encoder can be coupled with MLP, CVAE and LSTM components to produce summary statistics, distributional and sample-path outputs. Although the individual neural network building blocks are established, their integration into a coherent metamodeling workflow for stochastic discrete-event simulation is novel in this paper.

\textit{(2) An adapted GrNN design for simulation metamodeling.}
We modify the architecture in \cite{chen2020simple} by converting certain manually tuned hyperparameters of the original network into learned parameters. This change reduces operational complexity by removing a potentially large tuning burden and improves predictive accuracy relative to the original architecture used in \cite{10015361}. A secondary benefit is that the resulting ``almost linear'' structure---linear vector-matrix operations plus ``ReLU'' activation functions (see Section~\ref{sec:GMM})---is compatible with mixed-integer linear programming (MILP) formulations, thus allowing a trained GMM to be used inside an optimization model; see our companion paper~\cite{cen2026opt}.

\textit{(3) HiLo: a training methodology for GMMs.} We introduce HiLo, which combines common random numbers, difference learning, and high-low replication allocation to improve the efficiency of GMM training. HiLo is new in the simulation metamodeling context. We support the method with a simplified theoretical analysis and empirical comparisons against direct training and an active-learning baseline. HiLo is of interest in its own right as an efficient NN training method.

\textit{(4) A theoretical bridge between NN metamodels and stochastic kriging.} Leveraging the asymptotic theory of infinite-width neural networks \citep{jacot2018neural,yang2021tensor}, we establish an asymptotic connection between neural-network--based simulation metamodels and classical Gaussian-process--based metamodels (stochastic kriging). This connection yields closed-form expressions for predictor MSE in a tractable two-point setting, illuminating conditions under which HiLo can outperform direct training and clarifying the role of CRNs and independence of high-resolution and low-resolution simulations. The theory should be read as simplified intuition for mean prediction, not as a finite-width guarantee for all GMM, GGMM, or D-GGMM settings.

Finally, we provide an extensive set of experiments on SANs, queueing networks, and warehouse models to empirically demonstrate the potential of our framework.

\section{Graph Metamodeling}\label{sec2}

In Section~\ref{sec:GMM}, we describe in detail the basic GMM framework. Section~\ref{sec:generative-summary} briefly summarizes GGMMs and D-GGMMs, with detailed architectures deferred to the Supplemental Materials.

\subsection{Basic GMM}\label{sec:GMM}

We consider graph structures that are extracted from simulation models.
A graph is represented as $G=(V, E)$, where $V$ is the set of nodes and $E$ is the set of edges. We currently extract the simulation graph manually; we discuss methods for automatically extracting graphs from simulation programs in Section~\ref{sec:conclusion}.
Each node~$i$ can be annotated with a feature vector $x_i \in R^d$ representing properties specific to the node.
In our SAN example, each $x_i$ is one-dimensional and contains the exponential activity-completion rate $\lambda_i$.

\para{Graph neural networks} A graph neural network (GrNN), as introduced in \cite{scarselli2008graph}, is designed to efficiently process graph data structures---which model %unstructured and
complex interactions among entities---to create an effective compressed representation that can be used for downstream analytics and that obeys  the permutation-invariance property.
For example, GrNNs have been successfully used to predict the chemical properties of molecules that are represented as graphs~\citep{gilmer2017neural} and to recommend interesting items based on a complex social network of users and items~\citep{fan2019graph}. The node annotations correspond to the usual numerical input parameters used in simulation metamodeling. GrNNs are thus well suited to simulation metamodeling of complex environments such as logistics systems, hospitals, warehouses, factories, and so on.

Our GMM network uses a specific type of GrNN called a \emph{Message-Passing Neural Network} (MPNN), originally introduced in \cite{gilmer2017neural}. An MPNN performs a prediction task by encoding a graph into a ``graph-level'' high-dimensional embedding $h_G$. The graph embedding $h_G$ then is passed through an  MLP to predict $E[Y]$.
In this way, graph structures input to the metamodel can be varied just like numerical input parameters. Consider, e.g., prediction of the expected completion time for a task described by a SAN. The MPNN would first transform the graph and the task-completion rates attached to nodes into a $k$-dimensional embedding for some large, specified value of $k$. The transformation will place similar SAN configurations near each other in the embedding space.

\para{GMMs in detail} The MPNN creates a graph-level embedding of %the SAN
the annotated graph by propagating ``neural messages'' between neighboring nodes
and then aggregating the messages over all the nodes in the graph.
This procedure is called ``message passing''. Over multiple message-passing iterations, information at local nodes spreads to the entire network. The aggregation of messages allows nodes to ``borrow'' information from each other, while respecting the local network structure.

Mathematically, an MPNN performs three steps: initialization, message passing, and regression.
In the initial (0th) iteration, the message-passing algorithm transforms each node annotation $x_i$ to a $k$-dimensional embedding $h_i^{(0)}$ via multiplication by a weight matrix $W_1$ and addition of a ``bias'' $b_1$:
\begin{align}
  h_i^{(0)} = W_1 x_i + b_1. \label{eq:embedding}
\end{align}
In general, there may be several different types of nodes and the dimension of the feature vector $x$ may vary by type. In a warehouse-design application, for example, the feature vectors for bins and items may have different dimensions. In this case
we use a different weight matrix for each type, designed so that the resulting feature embedding is $k$-dimensional regardless of type.

Next, the algorithm performs $L$ ($>1$) message-passing iterations. At iteration~$l$, each node~$i$ propagates its current embedding $h_i^{(l-1)}$ to its local neighborhood. Node~$i$ then aggregates the received neighborhood messages and combines them with its initial embedding $h_i^{(0)}$. The resulting message is transformed through linear vector--matrix operations and a component-wise ReLU activation. Formally, the updated $k$-dimensional embedding of node~$i$ is
\begin{align}
h_i^{(l)} = \ReLU \left( \Biggl((1-\alpha^{(l)})W_2 \sum_{j \in N(i)} h_j^{(l-1)} + \alpha^{(l)} h_i^{(0)} \Biggr) \Biggl((1-\beta^{(l)}) I + \beta^{(l)} W_3 \Biggr) \right),\label{eq:message-passing}
\end{align}
where $N(i)$ denotes the set of immediate neighbors of node~$i$ in an undirected graph, or the set of parents of node~$i$ in a directed graph. The activation function is defined as $\ReLU(x)=\max(x,0)$, applied component-wise. The matrices $W_2$ and $W_3$, like $W_1$ and $b_1$, are learned from training data. Although the weight matrices may in principle vary across message-passing iterations, we reuse them across layers for simplicity; in our experiments, this parameter-sharing scheme is sufficient for many practical applications.

After performing $L$ message-passing iterations, we compute the final embedding $h_G$ of the entire graph by summing the final values of the node embeddings:
\begin{align}
  h_G = \sum_i h_i^{(L)}.
\end{align}
We have thereby encoded a complex simulation graph into a $k$-dimensional embedding.

Finally, we use a shallow MLP to perform the regression task, i.e., to
compute a predictor $\ybar$ of the simulation output
$\hat y$ given an encoded graph $h_G$. The MLP comprises three fully connected layers of neurons: an input layer, a hidden layer and an output layer. (We found that a single hidden layer is sufficient for our purposes.) In the hidden layer and the output layer, each artificial neuron receives a signal from one or more neurons in the previous layer, applies a
ReLU function, and then sends the result to the next layer or outputs it, respectively. Formally, the computations for deriving an estimate $\bar y$ of $E[Y]$ given an encoded graph $h_G$ are
\begin{align}
  g_1 = \ReLU(W_4 h_G + b_3),\quad g_2 = \dropout(g_1, p),\quad \bar y = W_5 g_2 + b_4, \label{eq:mlp}
\end{align}
where,
for each element in vector $g_1$, the function $\dropout(g_1,p)$ independently sets the element to zero with probability $p$ and retains its current value otherwise (see below). The training data for the GMM consists of points of the form $(\tilde G,\hat y)$, where $\tilde G$ is an annotated graph and $\hat y$ is the estimate of $E[Y]$ produced by the simulator. During training, the weights, biases, and $(\alpha^{(l)},\beta^{(l)})$ parameters of the GrNN and MLP are iteratively adjusted to minimize the discrepancies between the true $\hat y$-values and the predicted $\bar y$-values.

\citet{hinton2012improving} proposed the dropout technique as an effective regularization method to avoid overfitting to the data during MLP training, thereby increasing the NN's generalization ability. The dropout mechanism can also be used to assess the uncertainty of the MLP model during the prediction phase by first computing $h_G$ and then executing the MLP calculation multiple times, resulting in different sets of dropped-out entries and hence different predictions of $E[Y]$; see \cite{gal2016dropout}.

\begin{remark}
This architecture has three main advantages. First, it is closely related to the simple graph convolutional architecture in \cite{chen2020simple}, but with one important modification: the coefficients $\alpha^{(l)}$ and $\beta^{(l)}$ are treated as trainable scalar parameters rather than manually tuned hyperparameters. Thus, they are learned automatically through standard backpropagation. This eliminates a costly tuning step: for the formulation in \cite{chen2020simple}, even a modest number of message-passing layers can lead to a large number of hyperparameters whose values must be tuned manually.

Second, this modification improves predictive accuracy relative to the original GMM architecture in \cite{10015361} as shown in Section~\ref{sec:GrNNcomp} %\ref{sec:experiments}
while preserving an almost-linear structure. We use the descriptive term ``almost linear'' to emphasize that all computations in Equation~\eqref{eq:message-passing} consist of linear vector-matrix operations---matrix multiplication by $W_2$ and $W_3$, vector/matrix addition, and vector (resp., matrix) scaling by $\alpha^{(l)}$ (resp., $\beta^{(l)}$)---followed by a single ReLU activation, which is itself a combination of the two linear functions $g_1(x)\equiv 0$ and $g_2(x)=x$. This distinguishes our architecture from more complex graph neural networks (e.g. \cite{li2015gated}) that rely on nonlinear sigmoid and tanh gating mechanisms.

Third, the almost-linear nature of our metamodel is useful for downstream optimization, although this is not the central focus of the present paper. Because the trained GMM consists only of linear operations and ReLU activations, it can be embedded into a mixed-integer linear programming (MILP) formulation when the GMM appears as an objective function or constraint in an optimization problem. Briefly, once training is complete, all weights and learned scalar coefficients are fixed, so each affine transformation remains linear and each ReLU relation $u=\max(v,0)$ can be represented exactly using standard big-$M$ or indicator constraints in the MILP literature. In contrast, architectures involving sigmoid or tanh activations generally do not admit tractable MILP encodings. This property enables the use of MILP solvers
%mature off-the-shelf MILP solvers, such as Gurobi,
for exact optimization over graph structure and numerical parameters simultaneously. We investigate this direction in a companion paper~\cite{cen2026opt}.
%We are currently investigating this direction in a companion paper.
\end{remark}

\subsection{Generative Extensions: GGMMs and D-GGMMs}\label{sec:generative-summary}\label{sec:GGMM}\label{sec:D-GGMM}

The basic GMM predicts a scalar response surface such as $E[Y]$. For settings in which the analyst needs distributional information rather than a single statistic, we extend the same graph-encoding idea to \emph{generative graph metamodels} (GGMMs): the GrNN embedding $h_G$ becomes the condition in a CVAE, allowing the trained metamodel to generate i.i.d.\ samples from an approximate conditional output distribution. For settings in which the output is a stochastic process, we further replace the CVAE's MLP components with LSTM components, yielding a dynamic GGMM (D-GGMM) that generates sample paths and can serve as a fast simulation surrogate; see Section~\ref{sec:app-generative-extensions} for details.
In the rest of the paper, we focus on efficient training methods and theoretical results aimed at GMMs that predict summary statistics.

\section{HiLo: Efficient Training of GMMs}
\label{sec:hilo}

Although GMMs hold considerable promise as metamodels for a wide range of simulation models, training them
raises distinct challenges that are not typically encountered in other areas of deep learning, such as computer vision and natural language processing. These latter models typically exploit large, readily available public datasets. In contrast, for a GMM to provide accurate predictions across a broad spectrum of simulation inputs, it must be exposed to a wide variety of input-output pairs during its training phase. This necessitates a computationally intensive process of running an actual simulator and collecting its outputs.
Thus it is crucial to develop efficient learning algorithms that can effectively utilize the simulation output data, thereby minimizing training costs.

``Active learning'' methods \citep{Settles12}---also known as ``sequential experimental designs''---have been widely adopted for training traditional (non-neural-network) metamodels. These techniques sequentially select input values so as to maximize the incremental increase of overall metamodel accuracy.
However, these strategies encounter notable obstacles when applied to the training of deep learning models. First, active learning necessitates the continual retraining of deep learning models as the dataset grows,
leading to significant computational costs in terms of both time and resources.
Second, use of active learning introduces additional hyperparameters---such as the number of active-learning rounds---that need to be tuned in addition to the usual deep learning model hyperparameters, e.g. number of hidden layers, significantly increasing tuning complexity.
Finally, there is evidence \citep{lowellPracticalObstaclesDeploying2019} suggesting that data points acquired for one neural network model configuration (e.g., a specific number of hidden layers or learning rate) may not be optimal for another. In the context of training metamodels, this means that, after obtaining new data points and updating the NN weights and biases, we might discover from the validation dataset (see below) that the model hyperparameters---such as the number of hidden layers, layer widths, or gradient-descent step size---are suboptimal and must be tuned. When such hyperparameter tuning leads to a substantially different network architecture, the old data points (which were adaptively selected to be most informative \emph{for the old network}) may no longer be the most informative choices for the new configuration. In other words, had the final NN hyperparameters been known in advance, the active-learning procedure might have queried a different set of design points. In this sense, some of the simulation effort spent during active learning may be %partially 
wasted.

\begin{figure}
  \centering
  \begin{subfigure}[b]{0.45\textwidth}
    \includegraphics[height=4cm]{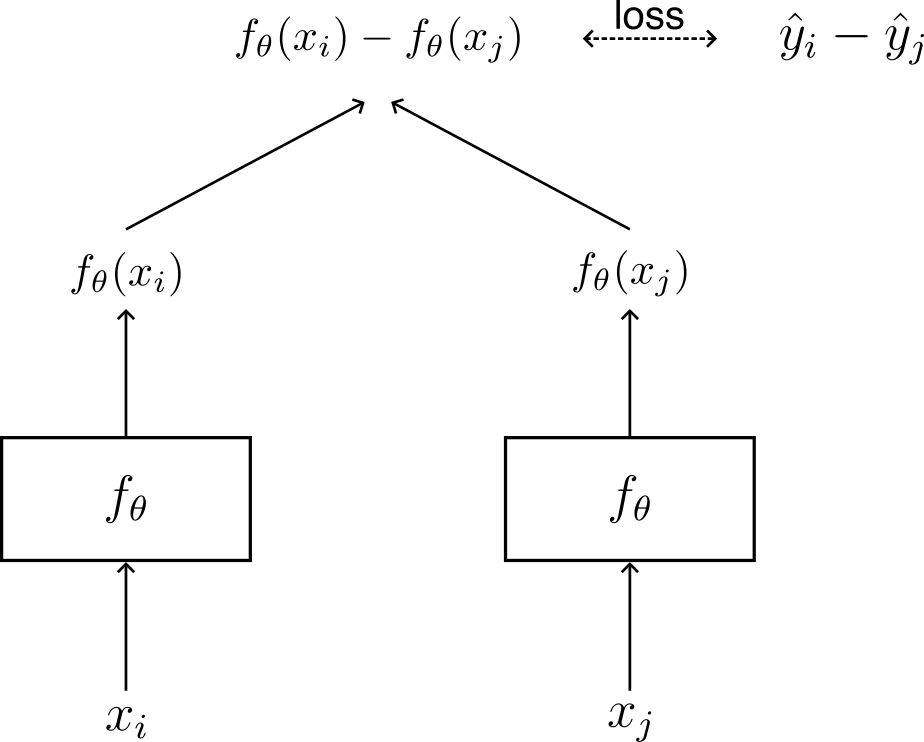}%5cm
  \end{subfigure}
  \begin{subfigure}[b]{0.45\textwidth}
    \includegraphics[height=4cm]{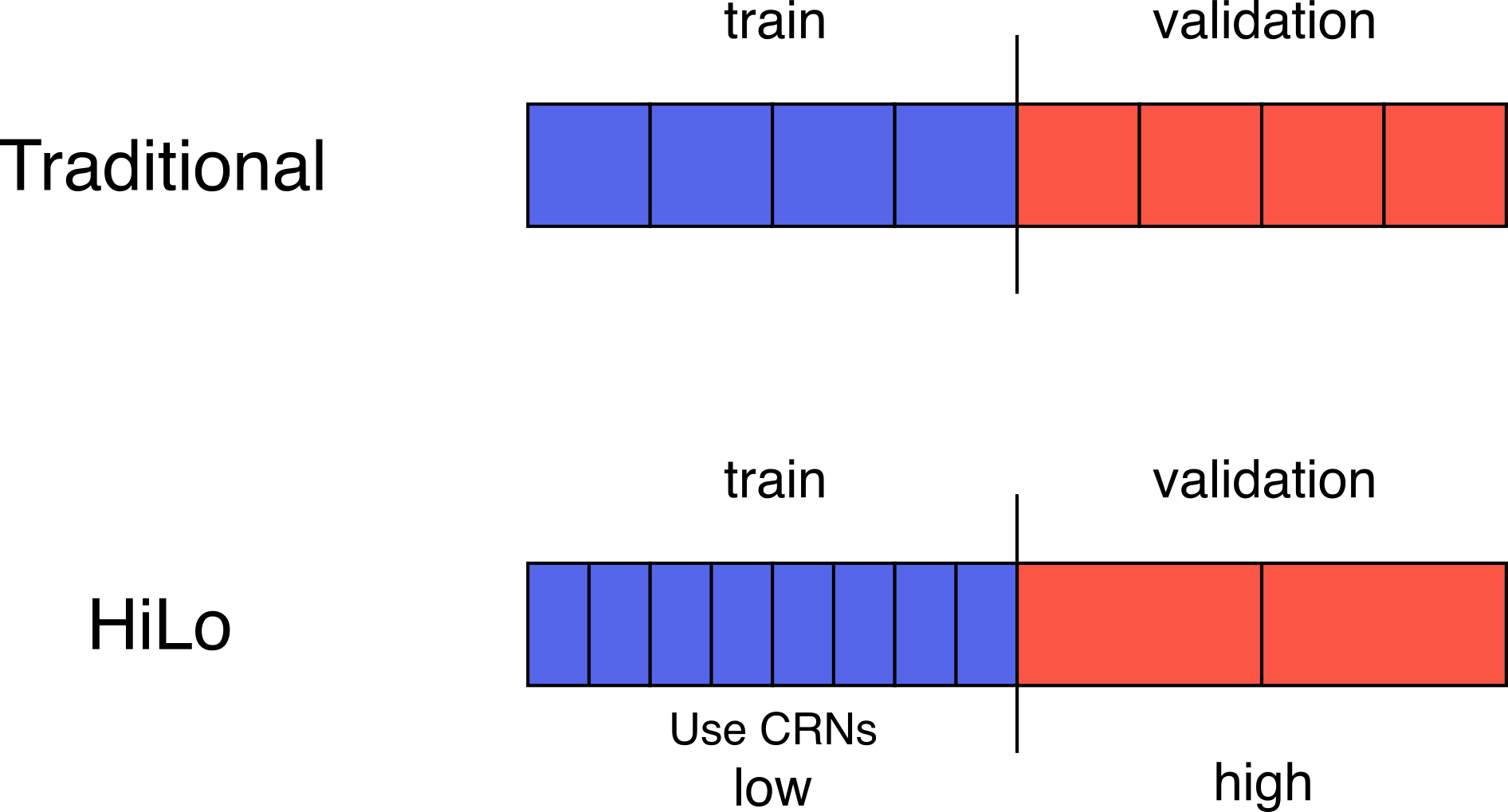}%4cm
  \end{subfigure}
  \caption{Overview of HiLo. Left: difference learning is used to predict the difference in simulation outputs from two inputs. Right: high-low budgeting provides a novel allocation of simulation replications. The width of each box indicates the number of replications allocated to the corresponding system.}
  \label{fig:hilo}
\end{figure}

To address these challenges, we present HiLo, a simple yet efficient approach for training metamodels using a limited number of simulation replications. In favorable settings, HiLo can significantly improve the prediction accuracy of GMMs while introducing minimal disruption to existing metamodel training workflows and a negligible increase in the (already very fast) network-fitting computation, with no extra costs during inference. The key ingredients of HiLo are simulation with common random numbers (CRN), difference learning, a high-low budgeting strategy for simulation replications, and a simulation protocol that maintains statistical independence between high-resolution ``benchmark'' estimates and low-resolution ``difference'' estimates. During the metamodel training phase, we modify the original GMM architecture to predict the differences between simulation outputs for system \emph{pairs}, rather than the individual outputs. When generating the low-resolution training data for the metamodel, we employ CRNs across paired systems while keeping the high-bucket benchmark replications independent of the low-bucket replications. 
Finally, we
allocate the total budget of simulation replications between two disjoint groups of systems. The ``low'' group is used for training the model on the differences; each system is simulated relatively few times. The ``high'' group is used to create the validation dataset for training and is also used as a benchmark dataset during inference; each benchmark system is simulated with enough replications to obtain a very accurate estimate. We then predict the output $\hat y$ of a system $x$ by using the difference model to accurately predict the difference between $\hat y$ and the output $\hat y_b$ of a benchmark system and then adding back the accurate estimate $\hathat y_b$ obtained via simulation; we can average such estimates over multiple benchmark points.
The key intuition of HiLo is that, when CRNs substantially reduce the noise in paired differences, the model can be trained with fewer replications per low-bucket system and with more distinct systems, thereby covering a more diverse portion of the input space during training.
Figure~\ref{fig:hilo} shows an overview of HiLo. Our current discussion focuses on the fixed-budget scenario, meaning our goal is to train as accurate a metamodel as possible when the total budget of simulation replications is specified. Our results imply that for a fixed level of accuracy, the number of required replications will be reduced.
Section~\ref{sec:hilo-details} gives the details of the HiLo method
and Section~\ref{sec:hilo-theory} provides a theoretical analysis that helps explain when and why HiLo improves prediction accuracy.

\subsection{Details}
\label{sec:hilo-details}

\textbf{Common Random Numbers.} CRN is a well-known variance reduction technique that plays a pivotal role in simulation-based comparison of systems \cite[Sec.~11.2]{Law24}. By using the same streams of random numbers across different simulations, CRN induces positive covariance between the output of the systems being compared; i.e., subjecting the systems to the same random environment allows sharper comparisons between them.
HiLo assumes that CRN can be applied effectively to the training simulations, leading to a decrease in the number of simulation replications needed per system for precise estimation of differences between pairs of systems, and hence allowing the metamodel to be trained on a more diverse set of systems for a given replication budget.
Importantly, a key reason for the effectiveness of HiLo is that CRN substantially improves the quality of the data (i.e., the estimates of performance-measure differences) used to train the difference model without requiring additional simulation replications. In other words, even when each system is simulated only a small number of times, the induced positive correlation greatly reduces the noise in the observed differences, yielding high-quality training signals for the difference-learning model.
Interestingly, previous works on metamodeling, such as \cite{10.1145/2133390.2133391}, conclude that use of CRN can degrade the metamodel prediction accuracy. However, these works focus on predicting individual performance measures whereas HiLo estimates performance-measure differences.

\textbf{High-low budgeting.} HiLo introduces a novel approach to allocating the simulation-replication budget. The idea is to use many low-precision simulation results (few replications per system) for training a difference model, while simulating a few systems to a high-precision (many replications) for later use as benchmark points for accurate predictions.

To better describe HiLo, we first review the traditional metamodel training pipeline. With a simulation budget of $N$ replications, the traditional training procedure works as follows. (i) We initially produce a dataset $\{(x_i, \hat y_i)\}_{1 \leq i \leq n}$ of input-output pairs by randomly generating $n$~systems and running $N/n$ replications of each to compute the Monte Carlo estimate $\hat y_i$ of the true performance measure $y_i$ for the $i$th system---in our setting, $x_i$ is the (embedded) annotated graph for the $i$th system.
(ii) Then, adhering to standard machine learning practices, we divide the dataset $\{(x_i, \hat y_i)\}_{1 \leq i \leq n}$ into training set $\{(x_i, \hat y_i)\}_{\text{train}}$ and validation set $\{(x_i, \hat y_i)\}_{\text{val}}$. The training set is used to learn the NN weights and biases via backpropagation, i.e., gradient descent. The trained NN is then tested on the validation set, and the results are used to tune hyperparameters if the NN accuracy is too low. The model is then retrained using the new hyperparameters, re-validated, and so on, until model accuracy is acceptable. Importantly, the validation process plays a key role in avoiding overfitting.

Note that the traditional procedure does not take direct advantage of the simulation results contained within the validation set $\{(x_i, \hat y_i)\}_{\text{val}}$ to improve the weights and biases; i.e., the validation data is not fully exploited. One potential solution is to run the training-validation loop some number of times to obtain a set of tuned hyperparameters $\mathcal{H}^*$ and then, in a final step, retrain the model parameters using the entire dataset and hyperparameters $\mathcal{H}^*$.
However, this final retraining step can potentially incur significant additional costs, and there is no guarantee that the tuned hyperparameters $\mathcal{H}^*$ will be  effective for the entire dataset.

HiLo fully exploits all of the data by partitioning
simulation replications into two buckets. The ``low'' bucket contains many systems, albeit with relatively few replications for each, comprising a low-precision dataset, where for each system~$i$ the estimate $\hat y_i$ for the corresponding performance measure $y_i$
may not be very accurate. However, this dataset suffices for training a reliable model capable of predicting differences. The ``high'' bucket contains a small set of systems with many replications each, so that for each system~$i$ the Monte Carlo estimator $\hathat y_i$ estimates the corresponding true value $y_i$ with high precision. The high-precision dataset serves two purposes. During training, it acts as the validation set, facilitating hyperparameter tuning and guarding against overfitting.
During deployment, each data point in this bucket serves as a ``benchmark'' point when making the final prediction, as described in the next paragraph.

\textbf{Difference Learning.}
For a base GMM as described in Section~\ref{sec:GMM}, denote by $f(x;\theta)$ the corresponding mapping from an annotated graph $x$ to a (real-valued) estimate $\bar y$ of the simulation output $\hat y$; here $\theta$ denotes the set of weights and biases in the GMM. During training, HiLo uses the base GMM to essentially construct a neural network $\fb(x|x';\theta)$ that predicts pairwise differences between simulation outputs. (Here ``$|$'' is the concatenation operator.) The idea is to compute optimal parameters $\theta^*$ for $f(\,\cdot\,;\theta)$ under an appropriate training regime and then predict differences as $\fb(x|x';\theta^*)=f(x;\theta^*)-f(x';\theta^*)$. Specifically, given a pair of training points  $\bigl((x_i,\hat y_i),(x_j,\hat y_j)\bigr)$ from the low bucket, both $x_i$ and $x_j$ are fed into the base GMM to compute $f(x_i;\theta)$ and $f(x_j;\theta)$, and then the difference $f(x_i;\theta)-f(x_j;\theta)$ is returned as the result. The loss for the $(i, j)$ pair is computed as the squared error between the predicted and observed differences:
\[
  L(x_i, x_j; \theta) =
  \Bigl(\bigl(f(x_i;\theta) - f(x_j;\theta)\bigr) - (\hat y_i - \hat y_j)\Bigr)^2.
\]
Feeding in many such pairs, stochastic gradient descent is used to compute the optimal value $\theta^*$. Two points merit attention:
First, although the training could potentially be slowed down by a factor of two, as $f$ must be executed twice for each pair, modern deep learning frameworks like PyTorch and JAX can avoid this issue by running the two executions in parallel. Second, the number of pairs $(i, j)$ grows quadratically with the number of systems simulated, and can potentially be quite large, so during each training step we randomly and uniformly sample a minibatch of $(i, j)$ pairs and apply stochastic gradient descent to minimize the loss, instead of considering the loss over all possible pairs.

\textbf{Computing the final estimate.} At inference time, we predict the individual performance measure for a new input $x_0$ as follows. For each benchmark point $(x_i, \hathat y_i)$ within the high bucket, we predict the performance-measure difference between $x_0$ and $x_i$ by running them through the trained metamodel, resulting in $f(x_0;\theta^*) - f(x_i;\theta^*)$
The HiLo prediction based on the $i$th benchmark point is then given by $\ybar_0^H(i) = [f(x_0;\theta^*) - f(x_i;\theta^*)] + \hathat y_i$ and the
final HiLo prediction is computed by averaging
individual predictions based on all $x_i$ benchmark points: $\ybar_0^H=(1/n_B) \sum_{i=1}^{n_B} \ybar_0^H(i)$, where $n_B$ is the number of benchmark points.
The idea is that the difference estimate is accurate due to use of CRN and the benchmark estimate is accurate due to use of many simulation repetitions, ensuring accuracy of the overall estimate.
Note that each term $\Delta_i=-f(x_i;\theta^*) + \hathat y_i$ can be computed in advance and cached, so that HiLo incurs no additional cost at inference time beyond computation of $f(x_0;\theta^*)$. Interestingly, the form of the estimator $\ybar_0^H(i)=f(x_0;\theta^*)+\Delta_i$ is reminiscent of a control-variate estimator~\cite[Sec.~11.4]{Law24}.

\subsection{Asymptotic Analysis of HiLo for a Two-point Example}\label{sec:hilo-theory}

In this section, we analyze the HiLo predictor from a theoretical perspective. We gain insight by comparing performance with a direct training-and-prediction approach and with a traditional (non-neural-network) stochastic kriging approach, all within the context of an analytically tractable example with two training points as in \citep{Ankenman2010stochastic}. Our experiments (Sections~\ref{sec:experiments} and~\ref{sec:app-generative-experiments}) are consistent with the two-point performance trends when evaluating our theoretical formulas numerically using a small number of training points (Section~\ref{sec:multiPoint}), and when empirically applying HiLo to more complex, realistic settings (Sections~\ref{sec:hilo-vs-al} and \ref{sec:hilo-vs-al-lqn}).

A generally applicable finite-sample theory for the trained GMMs considered here is currently beyond reach, largely because the finite-sample behavior of trained deep neural networks remains poorly understood. This is a broader limitation of current neural-network theory, especially for graph neural networks trained on stochastic simulation outputs.
Accordingly, we follow the neural network literature and perform our analysis under an asymptotic regime in which (i)~each weight and bias in the GMM is independently initialized prior to training according to an $N(0,\sigma^2)$ distribution for some $\sigma^2>0$, (ii)~the ``width'' (number of neurons) within each layer of the GMM goes to infinity, and then (iii)~the limit as the number of training iterations---i.e., stochastic gradient descent (SGD) steps---approaches infinity; that is, we assume a perfectly trained model. These assumptions simplify the trained neural network into an analytically tractable kernel predictor, allowing for closed-form MSE expressions and hence analytical insights that carry over empirically into more complex settings. (Our setup, which assumes that the original GMM and the difference-network GMM use the same kernel, ensures that both systems learn the same feature representations so that the performance differences between them are due solely to CRN and difference learning.)
%This kernel-regression viewpoint abstracts from finite-width representation learning and is used here to obtain tractable MSE intuition.

Under a budget of $n$ simulation replications for training, our asymptotic stochastic setting allows us to compare the mean squared prediction error (MSE) of (i)~a direct NN predictor obtained by training and then applying a GMM neural network $f(\,\cdot\,;\theta)$, (ii)~our HiLo predictor using a difference neural network $\fb(\,\cdot\,|\,\cdot\,;\theta)$, with $f(\,\cdot\,;\theta)$ as the base model, and (iii)~the traditional stochastic kriging method proposed in \cite{Ankenman2010stochastic}, which uses a Gaussian process (GP) model instead of a neural network. We train these models to compute a prediction $\ybar_0$ of the simulated performance measure $\hat y_0$ at the test data point \(x_0\) using simulation results \(\hat y_1, \hat y_2, \hathat y_1, \hathat y_2\) from systems \(x_1\) and \(x_2\); here \(\hat y_1\) and \(\hat y_2\) represent simulation-based estimates from the low bucket (correlated via CRN), while \(\hathat y_1\) and \(\hathat y_2\) are analogous simulation-based estimates from the high bucket (but independent of the low-bucket estimates and of each other)---see Section~\ref{sec:two-point-calc} for details. The MSEs for the stochastic-kriging, direct, and HiLo predictors are denoted as $\MSESK$, $\MSED$, and $\MSEHL$.

The analysis leads to two main conclusions:
\begin{enumerate}
  \item When the graph structure remains fixed across all systems, each system can be represented simply by a vector of the numerical parameters (service rates, etc.), allowing the use of traditional metamodels. Assuming that the data follows the stochastic kriging generative model given in \eqref{eq:krigingGenerative} below,
        we have $\MSEHL<\MSESK$ and $\MSEHL<\MSED$
        under the conditions that
        (i)~the use of common random numbers (CRNs) induces a significant positive correlation between the two training systems $x_1$ and $x_2$,
        (ii)~the two training points are ``distant from''  each other (weakly correlated), and
        (iii)~the test data point \(x_0\) is ``close to'' (highly correlated with)
        one training data point while being ``distant from'' (weakly correlated with) the other. We develop the intuition behind these conditions in Section~\ref{sec:insights}. These results indicate that the HiLo predictor can improve MSE performance relative to the other two methods.

  \item When the graph structure can vary among systems of interest, so that GrNNs are necessary and stochastic kriging is inapplicable, we find that
        $\MSEHL<\MSED$ under conditions (i)--(iii) above.
        Again, this indicates that the HiLo predictor can improve MSE performance relative to direct training.
\end{enumerate}

To our knowledge, this is the first study to link neural networks and GPs in the setting of metamodeling.

The rest of the section is organized as follows. In Section~\ref{sec:ntk}, we informally discuss the prior general asymptotic theory for neural networks as the network width goes to infinity and its applicability to the direct and HiLo predictors. Formal definitions and detailed proofs are given in Section~\ref{sec:proofThm1}. We also discuss the connection to stochastic kriging.
In Section~\ref{sec:two-point-calc}, we apply the asymptotic theory to derive and compare the MSEs for the three metamodels in the case of two data points.

\begin{remark}[Infinite-width theory as an analytical tool]\label{rem:finite-width}
The infinite-width limit is used here as an analytical tool to obtain tractable closed-form expressions. In practice, analysts need not use extremely wide networks to 
benefit from HiLo. 
%HiLo's practical value does not require practitioners to use extremely wide networks.
Indeed, our experiments demonstrating the advantages of HiLo use networks of modest width ($k=64$ hidden-state dimensions).
% In general, NTK theory can offer useful qualitative insights into finite-width networks: infinite-width approximations have been shown empirically to provide reasonably accurate predictions across a range of finite-width neural networks \citep{arora2019exact,lee2019wide,Lee2020}.
% Moreover, as empirical evidence for the robustness of HiLo in practical finite-width regimes, Section~\ref{sec:widthAblation} reports an ablation study varying the hidden-state dimension $k$ from 16 to 256. In these experiments, HiLo retains its performance advantage over direct training across all of these tested widths, with HiLo errors over all widths similar to each other and to the error from infinite-width Gaussian process estimator.
In general, NTK theory can offer useful qualitative insights into finite-width networks: infinite-width approximations have been shown empirically to provide reasonably accurate predictions across a range of finite-width neural networks \citep{arora2019exact,lee2019wide,Lee2020}.
Moreover, Section~\ref{sec:widthAblation} reports a micro-experiment in which a GMM is directly used to predict a mean SAN completion time as the hidden-state dimension $k$ varies from 16 to 256. The results remain stable across the tested widths and are close to those obtained from the corresponding infinite-width neural network,
%reports an ablation study in which the hidden-state dimension $k$ varies from 16 to 256. The results remain stable across the tested widths and are close to those obtained from the corresponding infinite-width neural network,
providing empirical evidence that the NTK approximation remains informative in practical finite-width regimes for our class of GMMs.
\end{remark}

\subsubsection{Asymptotic Theory for Neural Networks}
\label{sec:ntk}

As detailed in Section~\ref{sec:proofThm1}, results from \cite{arora2019exact,yang2021tensor} show that if a neural network $f(x;\theta)$ belongs to the broad class of so-called ``NETSOR$^{\top}$'' neural networks, has Gaussian-initialized weights and biases, and satisfies some additional regularity conditions, then $f$ converges to a GP under an appropriate limiting process in which the width of the GMM layers increases to $\infty$ and subsequently the number of training iterations increases to $\infty$. The kernel $\mathcal{K}(x,x')$ of the GP is the infinite-width ``Neural Tangent Kernel'' (NTK) introduced in \citep{jacot2018neural}. The mean value is
\begin{equation}\label{eq:meanf}
E[f(x)] = \mathcal{K}(x, \mathcal{X}) \mathcal{K}(\mathcal{X}, \mathcal{X})^{-1} \mathcal{Y},
\end{equation}
Here $\mathcal{X} = (x_1, \ldots, x_p)^T$ are the design points, $\mathcal{Y} = (y_1, \ldots, y_p)^T$ are the corresponding output values, $\mathcal{K}(x, \mathcal{X}) = \bigl(\mathcal{K}(x, x_1), \ldots, \mathcal{K}(x, x_p)\bigr)$, and $\mathcal{K}(\mathcal{X}, \mathcal{X})$ is the kernel matrix with $\mathcal{K}(\mathcal{X}, \mathcal{X})_{i, j} = \mathcal{K}(x_i, x_j)$ for $i,j\in[1..p]$. This formula leads immediately to a predictor $\ybar_0$ for a new system $x_0$ that takes the form of a weighted sum of the training data $\hat y_1, \ldots, \hat y_p$.
Under the idealized assumptions of the NTK framework, the GMM architecture considered here can be represented in the NETSOR$^{\top}$ formalism, so the foregoing results provide an asymptotic model for the direct GMM predictor $\yD_0$.
We then extend these results to the difference network $\fb(x|x';\theta)$ based on $f(x;\theta)$, which establishes a formula analogous to \eqref{eq:meanf}, where the NTK kernel $\Kb$ is expressed directly in terms of $\mathcal{K}$---see Equations~\eqref{eq:diffKernel} and \eqref{eq:diffPredict}. This leads to an analytically  tractable representation of the HiLo predictor $\yHL_0$ in the infinite-width regime.

As discussed in the next section, in this asymptotic regime with two training points, we can use Equations~\eqref{eq:meanf} and \eqref{eq:diffPredict} to derive explicit closed-form expressions for the direct and HiLo predictors and their MSEs in terms of the statistical parameters of the training points. Notably, each predictor resembles that of a stochastic kriging predictor as in \cite{Ankenman2010stochastic}, but differs by not including an error term corresponding to Monte Carlo uncertainty. These expressions yield insights into the predictors' performance. In the case of multiple training points, we can no longer obtain explicit MSE formulas, but can numerically evaluate Equations~\eqref{eq:meanf} and \eqref{eq:diffKernel} to obtain results that extend the qualitative observations from the two-point case; see Section~\ref{sec:multiPoint}.

\subsubsection{Two-point analysis}
\label{sec:two-point-calc}

We follow \cite{Ankenman2010stochastic} and analyze the MSE of the stochastic-kriging, direct, and HiLo predictors for a tractable two-point example under a specified generative model for the simulation data. In particular, we assume that the simulation data can be represented by the following model:
\begin{equation}\label{eq:krigingGenerative}
  y^{(j)}(x)= M(x) + \epsilon^{(j)}(x),
\end{equation}
where $y^{(j)}(x)$ is the value of the output of the $j$th Monte Carlo replication at input point~$x$, $M(\,\cdot\,)$ is a zero-mean Gaussian process (specified further below), and, for each fixed design point $x$, $\{\epsilon^{(j)}(x)\}_{j\ge 1}$ is a sequence of i.i.d.\ zero-mean random variables that are independent of $M(\,\cdot\,)$. Under CRN, the errors $\epsilon^{(j)}(x_i)$ and $\epsilon^{(j)}(x_k)$ at different design points $x_i$ and $x_k$ may be correlated for a given value of $j$, as specified below. At each design point $x_i$, we then run $n_i$ independent replications and use the sample average
$
  \hat y_i = \frac{1}{n_i}\sum_{j=1}^{n_i} y^{(j)}(x_i)
$
to train the predictors considered here. Note that we do not require the simulation noise $\{\epsilon^{(j)}(x)\}_{j\ge 1}$ to be Gaussian.

Unless otherwise noted, in the following discussion we first assume that the graph structure and set of system parameters is the same for all systems considered, so that a design point corresponds to a fixed-length vector $x \in \Re^d$ of parameter values (where $d\ge 1$).
In this scenario, traditional metamodels can be applied. Equation~\eqref{eq:krigingGenerative} corresponds to the generative model assumed under traditional stochastic kriging, with a slight simplification in that the full model also allows a mean term of the form $\mu(x)^\top \beta$, but for simplicity we assume throughout that $\beta=(0,0,\ldots,0)$. In the setting of stochastic kriging,  $M(x)$ represents the ``extrinsic'' uncertainty due to interpolation at point~$x$ of the observed output values at the training points, and the random variables  $\{\epsilon^{(j)}(x)\}_{j\ge 1}$ represent the ``intrinsic'' noise due to the Monte Carlo replications. To explore connections between stochastic kriging and GMM metamodeling for a neural network $f$, we further assume that
\begin{equation}\label{eq:CovK}
  \Cov[M(x), M(x')] = \mathcal{K}(x, x'),
\end{equation}
where $\mathcal{K}$ denotes the infinite-width NTK associated with $f(\,\cdot\,;\theta)$. (As discussed in Section~\ref{sec:proofThm1}, both kernels $\mathcal{K}$ and $\Kb$ are symmetric and positive semi-definite.)
We allow $\Cov[\epsilon^{(j)}(x), \epsilon^{(j)}(x')] > 0$ to account for the impact of CRNs.

\citet{Ankenman2010stochastic} consider a simple setting with two
training points $x_1$ and $x_2$ and corresponding simulation outputs based on $n$ replications per design point. Thus
$\hat y_i = (1/n) \sum_{j=1}^{n} y^{(j)}(x_i)$ for $i=1,2$.
The goal is to estimate $\hat y(x_0)$ for a test point $x_0$.
Let
\[
  r_{12}=\Corr[M(x_1),M(x_2)],\qquad
  r_{01}=\Corr[M(x_0),M(x_1)],\qquad
  r_{02}=\Corr[M(x_0),M(x_2)] .
\]
The special case analyzed in \cite{Ankenman2010stochastic} sets $r_{01}=r_{02}=r_0$.
The extrinsic covariance matrix $\Sigma_M$ generated by $\mathcal{K}$, the extrinsic covariance matrix $\Sigma_M(x_0, \cdot)$ between $x_0$ and the training points, and the intrinsic covariance matrix $\Sigma_e$ stemming from Monte Carlo replication are defined by
\[
  \Sigma_M = \tau^2
  \begin{pmatrix}
    1      & r_{12} \\
    r_{12} & 1
  \end{pmatrix}
  \qquad
  \Sigma_M(x_0, \cdot) = \tau^2
  \begin{pmatrix}
    r_0 \\
    r_0
  \end{pmatrix}
  \qquad
  \Sigma_e = \frac{V}{n}
  \begin{pmatrix}
    1    & \rho \\
    \rho & 1
  \end{pmatrix}
\]
respectively, where $\tau^2$ is the common variance of $M(x_0)$, $M(x_1)$, and $M(x_2)$, $V$ is the common variance of $\epsilon(x_1)$ and $\epsilon(x_2)$ (with $V$ divided by $n$ in $\Sigma_e$ due to $n$ Monte Carlo replications), and $\rho$ is the correlation coefficient of $\epsilon(x_1)$ and $\epsilon(x_2)$ due to CRN usage, with $\rho > 0$ if CRN is enabled.

We consider a similar setup in the context of HiLo, where, for simplicity, $x_1$ and $x_2$ are in both the high bucket and the low bucket.
In general, the low and high buckets typically contain different systems (e.g., many systems in the low bucket, a few benchmark systems in the high bucket); the experiments in Section~\ref{sec:experiments} and the multi-point numerical analysis in Section~\ref{sec:multiPoint} use this more general setup and confirm the insights derived here.
A many-system derivation would more closely match practice but would obscure the main mechanisms; we therefore use the two-point case for exposition and rely on the experiments and multi-point numerical analysis to examine the broader setting.
Here $\hat y_1$ and $\hat y_2$ are the simulation-based estimates for the low bucket and $\hathat y_1$ and $\hathat y_2$ are simulation-based estimates for the high bucket. For a fixed value $\beta\in [0,1]$ we assume $\beta n$ replications per design point in the low bucket and $(1-\beta)n$ replications per design point in the high bucket. The extrinsic covariance matrix $\Sigma'_M$ is of the same form as $\Sigma_M$ above, but now we allow $r_{01}$ and $r_{02}$ to differ
so that
$\Sigma'_M(x_0,\cdot)^\top=\tau^2(r_{01},r_{02})$.
We keep the two correlations distinct because the HiLo comparison below depends on whether the test point is closer to one training point than to the other.
The intrinsic covariance matrix of $(\hat y_1,\hat y_2,\hathat y_1,\hathat y_2)$ is given by
\begin{equation}\label{eq:Sigmap}
  \Sigma_e' =
  \begin{pmatrix}
    \frac{V}{\beta n}      & \frac{V}{\beta n} \rho & 0                     & 0                    \\
    \frac{V}{\beta n} \rho & \frac{V}{\beta n}      & 0                     & 0                    \\
    0                      & 0                      & \frac{V}{(1-\beta) n} & 0 \cr
    0                      & 0                      & 0                     & \frac{V}{(1-\beta)n}
  \end{pmatrix}.
\end{equation}
The zero off-diagonal blocks in $\Sigma_e'$ indicate that the \emph{intrinsic} Monte Carlo-error covariance between low- and high-bucket estimates is zero because independent random numbers (distinct seeds) are used across the two buckets. Importantly, the total outputs need not have zero covariance: low- and high-bucket estimates still share the response-surface component governed by the Gaussian process $M(\cdot)$. Thus, the independence assumption applies only to the intrinsic Monte Carlo errors, not to the shared extrinsic response surface.

We now develop three predictors for $\hat y_0$: (i) an estimator that directly uses stochastic kriging, (ii) an estimator based on training an infinite-width NN $f$ and (iii) an estimator that uses HiLo with an infinite-width difference-learning NN $\fb$. The direct stochastic kriging estimator serves as a baseline since it is an MSE-optimal predictor under our assumed generative model \eqref{eq:krigingGenerative}; see the Online Companion to \cite{Ankenman2010stochastic}.
However, MSE optimality in this setting
does not imply that the estimator cannot be outperformed. In particular, stochastic kriging
uses only $\hat y_1$ and $\hat y_2$ as training data, whereas the HiLo predictor uses
the new information structure introduced by low-bucket difference data with independent high-bucket benchmark estimates.

\textbf{Stochastic kriging:}
Under the generative model~\eqref{eq:krigingGenerative}, the minimum MSE estimator $\ySK_0$ of the performance measure with input $x_0$ is given by Equation~(6) in \cite{Ankenman2010stochastic}:
\begin{equation}\label{eq:pred-sk}
  \ySK_0 = \Sigma_M(x_0, \cdot)^\top (
  \Sigma_M + \Sigma_e)^{-1} \mathcal{Y}.
\end{equation}
In the two-point case, we can write the predictor as $\ySK_0 = a_{\text{S}} \hat y_1 + b_{\text{S}} \hat y_2$ where
\begin{align*}
  c =            & \left(\frac{V \rho}{n} - \frac{V}{n} + r_{12} \tau^{2} - \tau^{2}\right) \left(\frac{V \rho}{n} + \frac{V}{n} + r_{12} \tau^{2} + \tau^{2}\right) \\
  a_{\text{S}} = & - \tau^{2} \left(\frac{V r_{01}}{n} - \frac{V r_{02} \rho}{n} + r_{01} \tau^{2} - r_{02} r_{12} \tau^{2}\right) / c                                   \\
  b_{\text{S}} = & \tau^{2} \left(\frac{V r_{01} \rho}{n} - \frac{V r_{02}}{n} + r_{01} r_{12} \tau^{2} - r_{02} \tau^{2}\right) / c
\end{align*}
The corresponding minimal MSE is given by
\begin{equation}\label{eq:MSE-SK}
  \begin{split}
    \MSESK =\tau^2\Biggl(1 - \frac{\tau^2(r_{01}-r_{02})^2/2}{(1-r_{12})\tau^2+(1-\rho)V/n}
    -\frac{\tau^2(r_{01}+r_{02})^2/2}{(1+r_{12})\tau^2+(1+\rho)V/n}\Biggr),
  \end{split}
\end{equation}
which reduces to Equation~(10) in \citep{Ankenman2010stochastic} when $r_{01}=r_{02}$.

\textbf{Direct NN method:} From Equation~\eqref{eq:meanf}, the predictor for an infinite-width neural network is
\begin{equation}\label{eq:pred-iwnn}
  \yD_0 = \mathcal{K}(x_0, \mathcal{X}) \mathcal{K}(\mathcal{X}, \mathcal{X})^{-1} \mathcal{Y} = \Sigma_M(x_0, \cdot)^\top \Sigma_M^{-1} \mathcal{Y},
\end{equation}
where the second equality follows from \eqref{eq:CovK}.
The predictor can be written as $\yD_0 = a{_\text{NN}} \hat y_1 + b_{\text{NN}} \hat y_2$ where
\begin{equation}\label{eq:NNcoef}
  a_{\text{NN}} = (r_{02} r_{12}- r_{01})/(r_{12}^{2} - 1)\quad\text{and}\quad b_{\text{NN}} = (r_{01} r_{12} - r_{02})/(r_{12}^{2} - 1).
\end{equation}
The MSE is
\begin{equation}
\label{eq:mse-nn}
  \begin{split}
    \MSED&=\frac{1}{(1-r_{12}^2)^2} \Bigl( (1 - r_{12}^2) (1 - r_{01}^2 - r_{02}^2 -
    r_{12}^2 + 2 r_{01} r_{02} r_{12})  \tau^2                                                                          \\
                                          & \quad+ \bigl((r_{01}^2 + r_{02}^2) (1 + r_{12}^2)-4 r_{01} r_{02} r_{12}  -
    2 (r_{02} - r_{01} r_{12}) (r_{02} r_{12}-r_{01}) \rho\bigr) V/n\Bigr).
  \end{split}
\end{equation}

Comparing Equations~\eqref{eq:pred-sk} and \eqref{eq:pred-iwnn}, we can see that the only difference in the two methods is that stochastic kriging has an explicit model for the intrinsic error term but the infinite-width neural network does not. This means that Equation~\eqref{eq:pred-iwnn} will lead to a higher MSE because it does not properly account for intrinsic errors. (If the simulation is deterministic so that $V=0$, then both stochastic kriging and the direct method yield the same predictor and corresponding MSE value.)

\textbf{HiLo prediction:} In our two point example, the HiLo method predicts the performance measure $\hat y_0$ by first predicting the differences of system 0 and benchmark systems 1 and 2 and then computing
\begin{equation}\label{eq:y0-pred}
  \yHL_0 = \frac{1}{2}\bigl(\fb(x_0|x_1;\theta^*)+\hathat y_1+\fb(x_0|x_2;\theta^*)+\hathat y_2\bigr)
\end{equation}
Here, $\fb(x_i|x_j;\theta^*)=f(x_i;\theta^*)-f(x_j;\theta^*)$ is the neural network that estimates $\hat y(x_i)-\hat y(x_j)$ and $\hathat y_i$ is the Monte Carlo estimate of $y(x_i)$ from the high-resolution bucket.

We can use the difference-learning analogue of Equation~\eqref{eq:meanf}---given as Equation~\eqref{eq:diffPredict}---to predict $\fb(x_0|x_1;\theta^*)$ and $\fb(x_0|x_2;\theta^*)$ in the infinite-width regime, where the kernel $\Kb$ is expressed in terms of $\mathcal{K}$ and can be calculated entirely from $\Sigma_M'$ in our two-point example.
Therefore, Equation~\eqref{eq:y0-pred} can be written as
\begin{align} \label{eq:derive-1}
  \yHL_0 = \frac{1}{2} \bigl(\Kb(x_0|x_1, x_2|x_1)\Kb(\Xb, \Xb)^{-1} \Yb + \hathat y_1 + \Kb(x_0|x_2,x_2|x_1) \Kb(\Xb, \Xb)^{-1} \Yb + \hathat y_2\bigr).
\end{align}
In our two-point setting, there is only one training point difference, so that $\Yb=(\hat y_2-\hat y_1)$ and the matrix $\Kb(\Xb,\Xb)$ reduces to the constant $- 2 r_{12} \tau^{2} + 2 \tau^{2}$. It follows that we can write the predictor in the form
$\yHL_0 = a_{\text{H}} \hat y_1 + b_{\text{H}} \hat y_2 + (\hathat y_1 + \hathat y_2)/2$
where
$a_{\text{H}} = (r_{02} - r_{01})/(2 r_{12} - 2)$ and $b_{\text{H}} = (r_{01} - r_{02})/(2 r_{12} - 2)$.
One notable feature of this predictor is that when $r_{01} = r_{02}$, we find that $a_{\text{H}}=b_{\text{H}}=0$ so that $\yHL_0$ reduces to $(\hathat y_1 + \hathat y_2)/2$; in contrast, the weight coefficients for the stochastic kriging predictor $\ySK_0$ depend on $r_{01}$, $\rho$, and so on. The MSE of the HiLo predictor is
\begin{equation}
    \label{eq:mse-hilo}
  \begin{split}
    \MSEHL=  \Bigl(3-2r_{01}-2r_{02}+r_{12}-\frac{(r_{01}-r_{02})^2}{1-r_{12}}\Bigr)\frac{\tau^2}{2} +
    \Bigl(\frac{1}{1-\beta}+\frac{(r_{01}-r_{02})^2(1-\rho)}{\beta(1-r_{12})^2}\Bigr)\frac{V}{2n}
  \end{split}
\end{equation}

\begin{figure}[t!]
    \centering
    \begin{minipage}{0.45\textwidth}
        \centering
        \includegraphics[width=4cm]{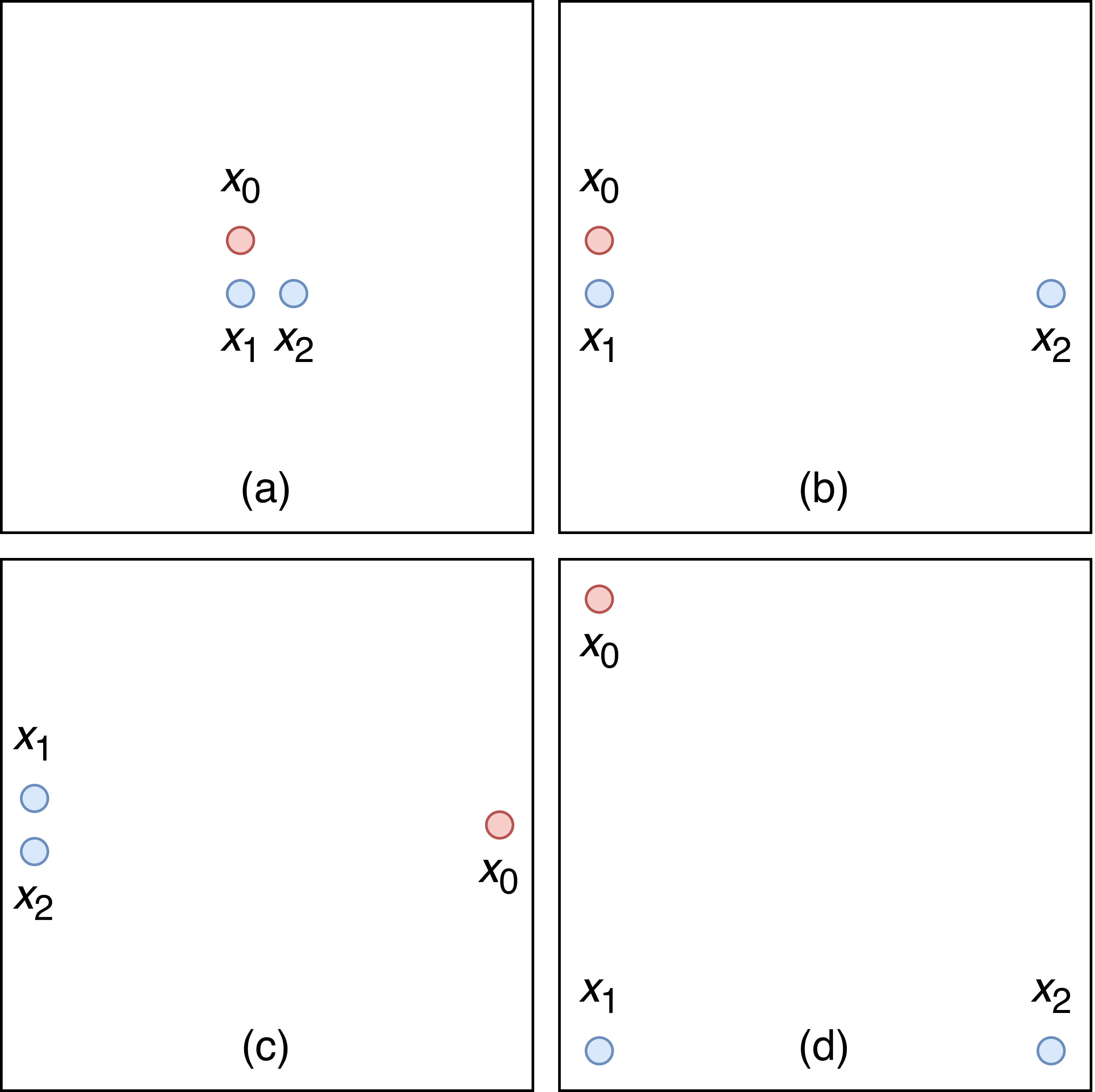} % Replace with your image path
    \end{minipage}
    \begin{minipage}{0.45\textwidth}
        \centering
        \includegraphics[width=3cm]{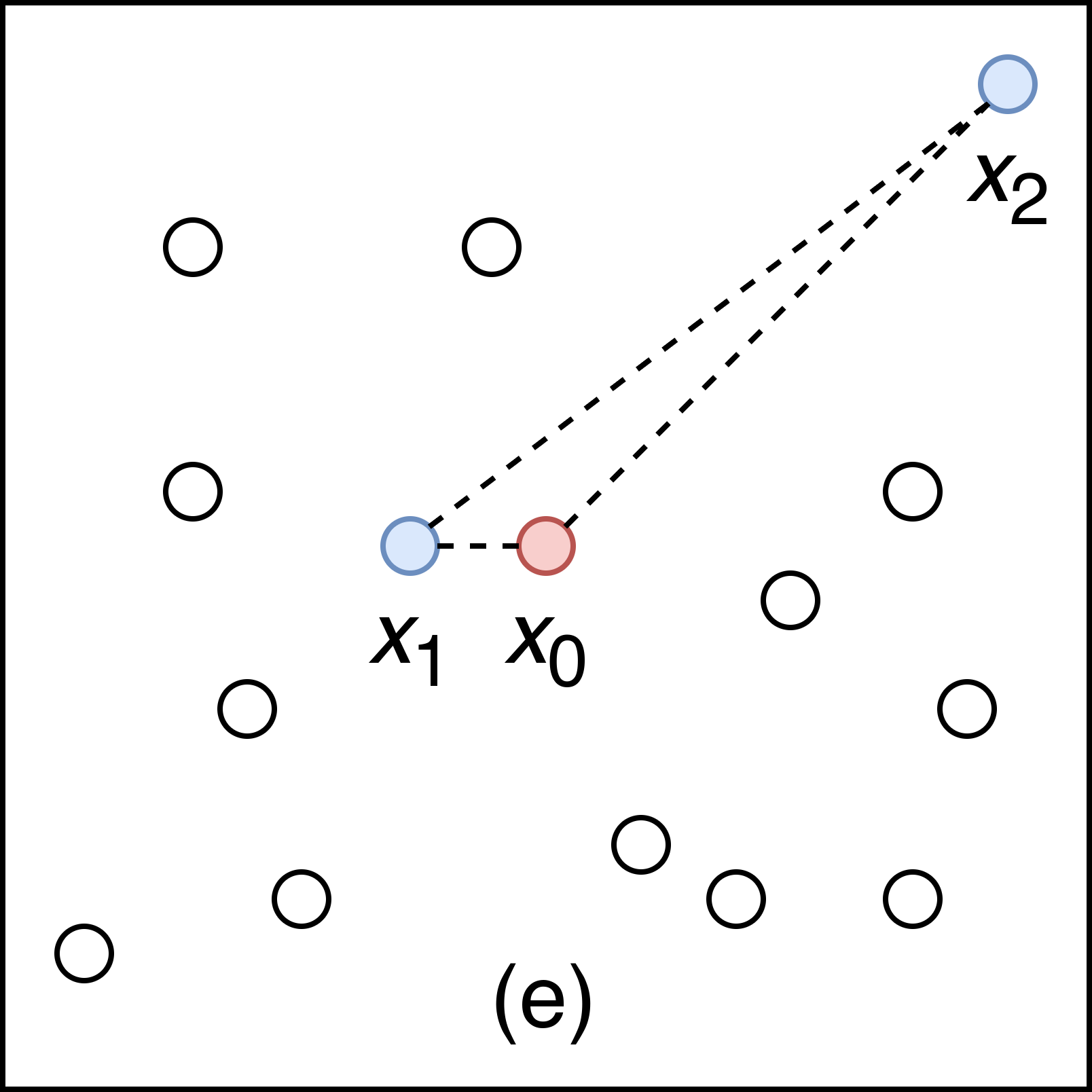} % Replace with your image path
    \end{minipage}
    \vspace{5mm}
    \caption{Scenarios illustrating (i) how varying distances among training points and test point influence the comparative performance of direct training and HiLo, and (ii) real-world training points and test point.}
    \label{fig:hilo-intuition}
\end{figure}

\subsubsection{Insights from Two-Point Analysis}\label{sec:insights}

The MSE expressions given above lead to a variety of insights about the performance of the various metamodel training methods.

\textbf{Comparing HiLo and direct training:} We first use the above results to compare the HiLo method to direct training of neural networks. Specifically, we provide intuition and analysis for our prior assertion, given at the beginning of Section~\ref{sec:hilo-theory}, that the HiLo method performs better than direct training provided that
(i) the CRN technique introduces a strong positive correlation $\rho$,
(ii) the extrinsic correlation $r_{12}$ is close to 0, and
(iii) one of $r_{01}$ or $r_{02}$ is close to 0, while the other is close to 1.

Intuitively, Condition (i) suggests that the difference estimates will exhibit high precision, thereby resulting in high-precision HiLo estimates. Indeed, when $\rho = 1$ (i.e., the Monte Carlo errors are perfectly correlated), the difference between two systems can be estimated with no error. To better understand Conditions (ii) and (iii), note that the extrinsic correlation between two $x$ values generally acts as a proxy for the distance between them: a correlation close to 1 implies that points are close, while a correlation close to 0 implies that the points are far apart. Now consider the four scenarios depicted in Figure~\ref{fig:hilo-intuition}(a)--(d), assuming Condition (i) holds.

\begin{itemize}
\item \textit{All Points Very Close:}
   Figure~\ref{fig:hilo-intuition}(a) represents a scenario where all points are very close, i.e., $(r_{12}, r_{01}, r_{02}) \approx (1, 1, 1)$. In this case, the direct training method is expected to perform well since the proximity of all points ensures good predictive power. Although HiLo can provide a highly accurate difference estimate in this scenario, it offers no additional benefit because all three points coincide, making the difference \emph{a priori} close to 0.
   Mathematically, if we set $\rho=1$ and $r_{01}=r_{02}=r_{12}=1-\epsilon$, then the MSEs of direct training and HiLo---Equations~\eqref{eq:mse-nn} and~\eqref{eq:mse-hilo}---converge to $V/n$ as %$(r_{12}, r_{01}, r_{02}) \to (1, 1, 1)$
   $\epsilon\downarrow 0$, indicating equal performance.

\item \textit{One Training Point Far Away:}
   Figure~\ref{fig:hilo-intuition}(b) illustrates a scenario where one of the training points is far from the others, e.g., $(r_{12}, r_{01}, r_{02}) \approx (0, 1, 0)$. This is the scenario where HiLo outperforms direct training. For the latter method, the metamodel uses the response $\hat{y}_2$ at the distant point $x_2$ during training, which contributes little predictive power for $x_0$, effectively wasting some simulation replications. By contrast, HiLo leverages (i) the high-precision estimate $\hathat{y}_2$, (ii) the accurate estimate of the response difference between the response for $x_1$ and $x_2$, leading to an accurate estimate of the $x_1$ response, and (iii) the fact that $x_0$ is close to $x_1$ and thus the response difference between of $x_0$ and $x_1$ will be close to 0, so that the accurate estimate of the response at $x_1$ carries over to an accurate estimate of the response at $x_0$.
   Indeed, when $r_{01}=0$, $r_{02}=1$, and $r_{12}=0$, the MSEs become:
   \[
   \MSED = \frac{V}{n}, \quad \MSEHL = \frac{V}{n} \cdot \frac{1}{2} \left( \frac{1}{1-\beta} + \frac{1-\rho}{\beta} \right).
   \]
   The ratio $r(\beta, \rho) = \MSEHL / \MSED = \frac{1}{2} \left( \frac{1}{1-\beta} + \frac{1-\rho}{\beta} \right)$ determines when HiLo is more effective: When $r(\beta, \rho) < 1$, HiLo outperforms direct training. Notably, when $\rho \to 1$ and $\beta \to 0$,
   HiLo can reduce the MSE by up to a factor of 2 compared to direct training; equivalently, a desired level of accuracy can be achieved using 50\% fewer training replications. Intuitively, in this ideal case where $\rho\to 1$, then differences can be estimated almost perfectly with very few simulation replications, so the lowest MSE is achieved for very small values of $\beta$, and increasing $\beta$ will just degrade the benchmark estimates without improving the difference estimate. (In empirical experiments---see Section~\ref{sec:experiments}---we observed reductions in required training replications of up to 80\%.)

\item \textit{Test Point Far Away:}
   Figure~\ref{fig:hilo-intuition}(c) shows a scenario where the two training points are close, but the test point is far away, e.g., $(r_{12}, r_{01}, r_{02}) \approx (1, 0, 0)$. According to Equation~\eqref{eq:NNcoef}, direct training yields a prediction of $0$, the prior mean of the Gaussian process. In contrast, the HiLo predictor in Equation~\eqref{eq:derive-1} produces $\frac{1}{2}(\hathat{y}_1 + \hathat{y}_2)$, the average of the two high-bucket estimates. The resulting MSEs are:
   \[
   \MSED = \tau^2, \quad \MSEHL = \frac{V}{2n(1-\beta)} + 2 \tau^2.
   \]
   The limiting minimum of $\MSEHL$ is approached as $\beta \downarrow 0$, which aligns with the fact that the HiLo predictor relies solely on the two high-bucket estimates in this scenario so that maximizing the simulation replications spent in the high bucket ensures high quality estimates for $\hathat{y}_1$ and $\hathat{y}_2$. However, even with this optimal configuration, direct training has a better MSE performance. This result is intuitive: the prior mean of $0$ represents the best prediction when information about the remote test point $x_0$ is limited. Conversely, the HiLo predictor assumes the response surface at $x_0$ behaves similarly to that of the local training points $x_1$ and $x_2$, despite lacking supporting information.

\item \textit{All Points Far Apart:}
   Finally, Figure~\ref{fig:hilo-intuition}(d) represents a scenario where all points are far apart, i.e., $(r_{12}, r_{01}, r_{02}) \to (0, 0, 0)$. Here, the predictions are the same as the previous scenario and the MSEs are also similar
   \[
   \MSED = \tau^2, \quad \MSEHL = \frac{V}{2n(1-\beta)} + \frac{3}{2} \tau^2.
   \]
   As before, the limiting minimum $\MSEHL$ is approached as  $\beta \downarrow 0$, with direct training yielding a lower MSE than HiLo. The reasoning mirrors the previous scenario; but HiLo performs slightly better  because the average is taken from two distinct regions at $x_1$ and $x_2$, thereby incorporating more information.
\end{itemize}

The two-point calculation suggests a heuristic intuition for many-point settings. In randomly sampled training sets, configurations resembling the scenario $(r_{12}, r_{01}, r_{02}) \approx (0, 1, 0)$ may arise frequently: as more training data points are sampled across the input space, a test data point is increasingly likely to be near some training data points while remaining distant from others, mirroring the case where $r_{01} = 0$ and $r_{02} = 1$. Additionally, the diverse distribution of training data in the input space implies that, for any training data point, there will exist others that are distant, similar to our case where $r_{12} = 0$. This idea is illustrated in Figure~\ref{fig:hilo-intuition}(e).
  Our experiments in Section~\ref{sec:experiments} provide evidence supporting these conjectures.

\textbf{Comparing stochastic kriging, direct training, and HiLo:} Since we found that HiLo performs well when $\rho \to 1$, here we set $r_{01}=0$, $r_{02}=1$, $r_{12}=0$, and $\rho=1$ and derive:
  $$
    \MSED / \MSESK = 2 \frac{V/n}{\tau^2} + 1,
  $$
  which indicates that the relative performance of direct training and stochastic kriging depends on the balance between extrinsic variance ($\tau^2$) and intrinsic variance ($V/n$). Specifically, when $\tau^2 \gg V/n$, we find that $\MSED/\MSESK \approx 1$, meaning their MSE performances are nearly equivalent. \emph{Under this same condition} ($\tau^2 \gg V/n$ and $\rho \to 1$), the HiLo method can achieve an MSE approximately half that of direct training (by the previous analysis), and therefore also approximately half that of stochastic kriging. To explain this result, recall that the key difference between stochastic kriging and the neural network methods is that the latter methods do not correctly model the impact of intrinsic variance---if the intrinsic variance is strongly dominated by the extrinsic variance, then this difference becomes unimportant, and the performance advantage of HiLo over direct training (and hence over stochastic kriging) emerges from its use of difference learning with CRNs.

\textbf{Effect of common random numbers:} We observe that the MSE of the HiLo predictor is decreasing when $\rho$ increases. In fact, it can be shown that $\partial \text{MSE}/\partial \rho$ is always negative for the HiLo predictor, so that using CRN is beneficial in HiLo.

\textbf{Necessity of low-bucket and high-bucket independence:} We note that the independence of high-bucket and low-bucket replications---i.e., use of independent benchmark points---is essential for achieving good performance. Had we simply substituted $\hat y_1$ and $\hat y_2$ from the low bucket in place of the independent estimators $\hathat y_1$ and $\hathat y_2$ from the high bucket in the HiLo predictor, the modified predictor would have the form $a \hat y_1 + b \hat y_2$ for some $a$ and $b$. The MSE of this predictor can never be less than that of the stochastic-kriging predictor based on the same training dataset because stochastic kriging is MSE-optimal.

\textbf{Combining stochastic kriging and HiLo:} As discussed in Section~\ref{sec:HiLoKriging}, our results point to some theoretical benefits of using HiLo training for stochastic kriging metamodels. However, there are significant practical challenges, so this is a topic for future work.

\textbf{Extension to annotated graphs:} Our results on the superiority of HiLo over naive direct training immediately extend to situations where the input data are annotated graphs. That is, $\MSEHL < \MSED$ under the conditions given previously. We can no longer make comparisons with stochastic kriging, however, since this method cannot accommodate graph-structured data.

\section{Experiments}\label{sec:experiments}

We describe several preliminary experiments in which GMMs were used for prediction in the context of SAN and queuing models and in which HiLo was used to reduce GMM training cost. %In all cases the metamodels provided accurate results.
Section~\ref{sec:app-generative-experiments} contains additional experiments that further support the findings discussed in this section, as well as experiments that use GGMMs and D-GGMMs for distributional estimation, stochastic optimization, and surrogate simulation.
The experiments are organized as follows. Section~\ref{sec:SANpredict} evaluates a GMM without HiLo and compares its performance with standard machine-learning metamodels, including linear regression, Gaussian-process metamodeling, and multilayer perceptrons. The results show that explicitly encoding the graphical structure of the simulation model can substantially improve predictive accuracy. Section~\ref{sec:hilo-phi} then studies the HiLo approach and shows that HiLo can greatly reduce the required number of simulation replications during training while maintaining high prediction accuracy. Section~\ref{sec:hilo-vs-al} compares HiLo with an active-learning baseline. 
%Additionally, Sections~\ref{sec:GGMMSAN} and~\ref{sec:dggmm-lqn} demonstrate the use of GGMMs and D-GGMMs for generative modeling, including distributional estimation and surrogate simulation.
For all experiments, we used an AMD Ryzen~5~3600 6-Core CPU processor with 48 GB of RAM to run the simulations in order to generate training and testing points;
the simulations are written in Python and Rust~1.62.0 and run in parallel.
In general, the overall processing time for running these independent simulations will decrease linearly as more processors are added. To train the neural networks, we used an NVIDIA GeForce GTX~1660 SUPER GPU. The GrNN models used $L=4$ message-passing iterations, trained with the Adam optimizer at a learning rate of 0.001.

\subsection{A GMM for Predicting Expected Task Completion Time in a SAN}\label{sec:SANpredict}

We first used a GMM---with hidden-state dimension $k=64$ for the GrNN and with 64 neurons for the MLP component---to predict the expected completion time of a SAN of the type shown in Figure~\ref{fig:san-example}.
In this initial example, we did not use the HiLo approach; thus, the results here serve as a baseline for comparison with HiLo in Section~\ref{sec:hilo-phi} and \ref{sec:hilo-vs-al}, where we demonstrate significant improvements in prediction accuracy for a given training budget.
Our training dataset consisted of 1{,}000 randomly generated SANs and, for each, their corresponding expected completion time estimated over 100 replications.
We constructed a random SAN by (i) selecting the number of activities $N$ randomly and uniformly from the range $[3..10]$,
(ii) generating a random graph by adding a directed edge between each node pair $(i,j)$ with probability 0.5, independently of all other pairs, and (iii) assigning an activity rate $\lambda_i$ to each node~$i$ chosen uniformly from $[1,4]$. In step~(ii), we actually restrict attention to pairs $(i,j)$ with $i<j$ to ensure that the SAN graph is acyclic, and we add edges from the start node and to the end node as needed to ensure that each intermediate node is contained in at least one path from the start to the end node.
We tested our method on a dataset comprising 2{,}000 SANs (generated independently of the SANs used for training). Each SAN was simulated 10{,}000 times to obtain a highly accurate estimate of the expected completion time that served as the ground truth.

The mean absolute percentage error (MAPE) for the GMM with respect to the ground truth was 3.04\%. Interestingly, the MAPE between GMM and ground-truth predictions was smaller than the observed MAPE of 3.86\% between the ground truth and estimates using the training data (i.e., based on 100 simulation replications for each SAN in the training set). This result indicates that, when estimating the mean task completion time for a given SAN, the GMM was able to interpolate results from a collection of similar SANs that were observed during GMM training, increasing the effective number of observed replications well beyond the 100 replications used for direct simulation of the given SAN.

As a baseline, we also predicted expected task completion times for previously unseen SANs using scikit-learn implementations of linear regression (LR) metamodeling and Gaussian-process metamodeling (GPM) with a radial-basis-function kernel \cite[Algorithm~2.1]{RasmussenW06} and default hyperparameters. For LR and GPM, we cannot input the precise graph structure of the SAN in a reasonable way, so the input to each of these metamodels is simply a vector $x$, where $x_i=\lambda_i$ is the completion rate for the $i$th task. As an ``ablation'' test, we also considered a simple MLP (two layers of 64 neurons each) that takes the same simplified input $x$ as above. Note that this simplified representation actually contains some information about the graph structure since lower-numbered tasks tend to precede higher-numbered tasks. As before, we used a training dataset of 1{,}000 SANs, each simulated 100 times, and a test dataset of 2{,}000 SANs, each simulated 10{,}000 times. Also, for this comparison experiment, we require that all SANs have exactly 15 nodes since none of these methods can handle input points $x$ that vary in length.

The MAPE values were 8.48\% for LR, 11.72\% for GPM, and 8.48\% for MLP; the MAPE for GMM was 2.58\%, a significant improvement. The comparison of GMM against MLP isolates the benefit of graph-structure encoding: both use a neural network of the same width, but the GMM explicitly encodes the graph topology via the GrNN, yielding a three-fold reduction in error. Section~\ref{sec:compLayeredQ} contains a similar experiment for a layered queueing network, with similar results.

\subsection{Effect of replication budget allocation in HiLo for SAN Dataset}
\label{sec:hilo-phi}

In this experiment, we studied how varying the allocation of simulation replications between the low and high buckets affects prediction accuracy of HiLo. Section~\ref{sec:practical-hilo} provides guidance on picking the number of replications each system should receive in the low and high buckets. Here, we further studied the impact of the numbers of systems simulated in the two buckets given a fixed total simulation replication budget. The experiment used a total of 200{,}000 simulation replications. Using the method described there, we first determined the ratio of replications each system should receive. Based on the average standard deviation of differences (4.79) and a high-precision estimate (5.22), we set the ratio to 1:1 for simplicity. Based on the running average, we determined that 100 replications per system suffice for the low bucket, and hence also for the high bucket.
We then systematically varied the number of systems simulated in the low bucket, allocating unused replications to the high bucket, thus determining the number of systems simulated in each.

\begin{figure}
  \centering
  \begin{subfigure}[b]{0.45\textwidth}
    \centering
    \includegraphics[width=\textwidth]{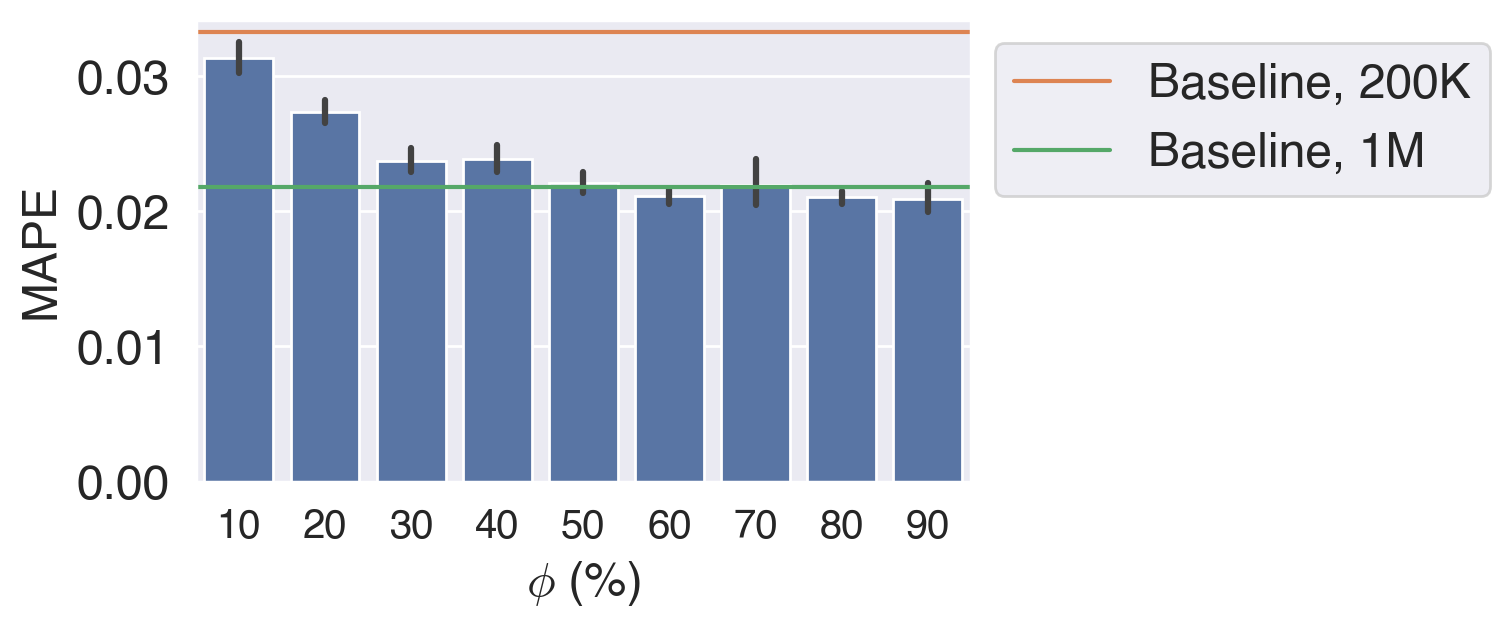}
  \end{subfigure}
  \caption{Mean absolute percentage error under three GMM training regimes: baseline training using ``small'' and ``large'' numbers of training replications (greeen and red lines) and HiLo using the ``small'' number of training replications (vertical blue bars).
 The MAPE for HiLo is displayed as a function of the fraction $\phi$ of the budget allocated to low-bucket replications.}
  \label{fig:hilo-beta}
\end{figure}

The results, illustrated in Figure~\ref{fig:hilo-beta}, show the Mean Absolute Percentage Error (MAPE) of the HiLo predictor as a function of $\phi$, the fraction of total simulation budget used in the low bucket. To ensure reliability, the experiment was repeated 10 times, and the resulting error bars are shown in the plot. Additionally, two horizontal reference lines are included in the figure: the orange line represents the baseline MAPE without applying the HiLo predictor using the same total number of simulation replications (200{,}000), and the green line corresponds to the baseline MAPE when using 1 million total simulation replications. Three key conclusions emerge from the plot. First, across all tested values of $\phi$, the HiLo predictor consistently outperforms the baseline direct training method, underscoring its effectiveness.
Second, HiLo performance remains robust over a wide range of $\phi$ values, provided $\phi$ is set to a reasonably high level. Initially, as $\phi$ increases from values near 0, the MAPE decreases significantly. However, beyond a certain point, different values of $\phi$ result in similar MAPEs. This behavior simplifies practical implementation, as it reduces the need for practitioners to fine-tune $\phi$.
Third, the results reveal that the HiLo predictor, with only 200{,}000 total simulation replications, achieves performance comparable to or even better than a plain GMM trained with 1 million replications. Notably, in the  scenarios where $\phi \ge 0.5$, the HiLo predictor delivers better MAPE performance while requiring just 20\% of the simulation replications. This demonstrates a significant potential for reducing simulation time without sacrificing accuracy.
Overall, selecting a $\phi$ value between 0.5 and 0.9 yields strong performance in the experiment. This aligns with standard machine learning practices, where data is often divided using 50/50 or 80/20 splits. Similar results are obtained for a layered queueing network; see Section~\ref{sec:hilo-phi-2}.

\subsection{Effectiveness of HiLo Compared to Conventional Training and Active Learning}
\label{sec:hilo-vs-al}

In this study, we assess the effectiveness of HiLo for training a GMM relative to both traditional and active learning methods using the SAN dataset. For the active learning approach, we employ uncertainty sampling, leveraging dropout layers in the GMM to estimate prediction uncertainty across different systems---see \cite{tsymbalov2018dropout} for details. Briefly, the GMM is initially trained on a set of systems $I$. Then, at each active learning iteration $r$, a candidate set $C_r$ is randomly selected, and each system in $C_r$ is passed through the dropout-enabled GMM $U$ times to generate multiple predictions. The variance of these predictions is computed to quantify the uncertainty associated with each system. The $W$ systems with the highest uncertainty are then identified, simulated to obtain their true outcomes, and incorporated into the training set. The model is subsequently retrained with the updated dataset, and this cycle is repeated for $R$ rounds, allowing the GMM to progressively refine its performance by focusing on the most informative samples.

We conducted experiments using training dataset sizes of 200 and 1,000 systems. For training with the smaller dataset, we set the initial training size to \(|I| = 50\), with a candidate set of \(|C_r| = C = 100\) and selecting \(W = 10\) systems per iteration. For the larger dataset, the parameters were \(|I| = 400\), \(|C_r| = C = 400\), and \(W = 40\). In both cases, we maintained \(R = 15\) active learning rounds and used \(U = 100\) dropout-enabled forward passes per system to assess uncertainty.

\begin{figure}
  \centering
  \begin{subfigure}[b]{0.45\textwidth}
    \centering
    \includegraphics[height=4cm]{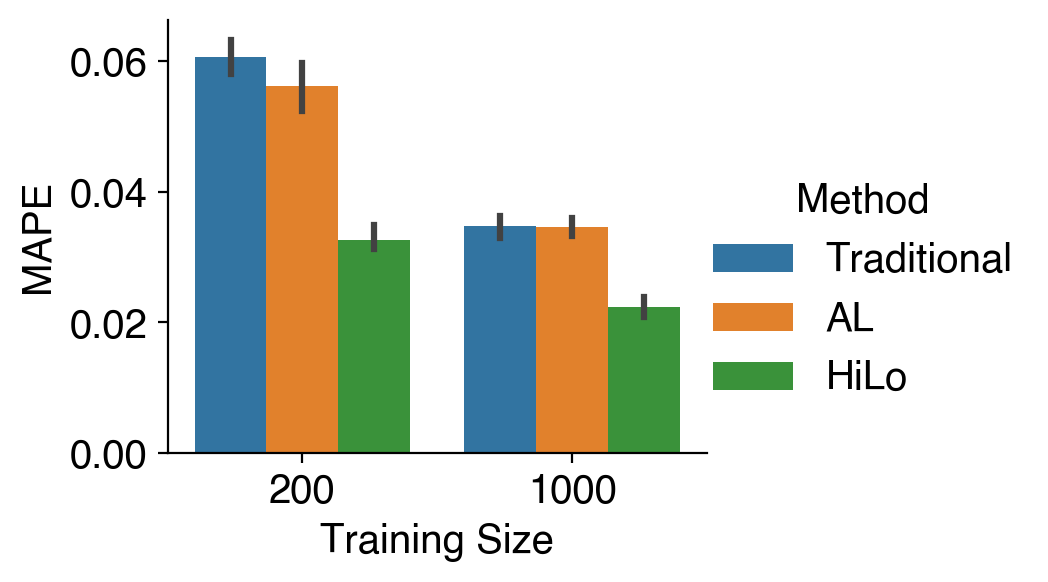}
  \end{subfigure}
  \caption{Comparison of Mean Absolute Percentage Error across three training approaches: traditional, active learning, and HiLo.}
  \label{fig:active-learning}
\end{figure}

Figure~\ref{fig:active-learning} shows that active learning moderately improves the Mean Absolute Percentage Error (MAPE) for the smaller dataset, but its benefits are negligible for the larger dataset compared to traditional training methods. Moreover, due to the additional hyperparameters involved, we found that active learning is very cumbersome to use. In contrast, HiLo consistently outperforms both conventional training and active learning, yielding substantial improvements across all data sizes. An analogous experiment for a layered queueing network is given in Section~\ref{sec:hilo-vs-al-lqn}.

\section{CONCLUSIONS AND FUTURE WORK}\label{sec:conclusion}

Our results indicate the potential usefulness of GrNNs and generative neural networks for enhancing simulation metamodeling and thereby facilitating system design and operational/tactical decision making in the face of complexity and uncertainty.

\para{Graph extraction automation} As mentioned, one open problem is how best to automatically extract the graph structure from a simulation. While extracting graph structure from, e.g., stochastic Petri nets \citep{Haas02}, event graphs \citep{Schruben83}, or queueing networks is relatively straightforward, extraction is challenging for commercial simulation packages. Some packages, like AnyLogic, save models in XML-based text files that can be parsed programmatically to extract an annotated graph.
This reduces largely to a file-format engineering problem and appears tractable in the near term.
We are also investigating a complementary approach for generating simulation graph structures. The idea is to first specify domain rules describing real-world system structure. These rules are then translated---using a large language model---into a formal constraint satisfaction (SAT) problem. A randomized SAT sampler subsequently explores the feasible solution space, enabling the scalable generation of diverse and valid graph structures to use for metamodel training.

\para{HiLo for generative metamodels}
The HiLo methodology and the accompanying theoretical analysis developed in this paper currently apply only to GMMs, which model a single summary statistic. A natural direction for future work is to extend HiLo to generative variants of our framework, including GGMMs and D-GGMMs. Such an extension raises challenges on both the implementation and theoretical sides. From an implementation perspective, HiLo is straightforward for mean prediction because, for two systems $x_1$ and $x_2$, the target is a single response difference. In the generative setting, however, each system produces multiple samples, or even entire sample paths, so the appropriate notion of a ``difference'' between two systems is less clear.
From a theoretical perspective, our current analysis focuses on mean squared error for scalar response-surface prediction, whereas generative metamodels are trained using objectives such as the evidence lower bound (ELBO) and are naturally evaluated using distributional metrics. Developing HiLo-style training procedures and theoretical guarantees for these generative objectives remains an important direction for future research.

\para{Broader applications of HiLo}
Beyond the metamodeling setting studied in this paper, HiLo may have broader applications in simulation-based optimization and experimental design. For example, Bayesian optimization procedures for stochastic simulation typically rely on sequentially fitted Gaussian process metamodels, but they often do not directly exploit common random numbers (CRNs) when constructing or updating these metamodels.
Our results suggest that incorporating CRNs through difference learning and high-low replication allocation can improve the simulation-budget efficiency of metamodel training in favorable regimes.
Analogous ideas could be used to improve the sample efficiency of Bayesian optimization algorithms.

\bibliographystyle{ACM-Reference-Format}
\bibliography{references}

\newpage
\newpage\appendix

\begin{center}
    \textbf{\LARGE Supplemental Materials}
\end{center}
\vskip\baselineskip
%\section{Online Companion: A New Class of Neural Networks for Simulation Metamodeling}
\setcounter{equation}{0}
\renewcommand\theequation{S.\arabic{equation}}
\renewcommand\theHequation{S.\arabic{equation}}
% \numberwithin{equation}{section}
% \counterwithin*{equation}{section}

The appendices below contain %ARXIV
%This companion document contains
the following items:
\begin{itemize}
    \item We provide the detailed GGMM and D-GGMM architectures that are summarized in the main text.
    \item We review the asymptotic NTK theory of infinite-width neural networks and provide a statement and proof of our new result (Theorem~\ref{thm:diff-ntk}) that extends NTK theory to the difference-learning neural networks used in HiLo.
    \item We briefly discuss the potential application of HiLo directly to stochastic kriging.
    \item We provide practical guidance for allocating a fixed simulation budget between the low and high buckets used by HiLo.
    \item We provide additional empirical experiments to further assess the effectiveness of our techniques.
\end{itemize} 

\section{Generative Graph Metamodels}\label{sec:app-generative-extensions}
In this section we describe the GGMM and D-GGMM neural network architectures; see \cite{CenH22} for additional details.

\subsection{Generative GMM}\label{sec:GGMM-details}

\begin{figure}[h]
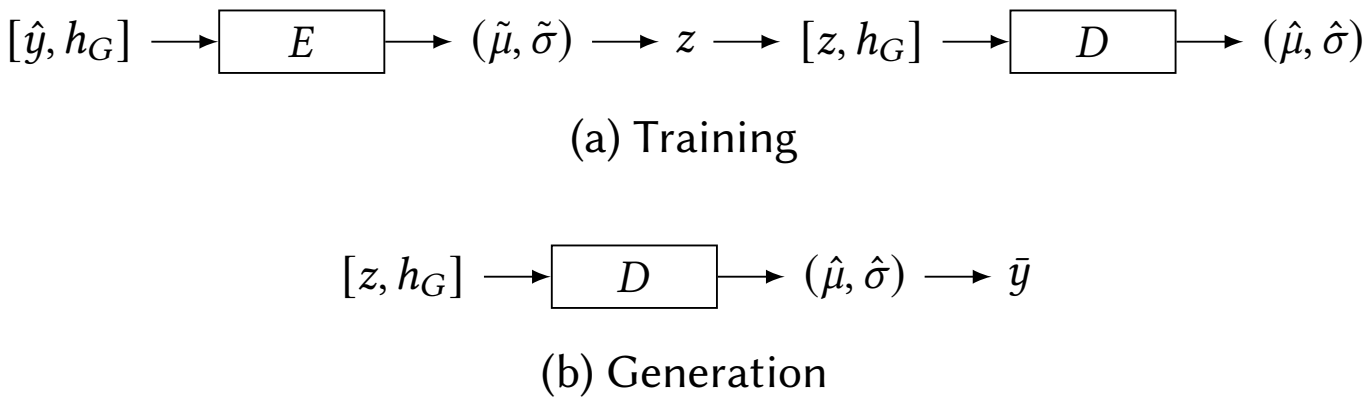

  %\centering
  \begin{subfigure}[b]{0.8\textwidth}
    \centering
    \resizebox{!}{0.5cm}{\nimvmtraining}
    \caption{Training}
    \label{fig:NIM-VM-train}
  \end{subfigure}
  \\[\baselineskip]
  \begin{subfigure}[b]{0.45\textwidth}
    \centering
    \resizebox{!}{0.5cm}{\nimvmgeneration}
    \caption{Generation}
    \label{fig:NIM-VM-generate}
  \end{subfigure}
  \caption{CVAE training and generation architectures.}
  \label{fig:CVAE}
\end{figure}

To allow generation of i.i.d.\ samples from approximately the distribution of a stochastic output $Y$ rather than just outputting a single numerical value such as $E[Y]$ as in classical metamodeling,
we replace the MLP component of a GMM with a conditional variational autoencoder (CVAE) to form a GGMM.

\para{VAE overview} An ordinary (unconditional) VAE can learn the probability distribution $P(\hat Y)$ of the simulation output $\hat Y$ from observed samples of $\hat Y$ and then efficiently generate new samples from $P(\hat Y)$; see \citep{Doersch16,KingmaW13}
for details. The VAE generative model for the observed data assumes that a data sample is created by (a) sampling a \emph{latent variable} from a prior $N(0,1)$ distribution, (b) feeding that latent variable into a function that outputs a \emph{data-generation distribution}, and (c) drawing a sample from the data-generation distribution. The VAE approaches the learning and generation tasks via a pair of MLP neural networks: an \emph{encoder} $E$ and a \emph{decoder} $D$. The encoder $E$ in the VAE learns to infer the latent-variable values that likely produced the observed data samples. Thus a trained encoder maps an observed data value $\hat y$ into a latent value $z$ that serves as the internal representation of $\hat y$. The mapping is stochastic in nature: the encoder maps $\hat y$ to a pair $(\tilde\mu,\tilde\sigma)=\bigl(\tilde\mu(\hat y),\tilde\sigma(\hat y)\bigr)$ and then generates $z$ from a $N(\tilde\mu,\tilde\sigma^2)$ distribution. The decoder $D$ learns the function used in (b) above, taking a latent-variable sample $z$ and outputting the data-generation distribution from which the final sample $\bar y$ is drawn. Specifically, the decoder maps $z$ to a pair $(\hat\mu,\hat\sigma)=\bigl(\hat\mu(z),\hat\sigma(z)\bigr)$ and then generates the output sample $\bar y$ from a $N(\hat\mu,\hat\sigma^2)$ distribution.
Note that the input $z$ to the decoder depends on whether we are in the training or generation phase. During training, a sample from the  $N(\tilde \mu,\tilde\sigma^2)$ distribution will be input to the decoder function; during generation, $z$ is a sample from $N(0,1)$. The loss function used to train the VAE ensures that (i) given i.i.d. $N(0,1)$ $z$-values, the decoder will produce $\hat\mu(z)$ and $\hat\sigma^2(z)$ values such that the resulting $\bar y$-values will jointly look like i.i.d.\ samples from $P(Y)$, and (ii) a set of $z$-values produced by the encoder, taken together, look like i.i.d. samples from a $N(0,1)$ distribution, since this is what is needed during generation. Importantly, the loss term corresponding to objective~(ii) functions as a regularizer and prevents overfitting to the data (in the sense that the trained VAE would only generate values that appear in the training data).

\para{Conditional VAEs} The basic VAE model can be modified such that the encoder and the decoder can learn a conditional distribution $P(\hat Y\mid C)$ and then, given a value $c$, generate samples from $P(\hat Y\mid C=c)$; see \citep{CenH22}. CVAEs leverage information from simulation runs corresponding to various values of $C$ to generate samples for a value $C=c$ that has never been observed before. In our setting, we choose the ``condition'' to be the encoded graph structure $h_G$ learned by the GrNN. The resulting CVAE architectures for training and generation are shown in Figure~\ref{fig:CVAE}. Note that, in the figure, an input pair $[y,h_G]$ for the encoder (during training) comprises an observation $y$ of the output of the simulator when the annotated graph structure has encoding $h_G$. The output $\bar y$ from the decoder during generation is (approximately) a sample from $P(\hat Y\mid h_G)$. Other conditional information besides $h_G$ can also be included in a CVAE.

In Section~\ref{sec:GGMMminimize}, we provide a very simple example indicating the potential use of GGMMs to accelerate the solution of simulation-based optimization problems with chance constraints. The example uses brute force optimization; in a companion paper~\cite{cen2026opt}, we explore more sophisticated stochastic optimization scenarios.

\subsection{Dynamic GGMM}\label{sec:D-GGMM-details}

\begin{figure}[t]
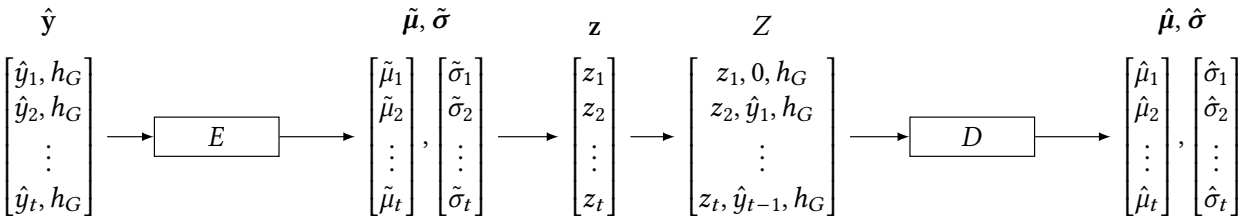
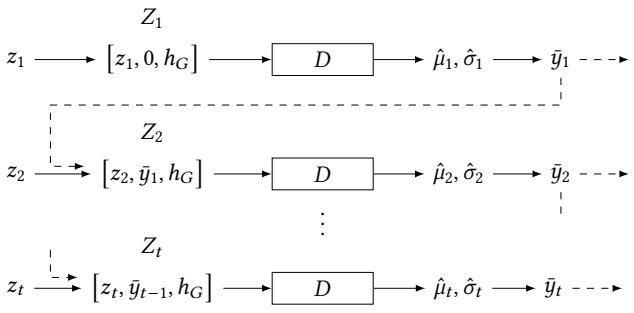

  \begin{subfigure}[b]{0.6\textwidth}
    \centering
    \resizebox{1\textwidth}{!}{\gcimtraining}
    \caption{CVAE+LSTM training architecture.}\label{fig:CVAE-LSTM-training}
  \end{subfigure}
  \begin{subfigure}[b]{0.4\textwidth}
    \centering
    \resizebox{0.75\textwidth}{!}{\gcgenerationmode}
    \caption{CVAE+LSTM generation architecture.}\label{fig:CVAE-LSTM-generation}
  \end{subfigure}
  \caption{CVAE+LSTM architecture.}
  \label{fig:CVAE-LSTM-arch}
\end{figure}

We can extend the GGMM framework to allow mapping of an annotated graph $\tilde G$ to a stochastic process of (autocorrelated) outputs $\{\hat Y_i\}_{i\ge 1}$---e.g., a sequence of item retrieval times in a warehouse---that mimics the output of the original simulation model; that is, $\tilde G$ is mapped to a surrogate model.
To do this, we modify our CVAE architecture by replacing the MLP components in both the encoder and decoder with \emph{Long Short-Term Memory} units, yielding a dynamic GGMM (D-GGMM). An LSTM is a type of recurrent neural network that can concisely capture statistical dependencies across time
\citep{hochreiter1997long,Lipton15}.

For each D-GGMM training point $(\tilde G,\hat y)$, the simulation-output component $\hat y$ is now a sample path $\hat y=(\hat y_1,\hat y_2,\ldots,\hat y_t)$ with corresponding latent variable $z=(z_1,z_2,\ldots,z_t)$. Instead of feeding a latent variable $z$ directly to the decoder during training or generation, we pass triples $(z_1, 0,h_G),(z_2,\hat y_1,h_G),\ldots,(z_t,\hat y_{t-1},h_G)$ to the decoder during training, and triples $(z_1,0,h_G)$,\break $(z_2,\bar y_1,h_G),\ldots, (z_t,\bar y_{t-1},h_G)$ during generation.
Figures~\ref{fig:CVAE-LSTM-training} and \ref{fig:CVAE-LSTM-generation} show the training and generation architectures. In our implementation, we only need to store one copy of $h_G$, in memory.

\section{Asymptotic Theory of Neural Networks}\label{sec:proofThm1}

The key results that we use are given in Proposition~\ref{prop:asympNETSOR} below. To prepare for this result, we first define NETSOR$^{\top}$ neural networks, a broad class of neural networks introduced in \cite{yang2021tensor}.

\begin{definition}[NETSOR$^{\top}$ neural network] \label{def:netsor}
  A NETSOR$^{\top}$ neural network of width $q$ ($\ge 1$) is a neural network where the process of transforming its input data $x_0=(x_{0,1},\ldots,x_{0,k})\in (\Re^d)^k$ to produce a random real-valued output $y$ can be represented as executing the following steps, where $d$, $k$, $q$, and $M$ are positive integers\footnote{In general, the dimensions for $x_{0,1},\ldots,x_{0,k}$ can differ. For simplicity, we assume that the maximum number of dimensions is $d$ and that shorter inputs are padded with zeros to bring the dimension up to $d$}:

  \begin{enumerate}
    \item Create $k$ input embeddings $z_{0,1}=U_1 x_{0,1}, \ldots, z_{0,k}=U_k x_{0,k}$, each belonging to $\Re^q$, where each $U_i$ is an $\Re^{q\times d}$-valued random matrix.
    \item For $m=1,2,\ldots,M$, either set $z_m=\phi_m(z_{0,1},\ldots,z_{0,k},z_1,\ldots,z_{m-1})$, where $\phi_m:(\Re^q)^{k+m-1}\mapsto \Re^q$ is a specified function, or set $z_m = W_m z^{(m)}$ or $W_m^\top z^{(m)}$, where $W_m$ is an $\Re^{q\times q}$-valued random matrix and $z^{(m)}\in\{z_{0,1},\ldots,z_{0,k},z_1,\ldots,z_{m-1}\}$. \commentn{can we add some intuitive explanation}
    \item Output $y=V^\top z_M$, where $V$ is an $\Re^q$-valued random vector.
  \end{enumerate}
\end{definition}
In the special case of a classical MLP, for example, $k=1$, there are $d$ input neurons, one for each real-valued feature, and every hidden layer comprises $q$ neurons.\footnote{We assume equal-size layers to simplify the exposition. As discussed in \cite{yang2021tensor}, the results easily generalize to the case of different widths per layer, provided that the widths tend to infinity at a fixed ratio.} Importantly, the random matrices $W_m$ need not be distinct, i.e., the same random matrix may be used at different stages within Step~2.

The predictor for $y_0$, based on input $x_0$ in a perfectly trained infinite-width neural network, uses the notion of ``Neural Tangent Kernel'' (NTK) introduced by \cite{jacot2018neural} and defined below.
\begin{definition}[Neural Tangent Kernel] \label{def:ntk}
Given a neural network function $f(x;\theta)$, 
%, where $x$ is the input and $\theta$ represents the network parameters (weights and biases),
the NTK for a pair of inputs \( x \) and \( x' \) is defined as \( \mathcal{K}(x, x';\theta) = \nabla_\theta f(x;\theta)^\top \nabla_\theta f(x';\theta) \).
\end{definition}

Denote by $f_t^{(q)}(x;\theta_t)$ the input-to-output mapping of a NETSOR$^\top$ network of width $q$ with input $x$ after $t$ training iterations starting from the initial collection of Gaussian-distributed network parameters $\theta_0$. Thus $\theta_t$ represents the collection of (random-valued) parameters after $t$ training iterations. With this notation, the (random-valued) NTK for a NETSOR$^\top$ network of width $q$ after $t$ training iterations is given by
\[
  \mathcal{K}^{(q)}_t(x,x';\theta_t)\defeq
  \nabla_\theta f^{(q)}_t(x;\theta_t)^\top \nabla_\theta f^{(q)}_t(x';\theta).
\]

Proposition~\ref{prop:asympNETSOR} below summarizes results in \cite{arora2019exact,yang2021tensor}, and asserts that in the infinite-width regime, a perfectly trained NETSOR$^\top$ network is a Gaussian process whose closed-form expression for the mean, which corresponds to a certain linear combination of the training-point $\hat y$ values, can be used as a predictor.
Condition~\ref{setup:ntk-init} below encapsulates the required conditions on a given NETSOR$^\top$ network for this result to hold. Define a function $\psi: \Re^k\mapsto \Re$ to be \emph{pseudo-Lipschitz} if for any $r\ge 0$ there exists a constant $C_r$ such that $|\psi(x)-\psi(y)|\le C_r\Vert x-y\Vert \left(1+\sum_{i=1}^k (x_i^r+y_i^r)\right)$.

\begin{condition}\label{setup:ntk-init}
  The NETSOR$^\top$ network has the following properties:
  \begin{itemize}
    \item[(i)] The functions $\{\phi_m\}_{1\le m\le M}$ in Definition~\ref{def:netsor} are all pseudo-Lipschitz;
    \item[(ii)] Each matrix $U_i\in\Re^{q\times d}$ in Definition~\ref{def:netsor} is related to the corresponding matrix of the actual trainable parameters $ U_i^{\text{TP}}$ by $U_i=U_i^{\text{TP}}/\sqrt{d}$. Similarly, $W_i=W_i^{\text{TP}}/\sqrt{q}$ and $V=V^{\text{TP}}/\sqrt{q}$;
    \item[(iii)] WLOG, all trainable parameters are initialized as $N(0,1)$; and
    \item[(iv)] The loss function for the network is mean-squared error.
  \end{itemize}
  %
  % a neural network $f$ is represented by a NETSOR$^{\top}$ program whose NONLIN all have polynomially bounded derivatives. For every matrix parameter $W \in \Re^{q \times n}$ of $f$, we factor $W=\frac{1}{\sqrt{n}} w$ where $w$ is the trainable parameter; for each input matrix $U_i \in \Re^{q \times d}$, we factor $U_i=\frac{1}{\sqrt{d}} u_i$, and for the final-layer matrix $V=\frac{1}{\sqrt{n}} v$, such that $u_i, v$ are trainable. Finally, we randomly initialize all trainable parameters iid as $\mathcal{N}(0,1)$.
\end{condition}

%The following proposition, which summarizes results in \cite{yang2021tensor} and \cite{arora2019exact}, asserts that in the infinite-width regime, a perfectly trained NETSOR$^\top$ network is a Gaussian process whose closed-form expression for the mean, which corresponds to a certain linear combination of the training-point $\hat y$ values, can be used as a predictor.
%With a slight abuse of notation, we write $f(x)$ to denote a Gaussian process where $x$ is a ``flattened'' version of a network input $x$: for a network input $x\in(\Re^d)^k$, the flattened version is an element of $\Re^{dk}$.
\begin{proposition}\label{prop:asympNETSOR}
  For fixed $t\ge 0$, Consider a sequence $\{f^{(q)}_t\}_{q\ge 1}$ of NETSOR$^\top$ networks that all have the same structure, differing only in their widths. If Condition~\ref{setup:ntk-init} holds, then
  \begin{itemize}
    \item[(i)] For any $x, x'\in (\Re^d)^k$ and all $t\ge 0$, there exists a deterministic, symmetric, positive semi-definite kernel $\mathcal{K}$ such that
          \begin{equation}\label{eq:convK}
            \mathcal{K}^{(q)}_t(x,x';\theta_t)\to \mathcal{K}(x,x')
          \end{equation}
          in probability as $q\to\infty$; and
    \item[(ii)] For every $x\in (\Re^d)^k$,
          \[
            \dlim_{t\to\infty}\dlim_{q\to\infty}f^{(q)}_t(x;\theta_t)= f(x)
          \]
          where dlim denotes convergence in distribution and $f(x)$ is a Gaussian process with kernel $\mathcal{K}(x,x')$ and mean value
          \[
            E[f(x)] = \mathcal{K}(x, \mathcal{X}) \mathcal{K}(\mathcal{X}, \mathcal{X})^{-1} \mathcal{Y}.
          \]
          Here $\mathcal{X} = (x_1, \ldots, x_p)^T$ are the training points, $\mathcal{Y} = (y_1, \ldots, y_p)^T$ are the corresponding output values, $\mathcal{K}(x, \mathcal{X}) = \bigl(\mathcal{K}(x, x_1), \ldots, \mathcal{K}(x, x_p)\bigr)$, and $\mathcal{K}(\mathcal{X}, \mathcal{X})$ is the kernel matrix with $\mathcal{K}(\mathcal{X}, \mathcal{X})_{i, j} = \mathcal{K}(x_i, x_j)$.
  \end{itemize}
\end{proposition}

\begin{remark}
  % As discussed in \cite{yang2021tensor}, a GMM---i.e., a graph neural network that feeds into an MLP---is a NETSOR$^\top$ network. In our setting, an input $x\in(\Re^d)^k$ corresponds to an annotated graph with $k$ nodes and $d$ features per node. We assume throughout that each graph in the training and test sets has at most $k$ nodes for some fixed, finite $k>0$; if the number of nodes in a given annotated graph is less than $k$, the input $x$ is padded with elements $\mathbf{0}\in\Re^d$ as needed. 
  As discussed in \cite{yang2021tensor}, a GMM---i.e., a graph neural network followed by an MLP—is a NETSOR$^\top$ network. In our setting, let $k_n$ be the number of nodes in the annotated graph, each with $d$ features. Then, our input is $x \in (\Re^d)^k$, where $k = k_n + k_n^2$. The first $k_n$ vectors represent node features, while the remaining $k_n^2$ vectors encode the adjacency matrix---if there exists an edge between node $i$ and $j$, the corresponding entry is set to $\mathbf{1} \in \Re^d$, and otherwise, $\mathbf{0} \in \Re^d$.
  We assume throughout that each graph in the training and test sets has at most $k_n$ nodes for some fixed, finite $k_n\in\mathbb{N}$; if the number of nodes in a given annotated graph is less than $k_n$, the input $x$ is padded with elements $\mathbf{0}\in\Re^d$ as needed.
  This encoding guarantees that we can differentiate between graphs with identical node features but distinct edge connections in the input space. However, it's important to note that the $k_n^2$ inputs are ``dummy'' inputs---in Definition~\ref{def:netsor}, these inputs are used to create input embeddings but will not be used beyond that point, since $\phi_m$ can be defined to take the edge connections into account.
  % It is straightforward to verify that the GMM architecture introduced in this paper is also a NETSOR$^\top$ program using Definition~\ref{def:nn-NETSOR}.
  % % %For instance, during the message-passing rounds, the GMM aggregates neural messages from neighboring nodes. This process directly corresponds to a NONLIN instruction, $\psi(x_1, \ldots, x_n) = \sum_{i=1}^n x_i$, where each $x_i \in \Re^q$ represents the neural messages.
\end{remark}

\begin{remark}
    It is easy to show that the ReLU function $\psi(x)=\max(0,x)$ is pseudo-Lipschitz, so that GMMs also satisfy Condition~\ref{setup:ntk-init}.
\end{remark}

The following result extends Proposition~\ref{prop:asympNETSOR} to a difference-learning network $\fb^{(q)}(x|x';\theta)=f^{(q)}(x;\theta)-f^{(q)}(x';\theta)$, where $f^{(q)}$ is a base NETSOR$^\top$ network of width $q$ and $|$ denotes concatenation (so that the input consists of $2k$ vectors each with $d$ features). As before, let $\mathcal{X} = (x_1, \ldots, x_p)^T$ be the training points and $\mathcal{Y} = (y_1, \ldots, y_p)^T$ be the corresponding output values. Also let $\Xb = (x_1|x_2, x_1|x_3, \ldots, x_{p-1}|x_p)^T$ be the vector of all concatenated training-example pairs $x_i|x_j$ with $i\not= j$ and let $\Yb = \bigl((y_1 - y_2), (y_1 - y_3), \ldots, (y_{p-1} - y_p)\bigr)^T$ be the vector of all training-label differences. For $x,x',\tilde x,\tilde x'\in(\Re^d)^k$, set
\[
  \Kb^{(q)}_t\bigl(x|x',\tilde x|\tilde x';\theta_t\bigr) =
  \nabla_\theta \fb^{(q)}_t(x|x';\theta_t)^\top \nabla_\theta \fb^{(q)}_t(\tilde x|\tilde x';\theta_t),
\]
where $t$ denotes the number of training iterations as before.
%This allows treating an infinite-width difference learning network as kernel regression with a new NTK, denoted as $\Kb$.
\begin{theorem}\label{thm:diff-ntk}
  For a difference-learning network $\fb^{(q)}(x|x';\theta)=f^{(q)}(x;\theta)-f^{(q)}(x';\theta)$, suppose that the base network $f^{(q)}$ is a NETSOR$^\top$ network of width $q$
  %trained by stochastic gradient descent
  that satisfies Condition~\ref{setup:ntk-init}. Then
  \begin{itemize}
    \item[(i)] For any $x, x', \tilde x, \tilde x'\in (\Re^d)^k$ and all $t\ge 0$,
          \[
            \Kb^{(q)}_t(x|x',\tilde x|\tilde x';\theta_t)\to \Kb(x|x',\tilde x|\tilde x')
          \]
          in probability as $q\to\infty$, where
          % \begin{equation}\label{eq:diffKernel}
          %   \Kb(x|x', \tilde x'|\tilde x') = \mathcal{K}(x, x') + \mathcal{K}(\tilde x, \tilde x') - \mathcal{K}(x, \tilde x') - \mathcal{K}(\tilde x, x')
          % \end{equation}
          \begin{equation}\label{eq:diffKernel}
            \Kb(x|x', \tilde x|\tilde x') = \mathcal{K}(x, \tilde x) + \mathcal{K}(x', \tilde x') - \mathcal{K}(x, \tilde x') - \mathcal{K}(\tilde x, x')
          \end{equation}
          with $\mathcal{K}$ equal to the kernel for the base network $f$ as in Proposition~\ref{prop:asympNETSOR}; and
    \item[(ii)] For every $x,x'\in (\Re^d)^k$,
          \[
            \dlim_{t\to\infty}\dlim_{n\to\infty}\fb^{(q)}_t(x|x';\theta_t)= \fb(x|x')
          \]
          where $\fb$ is a Gaussian process on $(\Re^{d})^{2k}$ with mean value
          % \begin{equation}\label{eq:diffPredict}
          %   E[\fb(x|\tilde x)] = \Kb(x|\tilde x, \Xb) \Kb(\Xb, \Xb)^{-1} \Yb.
          % \end{equation}
          \begin{equation}\label{eq:diffPredict}
            E[\fb(x|x')] = \Kb(x|x', \Xb) \Kb(\Xb, \Xb)^{-1} \Yb.
          \end{equation}
          Here
          % \[
          %   \Kb(x|\tilde x, \Xb) = \bigl(\Kb(x|\tilde x,x_1|x_2),
          %   \Kb(x|\tilde x,x_1|x_3), \ldots,
          %   \Kb(x|\tilde x,x_{p-1}|x_p)\bigr)
          % \]
          \[
            \Kb(x|x', \Xb) = \bigl(\Kb(x|x',x_1|x_2),
            \Kb(x|x',x_1|x_3), \ldots,
            \Kb(x|x',x_{p-1}|x_p)\bigr)
          \]
          and
          \begin{equation} \label{eq:diff-kernel}
            \Kb(\Xb, \Xb) = \begin{bmatrix}
              \Kb_{1,2,1,2}   & \Kb_{1,2,1,3}   & \ldots & \Kb_{1,2,p-1,p}   \\
              \Kb_{1,3,1,2}   & \Kb_{1,3,1,3}   & \ldots & \Kb_{1,3,p-1,p}   \\
              \vdots          & \vdots          & \vdots & \vdots            \\
              \Kb_{p-1,p,1,2} & \Kb_{p-1,p,1,3} & \ldots & \Kb_{p-1,p,p-1,p}
            \end{bmatrix},
          \end{equation}
          where $\Kb_{i, j, k, l}=\Kb(x_i|x_j, x_k|x_l)$ for $i,j,k,l\in[1..p]$ such that $i\not= j$ and $k\not=l$.
  \end{itemize}
\end{theorem}

\begin{proof}
We first show that any difference-learning neural network $\fb(x|x';\theta) = f(x;\theta) - f(x';\theta)$ is a NETSOR$^{\top}$ network if its base network $f(\,\cdot\,;\theta)$ is a NETSOR$^{\top}$ network. Since $f$ is a NETSOR$^{\top}$ network, its data-processing computations have a representation as in Definition~\ref{def:netsor}. We can construct a corresponding NETSOR$^\top$ representation for the difference network $\fb$ that sequentially processes the two input graphs and then takes the difference of their outputs. The details are as follows. (1) The input to the network is defined to be a concatenation of the two input vectors corresponding to the two annotated graphs, i.e., $\xb=x|x'\in (\Re^d)^{2k}$.
%\new{there is a tricky issue here. suppose $x$ is a graph with $k_1$ nodes and $x'$ is a graph with $k_2$ nodes, so the true inputs are $(R^d)^{k_1}$ and $(R^d)^{k_2}$. then when $k_1 \neq k_2$ this concat is invalid. in the previous version we can easily allow $k_1 \neq k_2$} 
The intermediate vectors are random elements of $\Re^q$ as before.
The network first creates an embedding $z_{M_1}$ of the first graph by executing the $M_1$ steps of the base network procedure. (Note that the number of steps can depend on the number of nodes in the input graph.) Here each $\phib_m$ function ($1\le m\le M_1$) only operates on the variables $z_{0,1},\ldots,z_{0,k},z_1,\ldots,z_{m-1}$ and corresponds to a $\phi_m$ function in the base network. Similarly, for matrix multiplications, the vector $z^{(m)}$ is selected from $z_{0,1},\ldots,z_{0,k},z_1,\ldots,z_{m-1}$ and $W_m$ corresponds to a random matrix in the procedure for the base network. Then the procedure creates the embedding $z_{M_1+M_2}$ by executing $M_2$ steps of the base network corresponding to the second graph. In this stage, each $\phib_m$ function ($M_1<m\le M_2$) only operates on the variables $z_{0,k+1},\ldots,z_{0,2k},z_{M_1+1},\ldots,z_{m-1}$ (ignoring inputs $z_{0,1},\ldots,z_{0,k},z_1,\ldots,z_{M_1}$) and corresponds to a $\phi_m$ function in the base network; matrix multiplications are defined similarly. Then the processing finishes by setting
\[
  z_{M_1+M_2+1}=\phib_{M_1+M_2+1}(z_{0,1},\ldots,z_{0,2k},z_1,\ldots,z_{M_1+M_2})\defeq z_{M_1}-z_{M_1+M_2}
\]
and then outputting $V^\top z_{M_1+M_2+1}$, where $V$ is as in the base network.
This shows that $\fb$ can be represented as a NETSOR$^{\top}$ program.
%In the following, we will often write $g(x,x';\theta)$ as $\fb(x|x';\theta)$ to emphasize the connection to the base network $f$ and our NETSOR$^\top$ construction.

Fix $x,x',\tilde x, \tilde x'\in(\Re^d)^k$ and observe that, since $\fb^{(q)}_t(\cdot;\theta_t)$ is a NETSOR$^\top$ network for any $q>0$ and $t\ge 0$, there exists
%$\Kb\bigl((x,x'),(\tilde x,\tilde x')\bigr)$
$\Kb(x|x',\tilde x|\tilde x')$
such that
\begin{equation}\label{eq:convKdiff}
  \Kb^{(q)}_t(x|x',\tilde x|\tilde x';\theta_t)\to \Kb(x|x',\tilde x|\tilde x')
\end{equation}
in probability as $n\to\infty$. On the other hand, we have
\begin{equation}\label{eq:Kexpand}
  \begin{split}
     & \Kb^{(q)}_t(x|x',\tilde x|\tilde x';\theta_t)                                                                                                                        \\
     & \ = \nabla_\theta \fb^{(q)}_t(x|x';\theta_t)^\top \nabla_\theta \fb^{(q)}_t(\tilde x|\tilde x';\theta_t)                                                             \\
     & \ = \nabla_\theta\bigl(f^{(q)}_t(x;\theta_t)- f^{(q)}_t(x';\theta_t)\bigr)^\top \nabla_\theta\bigl(f^{(q)}_t(\tilde x;\theta_t)- f^{(q)}_t(\tilde x';\theta_t)\bigr) \\
     & =\nabla_\theta f^{(q)}_t(x;\theta_t)^\top \nabla_\theta f^{(q)}_t(x';\theta_t)
    +\nabla_\theta f^{(q)}_t(\tilde x;\theta_t)^\top \nabla_\theta f^{(q)}_t(\tilde x';\theta_t)                                                                            \\
     & \qquad - \nabla_\theta f^{(q)}_t(x;\theta_t)^\top \nabla_\theta f^{(q)}_t(\tilde x';\theta_t)
    - \nabla_\theta f^{(q)}_t(\tilde x;\theta_t)^\top \nabla_\theta f^{(q)}_t(x';\theta_t)
  \end{split}
\end{equation}
for any $q>0$ and $t\ge 0$ by definition. The first assertion of the theorem follows by taking limits (in probability) of the outermost terms in Equation~\eqref{eq:Kexpand} and using Equations~\eqref{eq:convK} and \eqref{eq:convKdiff}. For the second assertion, observe that, using Proposition~\ref{prop:asympNETSOR}(ii),
% \[
% \dlim_{t\to\infty}\dlim_{n\to\infty}\fb^{(q)}_t(x|x')= \dlim_{t\to\infty}\dlim_{n\to\infty}\bigl(f^{(q)}_t(x;\theta_t)-f^{(q)}_t(x';\theta_t)\bigr)=f(x)-f(x')\defeq g(x,x').
% \]
\[
  \dlim_{t\to\infty}\dlim_{n\to\infty}\fb^{(q)}_t(x|x')= \fb(x|x'),
\]
where $\fb(\,\cdot\,)$ is a Gaussian process on $(\Re^d)^{2k}$ with mean $E[\fb(x|x')]$ as asserted by the theorem.
%Since $g$ is a linear combination of Gaussian processes, it is itself a Gaussian process, with mean given by
% \[
% \begin{split}
% E[g(x,\tilde x)]&=E[f(x)]-E[f(\tilde x)]\\
% &= \mathcal{K}(x, \mathcal{X}) \mathcal{K}(\mathcal{X}, \mathcal{X})^{-1} \mathcal{Y} - \mathcal{K}(\tilde x, \mathcal{X}) \mathcal{K}(\mathcal{X}, \mathcal{X})^{-1} \mathcal{Y}\\
% &= \Kb\bigl((x,\tilde x), \Xb\bigr) \Kb(\Xb, \Xb)^{-1} \Yb.
% \end{split}
% \]
% Immediately followed is the similar results from Equation~\eqref{eq:kernel-gradient-descent} and Remark~\ref{rem:kernel-reg} showing the equivalence between infinite-width difference network $g$ and kernel regression but with a different NTK.
% We now derive the NTK $\Kb$ of $g_{\theta}(x_i,x_j)$ by directly applying Definition~\ref{def:ntk}.
% \begin{align*}
% & \nabla_{\theta}g_{\theta}(x_i,x_j)^T \nabla_{\theta}g_{\theta}(x_i',x_j') \\
% =&  \nabla_{\theta}(f_{\theta}(x_i)-f_{\theta}(x_j))^T \nabla_{\theta}(f_{\theta}(x_i')-f_{\theta}(x_j')) \\
% =& \nabla_{\theta}f_{\theta}(x_i)^T \nabla_{\theta}f_{\theta}(x_i') + \nabla_{\theta}f_{\theta}(x_j)^T \nabla_{\theta}f_{\theta}(x_j') - 
% \nabla_{\theta}f_{\theta}(x_i)^T \nabla_{\theta}f_{\theta}(x_j') -
% \nabla_{\theta}f_{\theta}(x_j)^T
% \nabla_{\theta}f_{\theta}(x_i') \\
% =& \mathcal{K}(x_i, x_i') + \mathcal{K}(x_j, x_j') - \mathcal{K}(x_i, x_j') - \mathcal{K}(x_j, x_i')
% \end{align*}
\end{proof}

\smallskip
It follows from the above result that we can compute a HiLo prediction $\yHL_0$ of the simulated performance measure $\hat y_0$ at a test data point \(x_0\) using simulation results $\hat y_1, \ldots, \hat y_p, \hathat y_1,\ldots, \hathat y_p$ from systems $x_1,\ldots,x_p$, where as in the two-point case the high-and low-bucket points $x_i$ coincide but all high- and low-bucket simulations are mutually independent. The prediction formula is
\begin{equation}\label{eq:HiLoMpredict}
    \yHL_0=\frac{1}{p}\sum_{i=1}^p \Bigl[ \Kb(x_0|x_i,\Xb)\Kb(\Xb,\Xb)^{-1}\Yb+\hathat y_i\Bigr].
\end{equation}
Equation~\eqref{eq:derive-1} in the main text corresponds to the special case of $p=2$.

\section{Combining HiLo with Stochastic Kriging}\label{sec:HiLoKriging}

In the special case where the graph structure of the simulations is fixed and only the parameter values vary, we can, in principal, combine HiLo with stochastic kriging by using a kriging-based GP, rather than a difference neural network $\fb$, to predict differences $\hat y(x)-\hat y(x')$.
%Although in this paper, we propose using a difference neural network $g$ to model the differences, we can actually model the difference using stochastic kriging! 
Since $M(\,\cdot\,)$ is a zero-mean random field, $M(x) - M(x')$ is also a zero-mean random field over points of the form $x|x'$, with covariance function
\[
  \begin{split}
     & \Cov[M(x)-M(x'),M(\tilde x)-M(\tilde x')]                                                                               \\
     & \qquad = \Cov[M(x), M(x')] + \Cov[M(\tilde x), M(\tilde x')]
    - \Cov[M(x), M(\tilde x')] - \Cov[M(\tilde x), M(x')]                                                                      \\
     & \qquad = \mathcal{K}(x, x') + \mathcal{K}(\tilde x, \tilde x') - \mathcal{K}(x, \tilde x') - \mathcal{K}(\tilde x, x').
  \end{split}
\]
The last equality is due to the assumption that $\Cov[M(x), M(x')] = \mathcal{K}(x, x')$. Thus we obtain
%Interestingly, even if we begin with a different starting point from Theorem~\ref{thm:diff-ntk}, we obtain 
the same covariance structure for the difference as in Equation~\eqref{eq:diffKernel}.
We can now apply stochastic kriging to predict $\hat y_0-\hat y_1$ and $\hat y_0-\hat y_2$, leading to the optimal MSE predictor
\begin{equation}\label{eq:derive-2}
  \begin{split}
    \yHS_0 & = \frac{1}{2} \Bigl(\Kb(x_0|x_1, x_2|x_1) (\Kb+\Sigmab_\epsilon')^{-1} (\hat y_2 - \hat y_1) + \hathat y_1  \\
           & \qquad\qquad+ \Kb(x_0|x_2, x_2|x_1) (\Kb+\Sigmab_\epsilon')^{-1} (\hat y_2 - \hat y_1) + \hathat y_2\Bigr),
  \end{split}
\end{equation}
where $\Sigmab_{\epsilon}'$ is defined similarly to $\Sigma_{\epsilon}'$ as in Equation~\eqref{eq:Sigmap}, but for differences of errors. We can write this predictor in the form $\yHS_0 = a_{\text{HS}} y_1 + b_{\text{HS}} y_2 + (\hathat y_1 + \hathat y_2)/2$, where
\begin{align*}
  a_{\text{HS}} = \displaystyle - \frac{\beta \tau^{2} \left(r_{01} - r_{02}\right)}{2 \left(\frac{V}{n} \rho - \frac{V}{n} + \beta r_{12} \tau^{2} - \beta \tau^{2}\right)} \quad\text{and}\quad
  b_{\text{HS}} = \displaystyle \frac{\beta \tau^{2} \left(r_{01} - r_{02}\right)}{2 \left(\frac{V}{n} \rho - \frac{V}{n} + \beta r_{12} \tau^{2} - \beta \tau^{2}\right)}
\end{align*}
The MSE for this estimator is given by $\MSEHS=(v_2 \tau^4 + v_3 \tau^2 + v_4) / v_1$,
where
% \begin{align*}
% v_1 =& \frac{V^{2}}{2 n^{2}} (1-\rho) + \tau^{4} \left(- \frac{r_{01}^{2}}{2} + r_{01} r_{02} + r_{01} r_{12} - r_{01} - \frac{r_{02}^{2}}{2} + r_{02} r_{12} - r_{02} - \frac{r_{12}^{2}}{2} - r_{12} + \frac{3}{2}\right) \\
% &+ \tau^{2} \frac{V}{n} \left( \displaystyle r_{01} \rho - r_{01} + r_{02} \rho - r_{02} - \frac{r_{12} \rho}{2} - \frac{3 \rho}{2} + 2 \right) \\
% v_2 =& \frac{V \left(1 - \rho\right)}{n} + \tau^{2} \left(1 - r_{12}\right)
% \end{align*}
\[
  \begin{split}
    v_1 & = (1-\beta) \Bigl((V/n)(1- \rho) + \beta\tau^2(1- r_{12})\Bigr)                                                                                                                                                                          \\
    v_2 & = \bigl(\beta (1-\beta)/2\bigr) \left( \left(r_{01} + 1\right)^{2} - \left(r_{01} - r_{02}\right)^{2} - \left(r_{01} - r_{12}\right)^{2} + \left(r_{02} - 1\right)^{2} - \left(r_{02} - r_{12}\right)^{2} + \left(r_{12} - 1\right)^{2}\right) \\
    %z_1 &= 2 r_{01} + 2 r_{02} - 2 r_{12} - 2 \\
    %z_2 &= 2 r_{01} + 2 r_{02} - r_{12} - 3\\
    %v_4 &= - \frac{\frac{V}{n} \left(\beta \rho z_{2} - \beta z_{1} - \rho z_{2} + z_{2}\right)}{2} \\
    v_3 & = (V/2n)\Bigl(\bigl(\rho(1-\beta)-1\bigr) (2 r_{01} + 2 r_{02} - r_{12} - 3) + \beta (2 r_{01} + 2 r_{02} - 2 r_{12} - 2) \Bigr)                                                                                                             \\
    v_4 & = (V/n)^2 \left(1 - \rho\right)/2
  \end{split}
\]
Comparing Equation~\eqref{eq:derive-1} and Equation~\eqref{eq:derive-2}, we can see that, similarly to the previous discussion, the only difference in the predictors is that stochastic kriging has an explicit model for the intrinsic error term, leading to a smaller MSE. Despite its theoretical appeal, deploying this approach in practice presents two major obstacles, which we defer to future work. First, Equation~\eqref{eq:derive-2} requires inversion of an \(O(n^2)\times O(n^2)\) matrix: with \(n\) systems in the training set, there are \(O(n^2)\) pairwise differences, so the inversion scales as \(O(n^6)\), quickly becoming computationally prohibitive. Second, accurate estimation of \(\Sigmab_{\epsilon}'\) poses a substantial challenge. In the original stochastic kriging paper~\cite{Ankenman2010stochastic}, only the diagonal entries need to estimated---under the assumption that no CRNs are used---whereas here every element of \(\Sigmab_{\epsilon}'\) must be estimated, which requires a huge number of replications.

\section{Additional HiLo Implementation Details}

\subsection{Practical Guidance for Allocating HiLo Training Replications}
\label{sec:practical-hilo}

In this section, we offer practical guidance on how exactly to
allocate a fixed simulation budget between the low and high buckets. Particularly, as illustrated in Figure~\ref{fig:hilo}, this process involves specifying four parameters: the number of replications per system in the low and high buckets (\(r_l\) and \(r_h\)) as well as the number of systems included in each bucket (\(n_l\) and \(n_h\)).

Recall that the HiLo prediction based on the $i$th benchmark point is given by $\ybar_0^H(i) = f(x_0;\theta^*) - f(x_i;\theta^*) + \hathat y_i$. Suppose that we allocate a total of $r$ replications to a pair of difference and high-precision estimates. Assuming that
(i) the difference estimator $f(x_0;\theta^*) - f(x_i;\theta^*)$ and the high-precision estimate $\hathat y_i$ are independent as recommended in Section~\ref{sec:insights}, and
(ii) the variance of the difference estimator approximately inherits the variance of the differences generated in the low bucket,
then the total variance of $\ybar_0^H(i)$ can be expressed as
\[
\Var[\ybar_0^H(i)] = \frac{\sigma_l^2}{r_l} + \frac{\sigma_h^2}{r_h}, \quad \text{subject to } r_l + r_h = r,
\]
where \(\sigma_l^2\) and \(\sigma_h^2\) represent the variances of the difference and high-precision estimates.
The total variance is minimized when
$r_l = r \sigma_l/(\sigma_l + \sigma_h)$ and $r_h = r \sigma_h/(\sigma_l + \sigma_h)$.
In other words, the number of replications allocated to each system in the low and high buckets should be proportional to the standard deviations of the difference and high-precision estimates.

This result leads to the following heuristic approach for determining the HiLo parameters, based on conducting an initial trial run.

\begin{enumerate}
    \item \textit{Form a trial set:} Randomly select $n_T$ systems to create a trial set $T$.
    \item \textit{Estimate \(\hat \sigma_l\):} For every pair of systems in $T$, estimate the average standard deviation of the differences (with CRN enabled). To ensure stable estimates, we recommend using a sufficiently large sample size, e.g., $n_T \geq 20$.
    \item \textit{Estimate \(\hat \sigma_h\):} For each system in $T$, estimate the average standard deviation of the high-precision outputs without CRNs.
    \item \textit{Determine $r_l$}: Monitor the running average of the differences as a function of $r_l$. Stop once the running average stabilizes or falls within a predefined confidence interval.
    \item \textit{Compute $r_h$:} Set $r_h = r_l \hat \sigma_h / \hat \sigma_l$, as described above.
    \item \textit{Allocate $n_l$ and $n_h$:} Select the number of systems for the low and high buckets. Empirical evidence (see Section~\ref{sec:experiments}) suggests that allocating 50\%–90\% of the total simulation budget to the low bucket performs well, mirroring common machine-learning training setups such as 50/50 or 80/20 splits between the training and validation dataset. If the simulation budget allows $R$ total replications and we allocate a fraction $\phi$ of the budget to the low bucket, then $n_l\approx \phi R/r_l$ and $n_h\approx (1-\phi)R/r_h$.

  Because the number of replications per system depends on the variability of both the difference and benchmark estimates, it is possible that the heuristic allocation resembles the top part of Figure~\ref{fig:hilo} more than the bottom, as happened, for example, in one of our experiments; the HiLo estimate was still superior, however, because it exploits difference learning and explicitly incorporates the validation data. Determining a provably-optimal allocation plan is a topic for future work.
\end{enumerate}

\section{Additional Experiments}\label{sec:app-generative-experiments}

In this section, we describe a set of experiments that supplement those presented in Section~\ref{sec:experiments}. Some of these experiments repeat those in the main text but replace SANs with more complex layered queueing networks (LQNs); the results are qualitatively similar to those described in the main text, providing additional support for the conclusions given there. We also (i)~explore the relative performance of our modified GrNN architecture, (ii)~apply our GGMM techniques to SAN and warehouse models, (iii)~show how GGMMs can potentially accelerate the solution of a simple simulation-based optimization problem for a SAN with chance constraints, and (iv)~use D-GGMMs for surrogate simulation of queueing-network departure-time sample paths. Finally, we provide a numerical experiment to indicate how the conclusions of our theoretical analysis continue to hold in the infinite-width regime but for more than two points.

\subsection{Accuracy Comparison of Graph Neural Network Architectures}\label{sec:GrNNcomp}
\begin{figure}
  \centering
  \begin{subfigure}[b]{0.48\textwidth}
    \includegraphics[width=\textwidth]{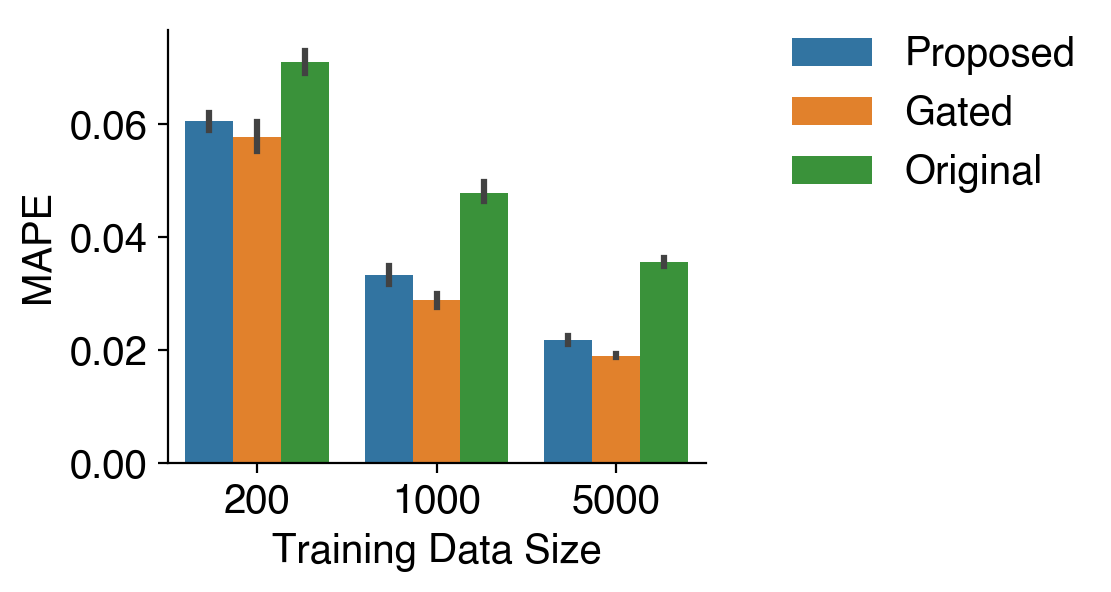}
    \caption{SAN}
    \label{fig:gnn-archs-san}
  \end{subfigure}
  \begin{subfigure}[b]{0.48\textwidth}
    \includegraphics[width=\textwidth]{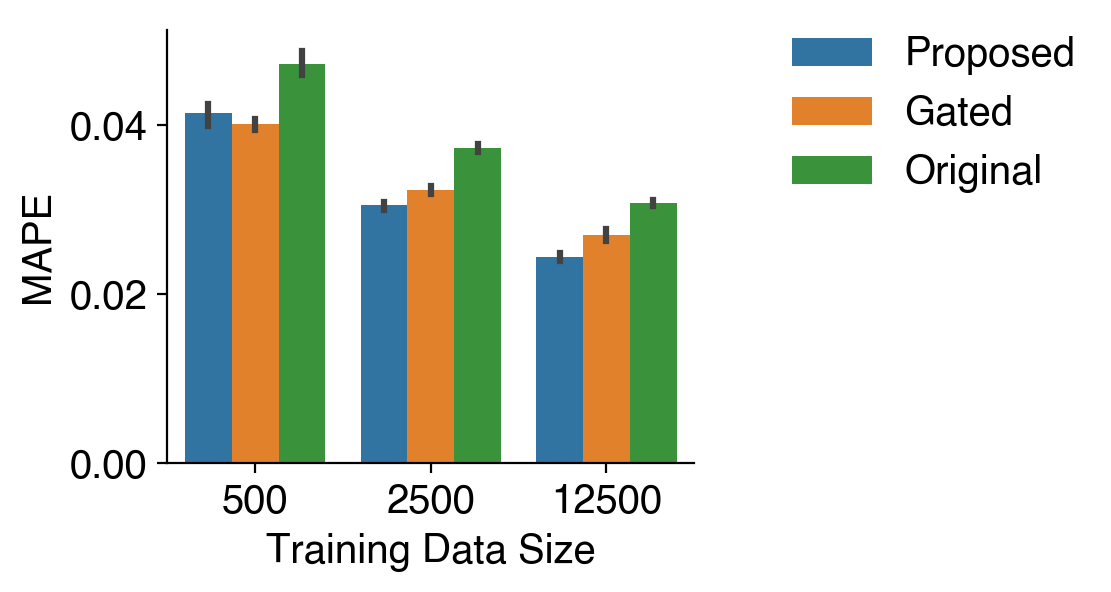}
    \caption{Layered Queueing Network}
    \label{fig:gnn-archs-queue}
  \end{subfigure}
  \caption{Mean absolute percentage  error of three graph neural network architectures.}
  \label{fig:gnn-archs}
\end{figure}

We compare the performance of three graph neural network architectures: 
%ANONYMOUS (1) the original architecture presented in \citep{10015361}
(1)~the original message-passing architecture from \cite{gilmer2017neural},
(2) the Gated Sequence Graph Neural Network (GSGNN), and (3) the new almost-linear architecture proposed in this paper. 
Our evaluation focuses on the mean absolute percentage error (MAPE) of the predicted expected completion times of stochastic activity networks (SANs) and the predicted mean sojourn times of LQNs.
For the SANs, we considered training dataset sizes of 200, 1,000, and 5,000 graphs, and for the LQNs, sizes of 500, 2,500, and 12,500. The validation datasets were generated to match the corresponding training sizes. As described previously, each dataset was created using 100 replications for training and validation, and 10,000 replications were used for testing. To ensure robustness, we repeated the training procedure 10 times for each combination of training size and architecture, initializing the GMMs with different random seeds. All architectures were evaluated on identical datasets to ensure a fair comparison.
Figure~\ref{fig:gnn-archs} presents the average MAPEs along with their 95\% confidence intervals. As expected, increasing the training dataset size generally reduces the MAPE. However, the marginal benefits diminish as the dataset grows. For example, on the SAN dataset, for the original architecture, GSGNN, and the proposed architecture, increasing the training data size from 200 to 1,000 reduced the MAPEs by 32.6\%, 50.0\%, and 45.0\%, respectively, while an increase from 1,000 to 5,000 yielded further improvements of only 25.6\%, 34.1\%, and 34.5\%, respectively. This result highlights the importance of developing intelligent and efficient training strategies rather than relying solely on increasing the simulation effort. Across both training sizes, the new almost-linear architecture performed comparably to GSGNN---slightly worse on the SANs and slightly better on the LQNs---while having significantly better accuracy than the original architecture.
%the original architecture consistently exhibited the highest errors. The proposed almost-linear architecture performed slightly worse than GSGNN on the SAN dataset, yet it outperformed GSGNN on the layered queueing network dataset. Overall, the newly proposed architecture has comparable performance to GSGNN, and both architectures outperform the original design.

\subsection{Comparison of Accuracy Across Metamodeling Techniques on Layered Queueing Network Dataset}\label{sec:compLayeredQ}

Similar to the experiments performed in Section~\ref{sec:SANpredict}, we compare the accuracy of four metamodels: GMM, linear regression (LR), Gaussian process regression (GPR) with an RBF kernel, and a multi‑layer perceptron (MLP). In this case the task is to predict the mean sojourn time---i.e., the expected length of time between departure of a job from the source node (arrival in the network) to its arrival at the sink node (departure from the network)---in a previously-unseen four-layered LQN generated as in Section~\ref{sec:dggmm-lqn}.
%---for predicting mean delay times of unseen layered queueing networks (LQNs), introduced in Section~\ref{sec:dggmm-lqn}). Each LQN was composed of exactly four layers with five nodes per layer. 
Since the latter three of these algorithms cannot directly process graph‑structured inputs, each queueing network was represented by a 40‑dimensional feature vector \(x \in \mathbb{R}^{40}\), where each consecutive pair of entries encodes the two parameters of the Gamma service‑time distribution for one of the network’s 20 nodes. All models were trained on 2{,}500 instances (each simulated 50 times) and tested on 2{,}000 instances (each simulated 1{,}000 times). On the test set, LR achieved a mean absolute percentage error (MAPE) of 3.06\%, GPR 13.91\%, and MLP 6.60\%. The GMM outperformed all other approaches with a MAPE of 2.13\%.

\subsection{Effect of replication budget allocation in HiLo for Layered Queueing Network}
\label{sec:hilo-phi-2}

We conducted an experiment as in Section~\ref{sec:hilo-phi} but on an LQN,
%, where the LQNs are generated as described in Section~\ref{sec:dggmm-lqn},
using a total simulation budget of 50{,}000 replications. Following the procedure in Section~\ref{sec:practical-hilo}, we estimated the average standard deviation of differences to be 0.22 and that of the high‐precision estimates to be 0.36. We then chose a 4:6 allocation between low‐ and high‐precision replications per system.  From the running-average analysis, 40 replications per system were allocated to the low bucket, which in turn fixed the high bucket at 60 replications per system.  We then systematically varied the number of systems in the low bucket, reallocating any unused replications to the high bucket.

\begin{figure}
  \centering
  \begin{subfigure}[b]{0.45\textwidth}
    \centering
    \includegraphics[width=\textwidth]{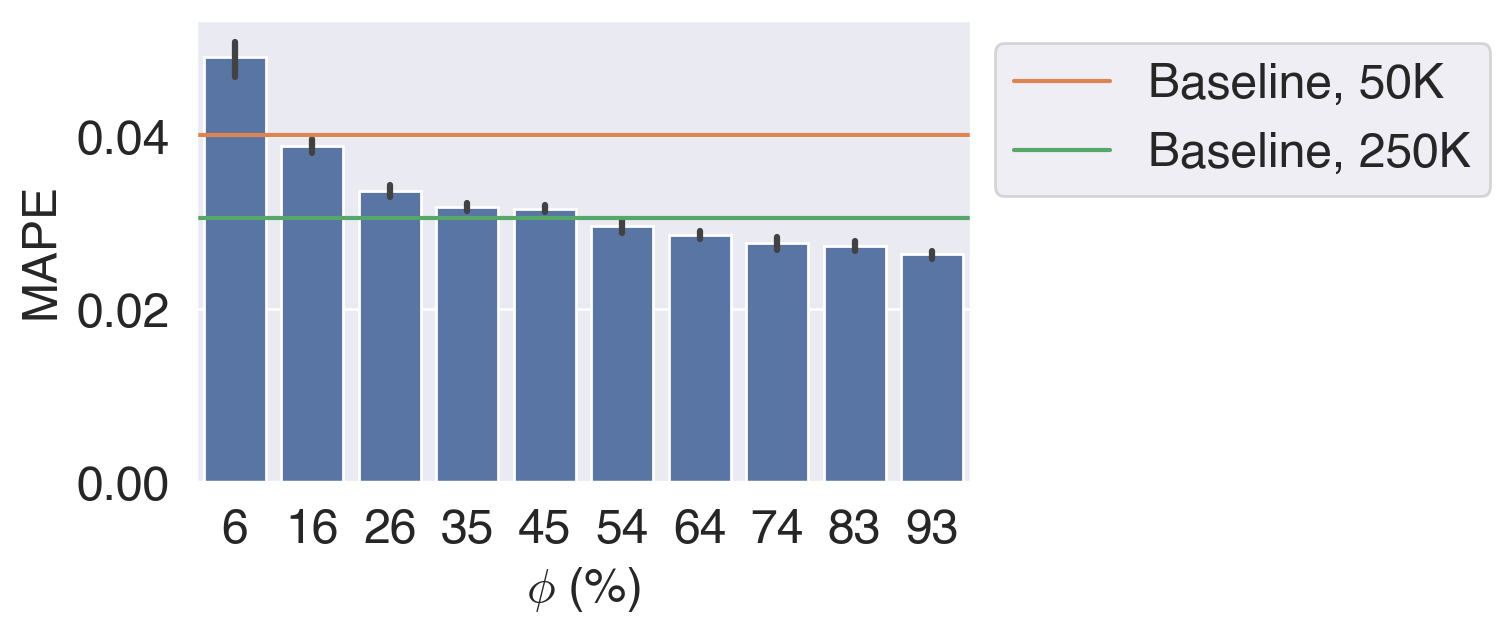}
    % \caption{SAN}
    % \label{fig:hilo-beta-1}
  \end{subfigure}
  \caption{Mean absolute percentage error under three GMM training regimes: baseline training using ``small'' and ``large'' numbers of training replications (green and orange lines) and HiLo using the ``small'' number of training replications (vertical blue bars).
  %graph neural network architectures.
 The MAPE for HiLo is displayed as a function of the fraction $\phi$ of the budget allocated to low-bucket replications.}
  \label{fig:hilo-beta-2}
\end{figure}

Figure~\ref{fig:hilo-beta-2} shows the result with the same experiment settings as the one in Section~\ref{sec:hilo-phi}.  For comparison, two horizontal reference lines are included: the orange line shows the baseline MAPE using 50{,}000 total replications without HiLo, and the green line shows the baseline MAPE with 250{,}000 total replications.  These results are in close agreement with those reported in Section~\ref{sec:hilo-phi}.

\subsection{Effectiveness of HiLo Compared to Conventional Training and Active Learning on an LQN}
\label{sec:hilo-vs-al-lqn}

We conducted an experiment to test the effectiveness of HiLo for training a GMM relative to both traditional and active learning methods on an LQN. The active learning method used is the same as that in Section~\ref{sec:hilo-vs-al}.

The experiments used training dataset sizes of 500 and 2,500 systems. The parameters for training with the smaller dataset were set to \(|I| = 200\), \(|C_r| = C = 100\), \(W = 10\). For the larger dataset, the parameters were \(|I| = 1000\), \(|C_r| = C = 1000\), \(W = 100\). We also set \(R = 15\) and \(U = 100\) for both dataset sizes.

\begin{figure}
  \centering
  \begin{subfigure}[b]{0.45\textwidth}
    \centering
    \includegraphics[height=4cm]{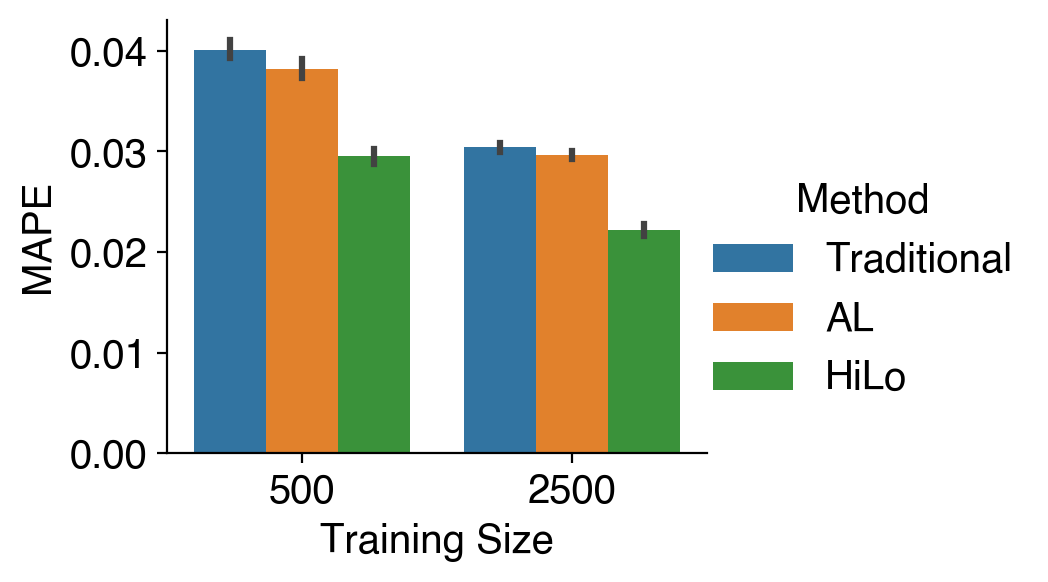}
    % \caption{SAN}
  \end{subfigure}
  % \begin{subfigure}[b]{0.45\textwidth}
  %   \centering
  %   \includegraphics[height=4cm]{plots/01-al.png}
  %   \caption{Layered Queueing Network}
  % \end{subfigure}
  \caption{Comparison of Mean Absolute Percentage Error across three training approaches: traditional, active learning, and HiLo.}
  \label{fig:active-learning-2}
\end{figure}

Figure~\ref{fig:active-learning-2} illustrates that, as in the SAN example in the main text, active learning yields only a modest reduction in MAPE relative to standard training for both dataset sizes, while HiLo consistently outperforms both of these methods, delivering significantly lower errors across all data sizes.

\subsection{A GGMM for Estimating the Distribution of the Task Completion Time in a SAN}\label{sec:GGMMSAN}

\begin{figure}[t]
  \centering
  \begin{minipage}{0.4\textwidth}
    \centering
    \captionof{table}{MAPE for statistics of the SAN task completion-time distribution.}
    \label{table:table2}
    \vspace{10pt}
    \resizebox{\linewidth}{!}{%
      \begin{tabular}{@{}lrrrrrrr@{}}
        \toprule
                 & Mean            & Variance        & 25\%            & 50\%            & 75\%            & 90\%            & 99\%            \\
        \midrule
        GGMM     & \textbf{3.19\%} & \textbf{8.79\%} & \textbf{3.47\%} & \textbf{3.24\%} & \textbf{3.16\%} & \textbf{3.28\%} & \textbf{4.45\%} \\
        Training & 3.84\%          & 15.61\%         & 5.61\%          & 4.77\%          & 4.99\%          & 5.77\%          & 10.57\%         \\
        \bottomrule
      \end{tabular}
    }
  \end{minipage}
  \begin{minipage}{0.45\textwidth}
    \centering
    \includegraphics[height=4cm]{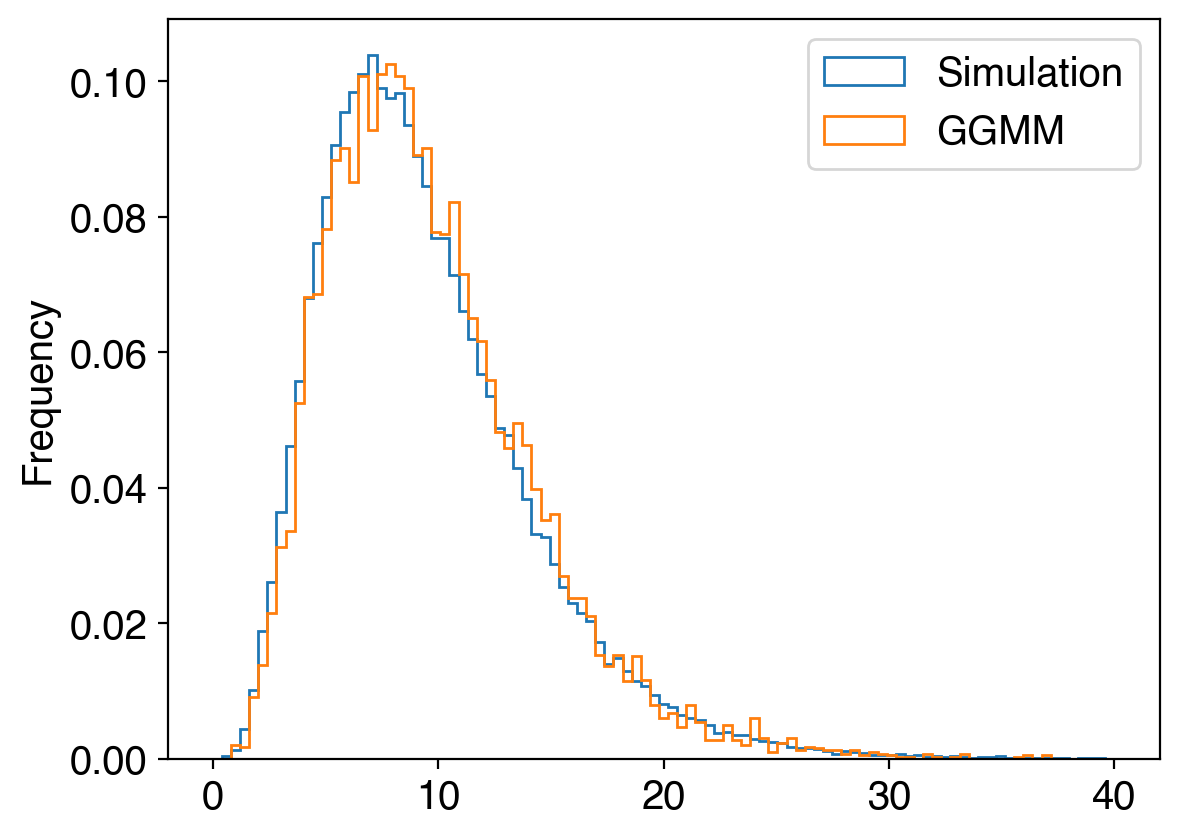}
    \caption{Histograms of i.i.d. SAN-completion-time samples from the simulation and from the GGMM.}
    \label{fig:san-cvae}
  \end{minipage}
\end{figure}

Next, we used a GGMM to estimate properties of the entire distribution of the task completion time in a SAN. We created the SANs the same way as in Section~\ref{sec:SANpredict}. Again, we generated 1{,}000 SANs, simulated the $i$th SAN 100 times, and collected the resulting random completion times $Y_1^{(i)},\ldots, Y_{100}^{(i)}$. Now, instead of taking the average of the 100 samples to approximate the mean $E[Y^{(i)}]$, the raw data points were used to train the GGMM.
At test time, for each of an independent set of 2{,}000 SANs, we sampled the GGMM 100{,}000 times and estimated the mean, variance, and 25\%, 50\%, 75\%, 90\%, and 99\% quantiles of the completion time. We compared these estimates to the ground-truth values obtained by simulating every SAN 100,000 times. The results are summarized in Table~\ref{table:table2}. We again observe that the GGMM estimates are consistently closer to the ground truth than are direct estimates based on 100 simulation replications per SAN in the training data, especially for the tail of the distribution, i.e., the 90\% and 99\% quantiles.
Also, for a specific SAN with five activities,
we sampled the GGMM 10{,}000 times and plotted the histograms of the completion times as well as of the completion times obtained by simulating the actual SAN. As can be seen in Figure~\ref{fig:san-cvae}, the histograms indicate a close match between the ground-truth distribution and the distribution generated by GGMM. Section~\ref{sec:GGMMwarehouse} provides a similar experiment, but for a more complex warehouse model, again showing good accuracy.

\subsection{D-GGMM for Surrogate Simulation of Layered Queueing Network Departure Times}
\label{sec:dggmm-lqn}

Finally, we applied D-GGMM to create a proxy model for sequences $\{Y_i\}_{i\ge 0}$ of successive departures times of jobs from a four-layered queueing network. To generate sample paths for training, we simulated 500 queueing networks with different network topologies for ten times each and collected the first 50 inter-departure times.
The layered queueing networks are randomly generated by (i)~selecting the number of nodes in each layer randomly and uniformly from the range $[1,5]$, (ii)~constructing a random directed acyclic graph by connecting each pair of nodes lying in consecutive layers with a probability of 0.5, and (iii)~assigning arrival and service processes. Interarrival times were distributed as $\text{Gamma}(0.5,0.5)$ and service times as $\text{Gamma}(\gamma_1,\gamma_2)$ with $\gamma_1,\gamma_2\sim U[1,2]$.
In step~(ii), we ensured that each queue in the network contained at least one incoming edge and that there was at least one path from each queue to the sink node (departure point).
During testing, we used the trained model to generate 1{,}000 sample paths of length~50, and these sample paths were compared against 1{,}000 ground truth (i.e., simulated) sample paths. To compare these complex, nonstationary stochastic processes, we took the 1{,}000 ground-truth sample paths %$y_n=(y_{n,1},\ldots,y_{n,50})$ for $n\in[1..1000]$
and computed empirical correlation coefficients $\hat\rho^{\text{GT}}_{ij}=\widehat{\text{Corr}}[Y_i,Y_j]$ for $1\le i,j\le 50$. We similarly computed  $\hat\rho^{\text{D-GGMM}}_{ij}$ for the sample paths generated by D-GGMM. We did this for ten queueing networks, all having different network topologies and different service parameters.
For a queueing network, we denote $\delta_{ij}=\max_{1 \le i, j \le 50} |\hat\rho^{\text{D-GGMM}}_{ij}-\hat\rho^{\text{GT}}_{ij}|$. The mean of $\delta_{ij}$ over ten different queueing networks is
$0.0368$,
indicating good agreement. A similar experiment with more general network topologies yields similar results---see Section~\ref{sec:dggmm-qn}.

\subsection{A GGMM for Estimating the Distribution of the Retrieval Times of a Warehouse}\label{sec:GGMMwarehouse}

\begin{figure}
  \centering
  \begin{minipage}{.4\textwidth}
    \centering
    \includegraphics[height=5.0cm]{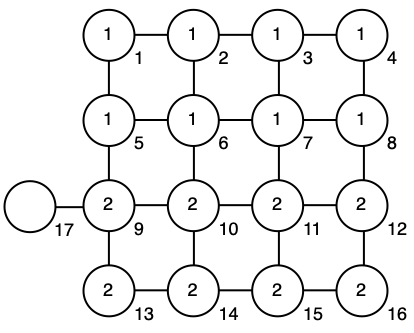}
    \caption{Warehouse layout. Outer number is the bin index; inner number is the weight of stored item.}
    \label{fig:warehouse-placement}
  \end{minipage}%
  \hspace{0.5cm}
  \begin{minipage}{.55\textwidth}
    \centering
    \includegraphics[height=5.4cm]{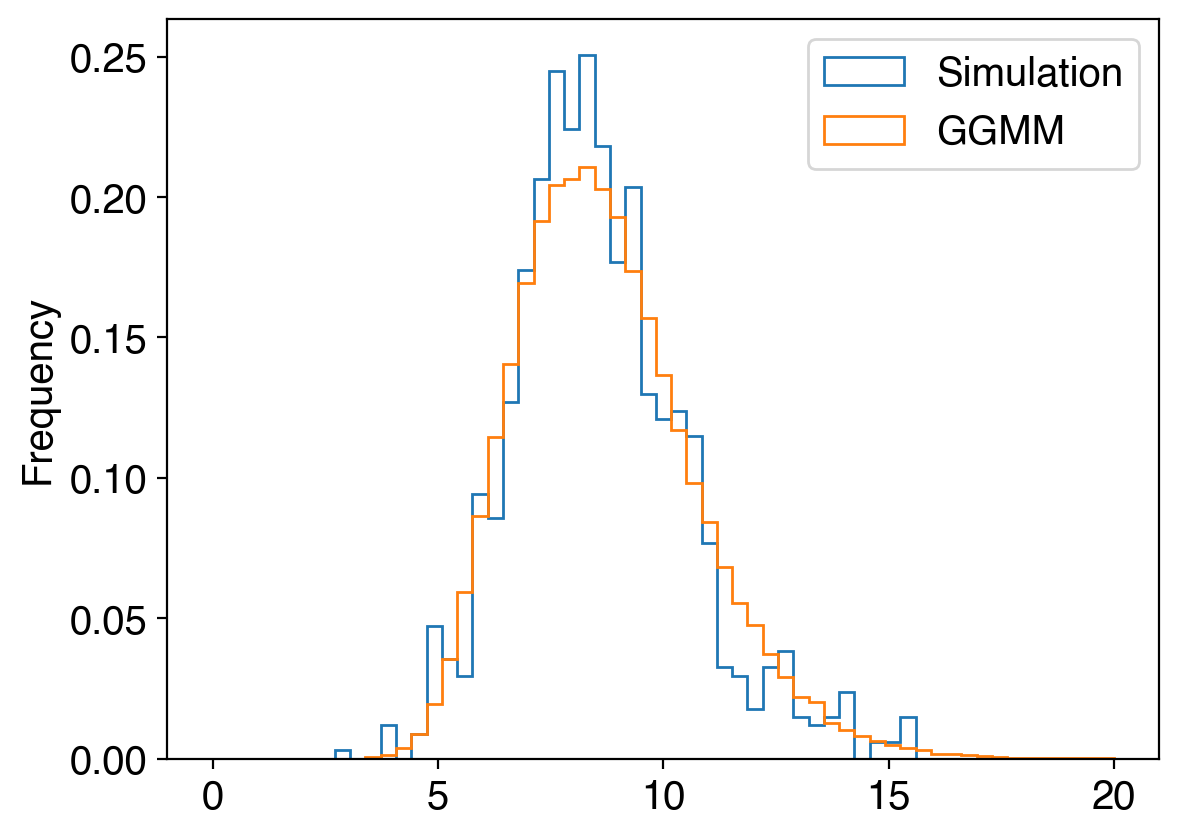}%6cm
    \caption{Histograms of i.i.d. order retrieval time samples from the simulation and from the GGMM.}
    \label{fig:warehouse-cvae}
  \end{minipage}
\end{figure}

We next studied using a GGMM to estimate the full distribution of order retrieval times of a simple warehouse. Once trained, the GGMM can be further be used in real time to search for effective item-placement strategies during ongoing operations.
% We next applied a GMM to an optimization task. Specifically, we used a trained GMM to search for an item-placement strategy in a simple warehouse system.
The warehouse layout is illustrated in Figure~\ref{fig:warehouse-placement}. The warehouse has 16~bins and 16~items; each bin holds one item. We denote by $I=\{1,2,\ldots,16\}$ the set of items. Item~$i$ weighs $(14+i)/15$ kg for $i\in I$. The warehouse receives orders, each of which specifies four distinct items. We generate each order randomly, as follows. The items are partitioned into four equal-sized groups, where $I_1=\{1,2,3,4\}$, $I_2=\{5,6,7,8\}$, and so on. An initial item $i_0$ is selected at random from $I$; denote by $I^0$ the group that contains $i_0$. The remaining items are selected sequentially: at each step we select an item according to the probability distribution $\pi$, where $\pi(i)=0.4/3$ for $i\in I^0-\{i_0\}$ and $\pi(i)=(1-0.4)/12$ for $i\in I-I^0$. If a selected item already appears in the order, we ignore the selection and try again; the sampling steps are repeated until four items are chosen. Thus items in the same group have similar weights and are more likely to appear together in an order.
% Once an order has been received, an unmanned vehicle starts from its base at node~17, goes to the first lane from the top that contains an item in the order, and enters the lane to pick it up. Once the vehicle enters a horizontal lane it cannot turn around and must go to the end of the lane before it can switch to another lane.
Upon receiving an order, an unmanned vehicle employs a traveling salesman algorithm to compute a minimum-length tour starting from its base at node 17 and visiting all bins that contain the required items.
%via the two vertical lanes at the left and right side.
%For example, suppose all the bins are numbered as in Figure~\ref{fig:warehouse-placement}, and bin~$i$ contains item~$i$ for $i\in G$. Then the unmanned vehicle will take the route $17,9,1,4,8,5,9,12,16,13,9,17$ to pick up the order containing items~2, 7, 11, and~13. 
The vehicle has an initial speed of 2.0. Every time the vehicle picks up an item, its speed is reduced by $0.2 \times \text{(item weight)}$.
The objective of the GGMM is to generate i.i.d. order retrieval times.
% The goal for the GGMM is
%optimization problem
% is to determine the placement of items in the bins that minimizes the expected order-retrieval time.
% to generate the entire distrivution of the order retrieval time.
%Note that an assignment of items to bins induces a graph structure between items based on item adjacency; the GMM exploits this structure.

For this experiment, we simulated 1{,}000 randomly-generated placements, each with 10 random orders, as the training data; it took 157s to generate the training data. we then trained a GGMM to generate the complete distribution of order retrieval times.
At test time, for each of an independent set of 2{,}000 warehouse layouts, we sampled the GGMM 1{,}000 times and estimated the mean, variance, and 25\%, 50\%, 75\%, 90\%, and 99\% quantiles of the completion time. We compared these estimates to the ground-truth values obtained by simulating every layout 1,000 times. The results are summarized in Table~\ref{tab:stats}. We again observe that the GGMM estimates are consistently closer to the ground truth than are direct estimates based on 100 simulation replications per layout in the training data, especially for the tail of the distribution, i.e., the 90\% and 99\% quantiles.

\begin{table}[h]
    \centering
    \caption{MAPE for statistics of warehouse retrieval time distribution.}
    \label{tab:stats}
    \ra{1.3}
    \begin{tabular}{@{}lrrrrrrr@{}}
        \toprule
             & Mean            & Variance        & 25\%            & 50\%            & 75\%            & 90\%            & 99\%            \\
        \midrule
        GGMM & \textbf{1.49}\% & \textbf{12.23}\% & \textbf{2.20}\% & \textbf{1.58}\% & \textbf{1.73}\% & \textbf{2.36}\% & \textbf{4.52}\% \\
        Training & 5.59\% & 47.63\% & 6.84\% & 6.00\% & 7.11\% & 9.41\% & 19.81\% \\
        \bottomrule
    \end{tabular}
\end{table}

% \subsubsection{Effect of HiLo Hyperparameters}

% Additionally, we conducted a similar experiment to predict the mean delay time in a ``four-layer'' queueing network. Specifically, we generated random layered queueing networks by (i) selecting the number of nodes in each layer randomly and uniformly from the range $[1,5]$, (ii) constructing a random directed acyclic graph by connecting nodes between consecutive layers with a probability of 0.5, and (iii) assigning arrival and service processes. Arrival processes were modeled with interarrival times drawn from $\text{Gamma}(0.5,0.5)$, while service times were sampled from $\text{Gamma}(\gamma_1,\gamma_2)$, where $\gamma_1$ and $\gamma_2$ were randomly selected from $[1,2]$. In step~(ii), we ensured that at least one path existed from the source node (arrival point) to the sink node (departure point).
% For this experiment, the training dataset was generated in a manner similar to the previous one, with a total of 50,000 replications. The parameter $\phi$ was systematically varied from 0.06 to 0.93 to explore its effect. Two baselines (without HiLo) were included in the results: the orange line representing the baseline with 50{,}000 replications and the green line for the baseline with 250{,}000 replications.
% The results, shown in Figure~\ref{fig:hilo-beta-2}, align closely with those from the earlier experiment. The key findings remain consistent, further supporting the effectiveness and robustness of the HiLo predictor.

\subsection{A GGMM for Minimizing Task Completion Cost under a Chance Constraint}\label{sec:GGMMminimize}

Our next experiment shows how GGMMs can be used for constrained stochastic optimization. We first add a simple cost structure to the SAN model as in Figure~\ref{fig:san-example} in the main text: the processing rate for each activity can be increased---e.g., by hiring highly skilled workers or running machines at higher speeds---but at a cost (higher salaries, higher electricity bills) . The optimization goal is to minimize the expected task-completion cost under the constraints that (i)~the workers' activity rates satisfy $\lambda_i^{-1}\in \Lambda\stackrel{\Delta}{=}\{2, 2.25, 2.5, 2.75, 3\}$ for $i\in[1..6]$ and (ii)~60\% of the time, the task completion time $Y$ is less than 15 minutes. We use the harmonic mean $H(\lambda_1,\ldots,\lambda_6)$ of the workers’ activity rates as our cost metric.
%a proxy for the cost because a higher rate usually means a more skilled worker and thus a higher cost.
Formally, we have the following optimization problem:
% \begin{align*}
% \min \quad & \sum_{i=1}^6 \lambda_i \\
% \text{s.t.} \quad & P(Y < 15) \geq 0.6 \\
% & \lambda_i \in \{2, 2.25, 2.5, 2.75, 3\}
% \end{align*}
\[
  \text{minimize} \  H(\lambda_1,\ldots,\lambda_6)\quad
  \text{s.t.} \quad P(Y < 15) \geq 0.6 \text{ and }
  \lambda_i^{-1} \in \Lambda\text{ for }i\in [1..6].
  %\{2, 2.25, 2.5, 2.75, 3\}.
\]
We reused the GGMM trained in the experiment of Section~\ref{sec:GGMMSAN} and used local search for optimization (incorporating a feasibility check). For each iteration, 10{,}000 samples were generated from the metamodel to estimate $P(Y < 15)$. After 200 iterations, which took 53.1s, the search algorithm returned the assignment $\{\lambda^{-1}_i\}_{1\le i\le 6}=(3, 3, 2, 3, 3, 2.75)$, which has a cost of 0.36.
%$16.75$.
This small problem allowed for an exhaustive search, which returned an optimal assignment of $(2, 3, 3, 3, 3, 3)$, which has a cost of 0.35.
%$17$.
Our objective value is thus within $3\%$
%$1.47\%$
of optimal. In contrast, the average objective value for a feasible assignment is 0.40, i.e., 14\% above optimal.
%14.96, i.e., 12.02\% below optimal.

\subsection{D-GGMM for Surrogate Simulation of Queueing Network Departure Times}
\label{sec:dggmm-qn}

We applied D-GGMM to create a proxy model for sequences $\{Y_i\}_{i\ge 0}$ of successive departures times of jobs from a queueing network. To generate sample paths for training, we simulated 500 queueing networks with different network topologies for ten times each and collected the first 50 inter-departure times.
The topologies of the networks were created using the same procedure as for SANs in Section~\ref{sec:SANpredict}. Here, an edge $(i,j)$ indicates that upon completion of service at queue~$i$, the job goes to queue~$j$ with probability $p=1 / \text{out-degree}(i)$. The number of queues is uniformly randomly sampled from $[5..7]$. Each interarrival time is an i.i.d.\ sample from a $\text{Gamma}(2,2)$ distribution, and the service times for the $i$-th queue have an $\text{Gamma}(\gamma_{i1}, \gamma_{i2})$ distribution, where $\gamma_{i1}$ and $\gamma_{i2}$ are uniformly randomly sampled from $[0.5, 1]$.
For evaluation (as in Section~\ref{sec:dggmm-lqn}), we used the trained D‑GGMM to generated 100{,}000 sample paths of length 50, which we compared to 100{,}000 simulated ground‑truth paths. The average $\delta_{ij}$ over ten different queueing networks is
$0.0364$.

\subsection{Application of Theoretical Results to Multiple Data Points}\label{sec:multiPoint}

In Section~\ref{sec:hilo-theory}, we presented a theoretical analysis of the mean squared error (MSE) behavior for three metamodeling techniques---direct training, stochastic kriging, and HiLo training---in the infinite-width regime using two data points. Because closed-form analytical formulas for MSE are not easily available beyond two points, we conducted a numerical experiment to evaluate whether the observed advantages of HiLo persist in scenarios involving multiple data points when using the infinite-width predictors in Equations~\eqref{eq:pred-sk}, \eqref{eq:pred-iwnn}, and \eqref{eq:HiLoMpredict}, i.e.
\begin{align*}
\ySK_0 &= \Sigma_M(x_0, \cdot)^\top (\Sigma_M + \Sigma_e)^{-1} \mathcal{Y},\\
\yD_0 &= \mathcal{K}(x_0, \mathcal{X}) \mathcal{K}(\mathcal{X}, \mathcal{X})^{-1} \mathcal{Y},\\
\yHL_0 &= \frac{1}{p}\sum_{i=1}^p \Bigl[ \Kb(x_0|x_i,\Xb)\Kb(\Xb,\Xb)^{-1}\Yb+\hathat y_i\Bigr].
\end{align*}
%Given the intractability of extending this analysis beyond two points, we conducted an empirical experiment to evaluate whether the observed advantages of HiLo persist in scenarios involving multiple data points.
In this experiment, we generated SANs with a fixed graph structure comprising five nodes, with the \(\lambda_i\) parameter at each node sampled randomly and uniformly from $[1, 4]$, so that each SAN can be represented as a five‑dimensional vector. Our training set comprises 50 randomly generated SANs (each simulated 100 times to estimate the mean completion time) and our test set contains 2,000 SANs (each simulated 1,000 times). We then used 
%Equations~\eqref{eq:pred-sk}, \eqref{eq:pred-iwnn}, and \eqref{eq:HiLoMpredict}
the above equations to predict the completion time under each metamodel, and finally computed the MAPE between the prediction and the ground truth on the test set. 
Note that the training dataset size is relatively small, since larger datasets would significantly increase computational cost due to the matrix inversion required by the HiLo predictor.
%Equation~\eqref{eq:HiLoMpredict}. 
Ideally, we would use the exact NTK of the GMM when predicting the completion times, but the exact kernel is very difficult to compute. Instead, since our inputs are fixed-length real vectors, we simply use the NTK of a two-layer fully connected network from \cite{lee2019wide} as a practical approximation; the MLP-NTK kernel admits the closed‐form  
\[
\mathcal{K}(x,x')=\frac{x^\top x'}{2\pi}(\pi-\theta)\;+\;\frac{\|x\|_2\;\|x'\|_2}{2\pi}\bigl[(\pi-\theta)\cos\theta+\sin\theta\bigr],
\]  
where \(\theta=\arccos\bigl(x^\top x'/(\|x\|\|x'\|)\bigr)\). % and \(\|\cdot\|\) denotes the Euclidean norm.
Table~\ref{tab:comparison_percent} compares the MAPEs of various training approaches. 
Stochastic kriging and direct training yield comparable accuracy.
%Stochastic kriging using the NTK of a fully‑connected neural network achieves a modest improvement over direct training, thanks to its more accurate modeling of intrinsic error. 
In contrast, HiLo training attains a substantially lower MAPE of 7.96\%, confirming that HiLo’s advantages persist in multi‑point settings. To examine the sensitivity of our results to the particular choice of kernel, we also evaluated the three methods
%both stochastic kriging and HiLo models
with a radial-basis-function (RBF) kernel $\mathcal{K}(x,x')=c_1\exp(-c_2\cdot\Vert x-x'\Vert_2)$---with $c_1$ and $c_2$ fitted to maximize the likelihood of the data---as is typically used in stochastic kriging \citep{Ankenman2010stochastic}. The result is similar to that of the NTK‑based methods. We also note that, unlike the RBF kernel, the MLP-NTK kernel is derived from the neural network architecture and does not need to be fitted to data.

\begin{table}[h]
\centering
\caption{Comparison of MAPEs of direct training, stochastic kriging and HiLo}
\label{tab:comparison_percent}
\ra{1.3}
\begin{tabular}{lccc}
\toprule
\textbf{} & Direct Training & Stochastic Kriging & HiLo \\
\midrule
MLP-NTK & 22.58\% & 22.52\% & 7.96\% \\
RBF & 21.29\% & 22.77\% & 7.94\% \\
\bottomrule
\end{tabular}
\end{table}

%\subsection{Width Ablation for Finite-Width GMMs}\label{sec:widthAblation}
\subsection{Comparison of Infinite-Width and Finite-Width GMMs}\label{sec:widthAblation}

As discussed previously, the results in~\cite{arora2019exact,lee2019wide,Lee2020} indicate that a variety of infinite-width neural networks can closely approximate the predictive performance of their finite-width counterparts, thereby helping to validate the use of infinite-width networks as an analysis tool for practical systems. We therefore empirically explored whether the same phenomenon occurs for the basic GMM model. Specifically, we repeated the SAN prediction experiment while varying the hidden-state dimension $k$ of the GMM.
%To assess whether the infinite-width approximation used in the HiLo analysis is informative for practically-sized GMM neural networks, we repeated the SAN prediction experiment while varying the hidden-state dimension $k$ of the GMM.

The data-generating procedure was the same as in Section~\ref{sec:SANpredict}: SANs had between 3 and 10 activities, activity rates were sampled uniformly from $[1,4]$, and directed edges were sampled independently with probability 0.5 subject to the acyclicity constraint.
For this ablation, the training and validation sets each contained 200 SANs, with the expected completion time of each SAN estimated from 100 simulation replications.
The test set contained 2{,}000 independently generated SANs, each simulated 10{,}000 times to obtain a high-accuracy estimate used as ground truth.

\begin{figure}[t]
    \centering
    \includegraphics[width=0.3\textwidth]{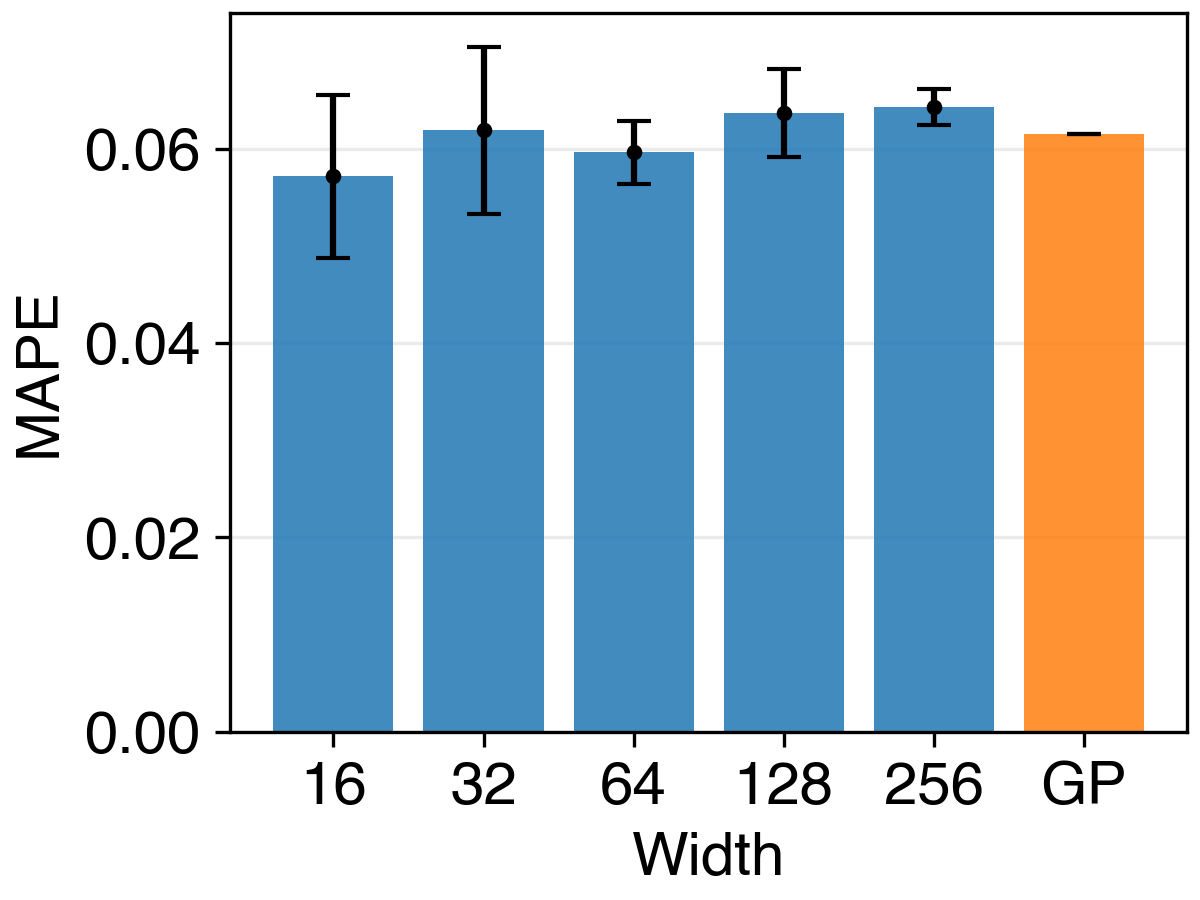}
    \caption{GMM-width comparison when predicting SAN expected completion time. Blue bars show the mean test MAPE of finite-width GMMs over five random seeds, with one-standard-deviation error bars, for hidden-state dimensions $k\in\{16,32,64,128,256\}$. The orange bar shows the MAPE of the Gaussian-process predictor induced by the corresponding infinite-width kernel.}
    \label{fig:widthAblation}
\end{figure}

For each width $k\in\{16,32,64,128,256\}$, we trained five GMMs with different random seeds. (The training and subsequent inference was standard, not using HiLo.)
Each metamodel used the same architecture and optimizer settings, changing only the hidden-state dimension $k$.
We also evaluated the Gaussian-process predictor induced by the corresponding infinite-width kernel, using the same training and test data.
Figure~\ref{fig:widthAblation} reports the test MAPE for each finite-width model, averaged over the five random seeds, along with one-standard-deviation error bars; the orange bar reports the MAPE of the Gaussian-process predictor.

The finite-width models are stable across the tested range of hidden-state dimensions, with mean MAPE values ranging from 0.057 to 0.064; the default width used in the main experiments, $k=64$, achieved a mean MAPE of 0.060. The infinite-width Gaussian-process predictor achieved a MAPE of 0.062, which is in the same range as the finite-width networks.
Thus, the qualitative behavior predicted by the infinite-width kernel is visible even for modest finite-width GMMs, corroborating the results in~\cite{arora2019exact,lee2019wide,Lee2020} for our direct GMM setting and thereby supporting the use of the infinite-width limit as an analytical tool. We remind the reader that, in practical settings, we cannot currently use infinite-width NN prediction with HiLo---and thus cannot directly compare finite-width versus infinite-width accuracies under HiLo---because, as discussed in Appendix~\ref{sec:HiLoKriging}, this would require inverting an $O(n^2)\times O(n^2)$ matrix for $n$ training points, which would be prohibitively expensive. Our other empirical results, however, indicate that very large widths are not needed to achieve significant benefits from using HiLo.

%We emphasize that our results help validate our asymptotic HiLo analysis, but do not amount to a prescription to use extremely wide networks in practice. We cannot use infinite-width NN prediction with HILO because, as discussed in Appendix~\ref{sec:HiLoKriging}, this would require inverting an $O(n^2)\times O(n^2)$ matrix for $n$ training points, which would be prohibitively expensive in practice.

\end{document}